\documentclass{article}

\newif\ifcamera
\cameratrue
\newif\ifpreprint
\preprintfalse

\ifcamera
  \usepackage[main, final]{neurips_2026}
\else
  \ifpreprint
    \usepackage[preprint]{neurips_2026}
  \else
    \usepackage{neurips_2026}
  \fi
\fi

\usepackage[utf8]{inputenc}
\usepackage[T1]{fontenc}
\usepackage{courier}
\usepackage{url}
\usepackage{booktabs}
\usepackage{tabularx}
\usepackage{amsfonts}
\usepackage{nicefrac}
\usepackage{microtype}
\usepackage{xcolor}
\usepackage{amsmath,amssymb,amsthm,mathtools}
\usepackage{graphicx}
\usepackage{caption}
\usepackage[font=normalsize]{subcaption}
\usepackage{float}
\usepackage{algorithm}
\usepackage{algpseudocode}
\usepackage[bookmarks=true,colorlinks=true,linkcolor=purple,urlcolor=blue,citecolor=purple,pdfstartview=FitH,pagebackref]{hyperref}
\usepackage{xspace}
\makeatletter
\providecommand*{\theHALG@line}{}
\newcommand{\algorithmiclineanchorprefix}[1]{%
  \renewcommand*{\theHALG@line}{#1.\arabic{ALG@line}}%
}
\algorithmiclineanchorprefix{\thealgorithm}
\makeatother
\usepackage[capitalise,nameinlink,noabbrev]{cleveref}

\graphicspath{{figures/}}
\allowdisplaybreaks

\newcolumntype{Y}{>{\raggedright\arraybackslash}X}

\theoremstyle{plain}
\newtheorem{theorem}{Theorem}
\newtheorem{lemma}[theorem]{Lemma}
\newtheorem{proposition}[theorem]{Proposition}
\newtheorem{corollary}[theorem]{Corollary}

\theoremstyle{definition}

\theoremstyle{remark}
\newtheorem{remark}[theorem]{Remark}

\crefname{section}{Section}{Sections}
\Crefname{section}{Section}{Sections}
\crefname{subsection}{Section}{Sections}
\Crefname{subsection}{Section}{Sections}
\crefname{subsubsection}{Section}{Sections}
\Crefname{subsubsection}{Section}{Sections}
\crefname{appsec}{Appendix}{Appendices}
\Crefname{appsec}{Appendix}{Appendices}
\crefname{theorem}{Theorem}{Theorems}
\Crefname{theorem}{Theorem}{Theorems}
\crefname{lemma}{Lemma}{Lemmas}
\Crefname{lemma}{Lemma}{Lemmas}
\crefname{proposition}{Proposition}{Propositions}
\Crefname{proposition}{Proposition}{Propositions}
\crefname{corollary}{Corollary}{Corollaries}
\Crefname{corollary}{Corollary}{Corollaries}
\crefname{claim}{Claim}{Claims}
\Crefname{claim}{Claim}{Claims}
\crefname{definition}{Definition}{Definitions}
\Crefname{definition}{Definition}{Definitions}
\crefname{assumption}{Assumption}{Assumptions}
\Crefname{assumption}{Assumption}{Assumptions}
\crefname{remark}{Remark}{Remarks}
\Crefname{remark}{Remark}{Remarks}
\crefname{algorithm}{Algorithm}{Algorithms}
\Crefname{algorithm}{Algorithm}{Algorithms}
\crefname{figure}{Figure}{Figures}
\Crefname{figure}{Figure}{Figures}
\crefname{table}{Table}{Tables}
\Crefname{table}{Table}{Tables}
\crefname{equation}{Equation}{Equations}
\Crefname{equation}{Equation}{Equations}

\newcommand{\RR}{\mathbb{R}}
\newcommand{\cX}{\mathcal{X}}
\newcommand{\cA}{\mathcal{A}}
\newcommand{\cU}{\mathcal{U}}
\newcommand{\PKernel}{\mathcal{P}}
\newcommand{\PKernelhat}{\hat{\PKernel}}
\newcommand{\PKernelpi}{\PKernel^\pi}
\newcommand{\PKernelpihat}{\hat{\PKernel}^{\pi}}
\newcommand{\PKernelbar}{\bar{\PKernel}}
\newcommand{\RKernel}{\mathcal{R}}
\newcommand{\Prob}[1]{\mathbb{P}\left\{#1\right\}}
\newcommand{\EE}[1]{\mathbb{E}\left[#1\right]}
\DeclareMathOperator{\BR}{BR}

\newcommand{\IEVI}{\textup{\textsc{IE-VI}}\xspace}
\newcommand{\AIEVI}{\textup{Adaptive IE-VI}}
\newcommand{\IEDyna}{\textup{\textsc{IE-Dyna}}}
\newcommand{\VI}{\textup{\textsc{VI}}\xspace}
\newcommand{\Dyna}{\textup{\textsc{Dyna}}}
\DeclarePairedDelimiter{\norm}{\lVert}{\rVert}
\DeclarePairedDelimiter{\abs}{\lvert}{\rvert}
\DeclarePairedDelimiter{\ceil}{\lceil}{\rceil}

\newcommand{\Tstar}{T^\star}
\newcommand{\RE}{R_E}
\newcommand{\REbar}{\bar R_E}
\newcommand{\Einf}{E_\infty}
\newcommand{\eps}{\epsilon}
\newcommand{\dgap}{\ensuremath{(1-\gamma)}}

\newcommand{\BX}{\mathcal{B}(\cX)}

\newcommand{\dt}{\mathrm{d}t}

\hypersetup{colorlinks=true,pdfauthor={Nimrod De La Vega and Amir-massoud Farahmand},pdftitle={Implicit-Euler Value Iteration}}

\newif\ifconsiderlater
\considerlaterfalse

\ifconsiderlater
	\newcommand{\todo}[1]{{\color{blue} \textbf{XXX [#1] XXX}}}
\else
\newcommand{\todo}[1]{}
\fi

\title{Implicit-Euler Value Iteration: Long-Horizon Planning via Stable Integration of the Bellman Residual Flow}

\ifcamera
\author{%
  Nimrod De La Vega \\
  Polytechnique Montr\'{e}al \\
  Mila -- Quebec AI Institute
  \And
  Amir-massoud Farahmand \\
  Polytechnique Montr\'{e}al \\
  Mila -- Quebec AI Institute
}
\else
\author{Anonymous Authors\\Paper under double-blind review}
\fi

\begin{document}

\maketitle

\begin{abstract}

Value Iteration (VI) can be interpreted as the explicit Euler discretization of the continuous-time Bellman residual flow $\dot V=\BR(V)$ with the unit step size.
The linear dependence of its convergence behaviour on the effective horizon $1/(1-\gamma)$ reflects the step-size restriction that explicit integration method imposes on stiff dynamics.
We propose Implicit-Euler Value Iteration (IE-VI), a planning algorithm based on the \emph{implicit} Euler discretization of the same flow.
An exact implicit step is unconditionally contractive for any step size, but requires solving an expensive Bellman equation.
IE-VI approximately solves this step by iterated defect correction: a short sequence of cheap planning rounds in an approximate model $\PKernelhat \approx \PKernel$ (a simulator or a learned dynamics model), with the true model queried only once per round to refresh a residual correction term.
For both Policy Evaluation and Control problems, with suitable choices of the step size and the number of planning rounds, IE-VI converges to the true value function of $\PKernel$ for every surrogate $\PKernelhat$, however inaccurate. This avoids both the asymptotic bias of planning with $\PKernelhat$ alone and the small-error restrictions of prior fixed-point-preserving methods. For sufficiently accurate surrogates, true-model query complexity grows polylogarithmically with the effective horizon rather than linearly; for arbitrary surrogates, it stays within a logarithmic factor of VI's bound. We also introduce Adaptive IE-VI, which removes the need to know the model-error scale, and IE-Dyna, a model-based RL variant for tabular RL.

\end{abstract}


\section{Introduction}
\label{sec:introduction}

The value function is a central object in Reinforcement Learning (RL) and Planning problems. In the Planning problem, when the model $\PKernel$ is known, the  Value Iteration (VI) is a commonly used approach to compute the value function. It also underlies many value-based RL algorithms, such as Temporal Difference Learning~\citep{Sutton1988}, Fitted Value Iteration~\citep{Ernst05,Munos08JMLR,FarahmandACC09,TosatooPirottaDEramoRestelli2017,ChenJiang2019}, Deep Q-Network and variants~\citep{MnihKavukcuogluSilveretal2015,VanHasseltGuezSilver2016}.
For long planning horizons, however, VI and its RL counterparts require many queries to (or samples from) $\PKernel$.
With discount factor $\gamma$, VI converges at rate $O(\gamma^k)$ after $k$ iterations, so a fixed accuracy costs approximately $O(\frac{1}{1 - \gamma})$ queries to $\PKernel$, a large count when $\gamma \approx 1$.
Long planning horizons are especially impractical when access to $\PKernel$ is expensive. Examples include querying $\PKernel$ through a slow simulator or sampling from $\PKernel$ through physical interaction, as in robotics or healthcare.

Model-based RL attempts to address this challenge using an approximate surrogate model $\PKernelhat$~\citep{Sutton1990,DeisenrothRasmussen2011,SchrittwieserAntonoglou2019,HafnerLillicrapBaNorouzi2020}.
A prototypical MBRL agent learns a model $\PKernelhat$ from environment interactions, then uses $\PKernelhat$ instead of the true model $\PKernel$. Relying on $\PKernelhat$ reduces the number of interactions needed.
%
The downside, however, is that relying on the surrogate model $\PKernelhat$ alone leaves a residual error in the order of $\frac{\gamma\norm{\PKernel-\PKernelhat}_\infty}{1-\gamma}$.
With finite samples, statistical errors make $\norm{\PKernel-\PKernelhat}$ non-zero. Even asymptotically, model approximation error can persist whenever the surrogate's model class is smaller than the true environment, i.e., the big world hypothesis~\citep{JavedSutton2024}.
This leaves an important question:
\emph{Can an approximate surrogate model $\PKernelhat$ help compute the value function of $\PKernel$ with fewer queries to $\PKernel$ than VI requires?}
Here, we seek a procedure that converges to the true value function of $\PKernel$, rather than to the value function of either $\PKernelhat$ or a mixture of the two models, as many existing MBRL algorithms do.


This work proposes and analyzes \emph{Implicit-Euler Value Iteration} (\IEVI), a method that uses a surrogate model \(\PKernelhat\) to converge to the true value function of \(\PKernel\), no matter how inaccurate \(\PKernelhat\) is, with suitable parameter choices (\cref{thm:ievi-pe}). Our analysis shows how a more accurate surrogate permits a stronger contraction and fewer queries to \(\PKernel\). Concretely, for \(0<\gamma<1\), when the model error \(\norm{\PKernel-\PKernelhat}_\infty\) is smaller than \(C(1-\gamma)\log(1/(1-\gamma))/\gamma\), for a constant \(C>0\) independent of \(\gamma\), \IEVI{}'s true-model query complexity is polylogarithmic in \(1/(1-\gamma)\), improving on VI's standard linear dependence (\cref{thm:polylog}). For arbitrary surrogates, its worst-case query bound remains within a logarithmic factor of VI's.

The idea behind \IEVI comes from interpreting VI as the \emph{explicit (or forward)} Euler discretization of the continuous-time system $\dot V(t) = \BR(V) = T V - V$, where $\BR$ is the Bellman Residual (BR) and $T$ is the Bellman operator, both defined later. We call this Ordinary Differential Equation (ODE) the \emph{Bellman residual flow}.
Conventional VI corresponds to $V_{k+1} = V_k+h\BR(V_k) =V_k+h(T V_k-V_k)$ with step size $h = 1$.
Explicit Euler, however, limits the step size $h$: large $h$ can destabilize the discrete-time dynamics. This restriction limits progress along the Bellman residual flow towards its equilibrium: the true value function, the Bellman equation's fixed point.
This is also how the discount factor slows convergence (\cref{sec:BRFlow,sec:implicit-integration-stiffness}).

\IEVI is instead based on the \emph{implicit (or backward)} Euler discretization of the BR flow:
$V_{k+1} = V_k + h \BR(V_{k+1})$.
The exact implicit step has no stability restriction on \(h\). In the limit \(h \to \infty\), one implicit-Euler step of the BR flow solves for the true value function.
This is the first key idea behind \IEVI.

This step, however, is expensive in queries to $\PKernel$: it is equivalent to solving a Planning problem with reward $\tfrac{1}{1+h}V_k+\tfrac{h}{1+h}r^\pi$ and effective discount \(\gamma_h:=\frac{h}{1+h}\gamma\) using the same expensive dynamics $\PKernel$.

The second key idea behind \IEVI is to solve each step's Planning problem with the surrogate model $\PKernelhat$ instead of $\PKernel$.
To mitigate the effect of error in $\PKernelhat$ relative to $\PKernel$, \IEVI uses \emph{iterated defect correction}~\citep{Stetter1978,BohmerStetter1984} from numerical analysis.
This technique replaces an expensive operator solve with successive cheaper surrogate equations, each grounded in the true operator by a residual correction (\cref{sec:iterated-defect-correction,sec:algorithm}).

Once we approximate the implicit step using \(\PKernelhat\), however, the unconditional stability of the exact step is no longer guaranteed, so we cannot take \(h\to\infty\) without accounting for surrogate error.
In fact, taking \(h\to\infty\) with a single defect-correction round recovers Operator-Splitting Value Iteration (OS-VI; \citealp{RakhshaWangGhavamzadehFarahmand2022}), the closest prior work to ours.
This infinite-step limit contracts toward the true value function when the surrogate is sufficiently accurate, but can diverge for inaccurate surrogates.
Choosing a suitable finite step size and sufficiently many correction rounds allows \IEVI{} to guarantee convergence for any Markov surrogate.
Our analysis also establishes acceleration over VI in regimes beyond OS-VI's standard contraction guarantee (\cref{sec:analysis}).

The step-size choices in our analysis depend on the model error \(\norm{\PKernel-\PKernelhat}_\infty\).
When this error is unknown, \AIEVI{} (\cref{sec:adaptive-ievi}) adjusts \(h\) using the true Bellman residual.
We also adapt the update to tabular RL through \IEDyna{} (\cref{sec:ie-dyna}), which estimates the residual correction from sampled transitions instead of evaluating exact expectations under \(\PKernel\).
\Cref{sec:experiments} empirically evaluates the planning and RL variants. Code and data are available on \href{https://github.com/adaptive-agents-lab/ievi}{GitHub}.


\section{Discounted MDP setup and value iteration}
\label{sec:setup}

We consider a discounted Markov Decision Process (MDP)
\((\cX,\cA,\RKernel,\PKernel,\gamma)\) with discount factor
\(\gamma\in[0,1)\), following standard conventions~\citep{Bertsekas96,SuttonBarto2018,SzepesvariBook10,Meyn2022}.
Value functions belong to the Banach space \(\BX\) of bounded measurable
functions on \(\cX\) under the supremum norm
$
\norm{V}_\infty:=\sup_{x\in\cX}\abs{V(x)}$.
\Cref{app:notation} contains the measure-theoretic details for general state
spaces; our empirical evaluation uses finite MDPs.

For each action \(a\in\cA\) and stationary policy \(\pi\), the true transition kernel \(\PKernel\) and approximate Markov kernel \(\PKernelhat\) induce Markov operators \(\PKernel^a,\PKernelhat^a\) and \(\PKernelpi,\PKernelpihat\) on \(\BX\), each averaging next-state values under its model. Let \(R^a(x)\) denote the expected immediate reward for taking action \(a\) in state \(x\), and \(r^\pi(x):=\int_{\cA}R^a(x)\,\pi(da\mid x)\) the expected reward under \(\pi\).%

Policy Evaluation (PE) seeks the value function \(V^\pi\) of policy \(\pi\);
Control seeks the optimal value function \(V^\star\).
For \(x\in\cX\), define the Bellman operator \(T^\pi\) and Bellman optimality
operator \(\Tstar\):
\begin{equation}
\label{eq:BellmanOperators}
(T^\pi V)(x):=r^\pi(x)+\gamma(\PKernelpi V)(x),\qquad
(\Tstar V)(x):=\sup_{a\in\cA}\{R^a(x)+\gamma(\PKernel^aV)(x)\}.
\end{equation}
These operators are \(\gamma\)-contractions in the supremum norm. By the
Banach fixed-point theorem, their unique fixed points are \(V^\pi\) and
\(V^\star\), respectively. Let \(\pi^\star\) denote an arbitrary policy greedy for \(V^\star\).%

Value Iteration (\VI) computes these value functions by repeated Bellman
updates using \(\PKernel\):
\begin{equation}
\label{eq:VI}
V_{k+1}=T^\pi V_k\quad\text{(Policy Evaluation)},\qquad
V_{k+1}=\Tstar V_k\quad\text{(Control)}.
\end{equation}
Since both operators are \(\gamma\)-contractions, value error decays as \(O(\gamma^k)\).
Reaching \(\eps\)-accuracy takes \(O(\ln(1/\eps)/(1-\gamma))\) iterations, each applying \(\PKernel\) once.
As \(\gamma\) approaches \(1\), the growing effective horizon
\(1/(1-\gamma)\) makes \VI{} expensive.%

\section{Bellman residual flow and its numerical integration}
\label{sec:BRFlow}
We take the Bellman residual\textemdash{}the increment in a \VI{} update\textemdash{}as the rate of change of a continuous-time value estimate, defining the Bellman residual flow.
We recover \VI{} as the flow's unit-step explicit-Euler discretization for Policy Evaluation and Control. 
\Cref{sec:implicit-integration-stiffness} motivates implicit integration through the notion of stiffness.
\Cref{sec:iterated-defect-correction} shows how to approximate implicit steps using surrogate-based defect correction.%

For a fixed policy \(\pi\), define the linear operator \(L^\pi:=I-\gamma\PKernelpi\). The policy-evaluation
Bellman residual of a value estimate \(V\) is
\[
\BR^\pi(V):=T^\pi V-V=r^\pi-L^\pi V.
\]
For Control, the nonlinear Bellman optimality residual is
\[
\BR^\star(V):=\Tstar V-V.
\]

The Bellman residual flows is defined as
\begin{equation}
\label{eq:BRFlow}
\dot V(t) = \frac{\mathrm{d} V (t)}{ \dt} =
	\begin{cases}
	\BR^\pi(V(t)) & \text{(Policy Evaluation)} \\
	\BR^\star(V(t)) & \text{(Control)}.
	\end{cases}
\end{equation}
At equilibrium, \(\dot V(t)=0\), giving the Bellman fixed-point equations \(T^\pi V=V\) and \(\Tstar V=V\).
The \(\gamma\)-contractive Bellman operators ensure unique solutions \(V^\pi\) and \(V^\star\).

The explicit (forward) and implicit (backward) Euler methods discretize \(\dot V(t)=f(V(t))\) on \(\BX\) with step size $h > 0$ as
\[
V_{k+1}=V_k+hf(V_k)\quad\text{(explicit Euler)},\qquad
V_{k+1}=V_k+hf(V_{k+1})\quad\text{(implicit Euler)}.
\]
Applying explicit Euler to the Bellman residual flow for
Policy Evaluation gives
\[
V_{k+1}=V_k+h\BR^\pi(V_k)=V_k+h(T^\pi V_k-V_k).
\]
With step size \(h=1\), explicit Euler gives \(V_{k+1}=T^\pi V_k\) (Policy Evaluation) and $V_{k+1}=V_k+\BR^\star(V_k)=\Tstar V_k$ (Control), recovering conventional \VI{}. 

\subsection{Implicit integration for long-horizon stiffness}
\label{sec:implicit-integration-stiffness}
To understand why explicit Euler, and therefore \VI{}, struggles with long planning horizons, we draw on the notion of numerical stiffness from numerical analysis. Stiffness arises when fast-decaying components restrict the stable step size of an explicit integrator, while slow components require a long integration time to approach equilibrium. Here, these components represent different patterns of value-estimation error across states.

For Policy Evaluation, the error \(e(t):=V(t)-V^\pi\) evolves according to \(\dot e(t)=-L^\pi e(t)\). Because \(\PKernelpi\mathbf{1}=\mathbf{1}\), a uniform error shared across all states satisfies \(L^\pi\mathbf{1}=(1-\gamma)\mathbf{1}\) and decays at rate \(1-\gamma\), requiring continuous time of order \(1/(1-\gamma)\) to contract by a fixed factor. In contrast, non-uniform error differences across states can change on a timescale that remains bounded as \(\gamma\to1\). Under explicit Euler, \(e_{k+1}=(I-hL^\pi)e_k\), these fast components can restrict the step size \(h\) needed to keep the discrete-time dynamics contractive in \(\norm{\cdot}_\infty\) (for instance, requiring \(0<h<2/(1+\gamma)\) when states alternate deterministically; see Appendix~\ref{app:two-state-stiffness} for a closed-form two-state example). When contractive explicit step sizes remain bounded as \(\gamma\to1\), reducing a uniform error by a fixed factor requires \(\Omega((1-\gamma)^{-1})\) steps. \VI{}, corresponding to \(h=1\), attains this order.

We quantify stiffness using a norm-based ratio. For Policy Evaluation, define
\[
\rho_{\mathrm{stiff}}(L^\pi)
:=\norm{L^\pi}_\infty\norm{(L^\pi)^{-1}}_\infty.
\]
The first factor measures the largest instantaneous change in error per unit error, while the inverse norm captures the horizon scale. Appendix~\ref{app:general_stiffness} establishes the exact identities
\[
\norm{(L^\pi)^{-1}}_\infty=\frac{1}{1-\gamma},
\qquad
\norm{L^\pi}_\infty=1+\gamma-2\gamma p_{\inf},
\]
where \(p_{\inf}:=\inf_{x\in\cX}\PKernelpi(\{x\}\mid x)\) is the infimum of the self-transition probabilities. Hence
\[
\rho_{\mathrm{stiff}}(L^\pi)
=\frac{1+\gamma-2\gamma p_{\inf}}{1-\gamma}.
\]
For a fixed transition kernel with \(p_{\inf}<1\), this ratio diverges as \(\gamma\to1\). Appendix~\ref{app:general_stiffness} also derives the analogous nonlinear stiffness ratio for Control, with the infimum over states and actions.

Implicit Euler allows large steps while damping fast components, a standard approach to stiff dynamics~\citep[Ch.~IV]{HairerWanner1996}. For Policy Evaluation, its error update is
\[
e_{k+1}=(I+hL^\pi)^{-1}e_k,
\qquad
e_k:=V_k-V^\pi.
\]
Proposition~\ref{prop:resolvent-semigroup} in Appendix~\ref{app:notation} establishes that the exact implicit step is unconditionally contractive:
\[
\norm{e_{k+1}}_\infty
\le\frac{1}{1+h(1-\gamma)}\norm{e_k}_\infty,
\]
for every \(h>0\). For a fixed \(h\), this contraction factor approaches one as \(\gamma\to1\). Scaling \(h\) proportionally to \(1/(1-\gamma)\) instead keeps the factor fixed. In particular, choosing \(h=1/(1-\gamma)\) gives \(\norm{e_{k+1}}_\infty\le\tfrac12\norm{e_k}_\infty\), so each exact implicit step at least halves the error norm, independently of the horizon.

Realizing this benefit requires computing the implicit step efficiently. Writing \(K(h):=I+hL^\pi\), each step solves
\[
K(h)V_{k+1}=V_k+hr^\pi,
\]
a Policy Evaluation problem with
\[
\text{reward: }\frac{1}{1+h}V_k+\frac{h}{1+h}r^\pi,
\qquad
\text{discount: }\gamma_h:=\frac{h\gamma}{1+h},
\]
still under the true model \(\PKernelpi\). Solving it exactly may be as expensive as the original planning problem. 
In the next subsection, we show how to approximate this step using inexpensive surrogate planning and true-model residual evaluations.

\subsection{Iterated defect correction of the Bellman resolvent}
\label{sec:iterated-defect-correction}

To approximate the implicit step $K(h)V_{k+1} = V_k + hr^\pi$ without inverting $K(h)$, we use \emph{iterated defect correction} (type A) \citep{Stetter1978,BohmerStetter1984}. Consider a linear operator equation $AU = b$ where $A$ is expensive to invert but cheap to evaluate, and suppose an approximate operator $\hat{A} \approx A$ is cheap to both evaluate and invert. Given a current estimate $U_j$, defect correction evaluates the residual $b - AU_j$ under the true operator and uses $\hat{A}^{-1}$ to compute a corrective displacement:
\begin{equation}
\label{eq:idec-recursion}
U_{j+1} = U_j + \hat{A}^{-1}(b - AU_j), \qquad \text{or equivalently,} \qquad \hat{A}U_{j+1} = b + (\hat{A} - A)U_j.
\end{equation}
Each refinement requires one forward evaluation of $A$ and one solve with the cheap surrogate $\hat{A}$.

Holding the outer iterate $V_k$ fixed and initializing at $U_0 := V_k$, we apply Equation~\eqref{eq:idec-recursion} to the implicit-step equation with $A = K(h) = I + hL^\pi$, $b = V_k + hr^\pi$, and the surrogate implicit-step operator $\hat{A} = \hat{K}(h) := I + h\hat{L}^\pi$, where $\hat{L}^\pi := I - \gamma\hat{\mathcal{P}}^\pi$. Because the operator discrepancy is $\hat{K}(h) - K(h) = h(\hat{L}^\pi - L^\pi) = h\gamma(\mathcal{P}^\pi - \hat{\mathcal{P}}^\pi)$, the right-hand form of Equation~\eqref{eq:idec-recursion} becomes
\begin{equation}
\label{eq:idec-surrogate-solve}
\hat{K}(h)U_{j+1} = V_k + h\bigl(r^\pi + \gamma(\mathcal{P}^\pi - \hat{\mathcal{P}}^\pi)U_j\bigr).
\end{equation}
Factoring $\hat{K}(h) = (1+h)(I - \gamma_h\hat{\mathcal{P}}^\pi)$ with the effective discount $\gamma_h = \frac{h\gamma}{1+h}$ from Section~\ref{sec:implicit-integration-stiffness} and dividing Equation~\eqref{eq:idec-surrogate-solve} by $1+h$ yields the Bellman equation (PE)
\begin{equation}
\label{eq:idec-surrogate-bellman}
U_{j+1} = \underbrace{\frac{1}{1+h}\Bigl(V_k + h\bigl(r^\pi + \gamma(\mathcal{P}^\pi - \hat{\mathcal{P}}^\pi)U_j\bigr)\Bigr)}_{\text{modified reward }\tilde{r}_j^\pi} + \underbrace{\gamma_h \hat{\mathcal{P}}^\pi}_{\text{surrogate dynamics}} U_{j+1}.
\end{equation}

Equation~\eqref{eq:idec-surrogate-bellman} turns each defect-correction round into an exact Policy Evaluation problem in a surrogate MDP with transition dynamics $\hat{\mathcal{P}}^\pi$, effective discount $\gamma_h$, and modified reward $\tilde{r}_j^\pi$. Only the local reward correction $\gamma(\mathcal{P}^\pi - \hat{\mathcal{P}}^\pi)U_j$ queries the true model $\mathcal{P}$, so $m$ rounds require $m$ true-model queries. Solving for $U_{j+1}$ uses only $\hat{\mathcal{P}}^\pi$, under an effective discount $\gamma_h$ that increases from $0$ toward $\gamma$ as $h$ grows.


\section{Implicit-Euler Value Iteration}
\label{sec:algorithm}

IE-VI interleaves outer implicit-Euler steps with $m$ inner defect-correction rounds of solving Equation~\eqref{eq:idec-surrogate-bellman}, setting $V_{k+1} := U_m$. Viewed from the outer loop, this $m$-round procedure acts as a hybrid operator---blending $\mathcal{P}$ and $\hat{\mathcal{P}}$---to approximate the exact implicit step, creating a trade-off between the step size $h$ and the correction depth $m$. A larger $h$ advances further along the Bellman residual flow per outer step, reducing the number of outer iterations, but also widens the discrepancy $\hat{K}(h) - K(h) = h\gamma(\mathcal{P}^\pi - \hat{\mathcal{P}}^\pi)$, which can weaken the outer update's contraction toward $V^\pi$. Increasing $m$ makes the hybrid update a more faithful approximation of the true implicit step---ensuring it remains contractive along the original flow---at the price of one query to $\mathcal{P}$ per inner round.

Section~\ref{sec:ievi-pe} formalizes IE-VI for Policy Evaluation and extends it to nonlinear Control. Section~\ref{sec:analysis} bounds the outer-step contraction as a function of $h$ and $m$, yielding parameter schedules that guarantee convergence for arbitrary surrogates $\hat{\mathcal{P}}$ and acceleration over VI when $\hat{\mathcal{P}}$ is sufficiently accurate. Section~\ref{sec:adaptive-ievi} introduces Adaptive IE-VI, which selects $h$ online using the true Bellman residual when the model error is unknown, and Section~\ref{sec:ie-dyna} extends the update to reinforcement learning via \IEDyna{}.

\subsection{The algorithm}
\label{sec:ievi-control}
\label{sec:ievi-pe}

Each outer \IEVI{} update approximates an implicit-Euler step of size \(h > 0\)
using \(m\) defect-correction rounds, starting at \(U_0 := V_k\).
Each round \(j = 1,\dots,m\) implements \cref{eq:idec-surrogate-bellman}: true-model defect
evaluation, reward shifting, then exact planning using the surrogate model (Lines 5--7 in \cref{alg:ievi-pe}). After \(m\) rounds, the final inner iterate becomes the next outer estimate (\cref{alg:ievi-pe}).%

\begin{algorithm}[H]
\caption{\IEVI{} for policy evaluation}
\label{alg:ievi-pe}
\label{alg:ievi-control}
\begin{algorithmic}[1]
\State \textbf{Require:} Initial value function \(V_0\), fixed policy \(\pi\),
step size \(h > 0\), inner depth \(m\geq 1\)
\For{\(k = 0,1,2,\dots\)}
    \State \(U_0 \gets V_k\)
    \For{\(j = 1,\dots,m\)}
        \State \label{eq:pe-defect}
        \(\Delta^\pi(U_{j-1}) \gets
        r^\pi+\gamma(\PKernelpi-\PKernelpihat)U_{j-1}\)
        \Comment{Line 5: one true-model query}
        \State \label{eq:pe-shifted-reward}
        \(\tilde r^\pi_j \gets
        \frac{1}{1+h}V_k+\frac{h}{1+h}\Delta^\pi(U_{j-1})\)
        \State \label{eq:pe-surrogate-solve}
        Solve \(U_j=\tilde r^\pi_j+\gamma_h\PKernelpihat U_j\) exactly
        \Comment{Line 7: exact surrogate planning (free)}
    \EndFor
    \State \(V_{k+1}\gets U_m\)
\EndFor
\end{algorithmic}
\end{algorithm}

Note that only Line 5, which measures the local discrepancy between \(\PKernelpi\) and \(\PKernelpihat\) at inner iterate \(U_{j-1}\), queries the expensive model \(\PKernel\).
This discrepancy shifts the original reward to
\(\tilde r^\pi_j\). With this reward fixed, Line 7 solves the surrogate MDP for \(U_j\), using
transitions \(\PKernelpihat\) and discount
\(\gamma_h:=h\gamma/(1+h)\le\gamma\), strictly smaller when
\(\gamma>0\).%

\paragraph{Extension to Control.}
Control keeps the outer-inner structure, but its surrogate step solves a
Bellman optimality equation. Defect evaluation and reward shifting occur per
action, before the supremum:
\begin{equation}
\label{eq:control-defect-shifted}
\Delta^a(U_{j-1}):=R^a+\gamma(\PKernel^a-\PKernelhat^a)U_{j-1},\qquad
\tilde r^a_j:=\frac{1}{1+h}V_k+\frac{h}{1+h}\Delta^a(U_{j-1}),\qquad
\forall a\in\cA.
\end{equation}
With these shifted rewards, the surrogate step solves the Bellman optimality equation
\begin{equation}
\label{eq:control-surrogate-solve}
U_j(x)
=
\sup_{a\in\cA}
\Bigl\{\tilde r^a_j(x)+\gamma_h(\PKernelhat^aU_j)(x)\Bigr\}.
\end{equation}
Each inner round therefore issues one action-wise true-model query. Control preserves the true Bellman-optimality
fixed point and shares Policy Evaluation's contraction properties; see
\cref{app:deterministic-proofs}.%

\subsection{Error dynamics and iteration complexity}
\label{sec:analysis}
\label{sec:analysis-pe}
\label{sec:analysis-control}

We define a \textbf{true-model query} as one full operator application $V \mapsto \mathcal{P}^\pi V$ for Policy Evaluation, or $V \mapsto \{\mathcal{P}^a V\}_{a\in\mathcal{A}}$ for Control. Because each defect-correction round queries $\mathcal{P}$ once, $N$ outer steps of depth $m$ require $Nm$ true-model queries. Our theoretical bounds count only these true-model queries, treating surrogate planning in $\hat{\mathcal{P}}$ as free; Section~\ref{sec:experiments} complements this oracle model by evaluating weighted operator costs and wall-clock runtimes when surrogate computation is charged.

Let $V^\dagger \in \{V^\pi, V^*\}$ denote the target value function, and define the worst-case surrogate error
\begin{equation}
\label{eq:model-error}
E_\infty := \begin{cases}
\gamma \|\mathcal{P}^\pi - \hat{\mathcal{P}}^\pi\|_\infty, & \text{(Policy Evaluation)}\\
\gamma \sup_{a\in\mathcal{A}} \|\mathcal{P}^a - \hat{\mathcal{P}}^a\|_\infty. & \text{(Control)}
\end{cases}
\end{equation}
Theorem~\ref{lem:ievi-contraction} characterizes how the $m$-round hybrid update contracts toward $V^\dagger$, separating the exact implicit-Euler contraction rate from the error left by $m$ defect-correction rounds (proof in Appendix~\ref{app:deterministic-proofs}).

\begin{theorem}[Implicit-Step Error Decomposition]
\label{lem:ievi-contraction}
\label{thm:decomp}
For every step size $h > 0$ and integer depth $m \ge 1$, the IE-VI updates for both Policy Evaluation and Control satisfy
\begin{equation}
\label{eq:error_bound}
\|V_{k+1} - V^\dagger\|_\infty \le \left(\frac{1}{1+h(1-\gamma)} + \rho(h)^m \frac{h(1+\gamma+h(1-\gamma))}{(1+h)(1+h(1-\gamma))}\right)\|V_k - V^\dagger\|_\infty,
\end{equation}
where $\rho(h) := \frac{hE_\infty}{1+h(1-\gamma)}$ bounds the inner-loop error-propagation factor per defect-correction round.
\end{theorem}

Unlike planning in $\hat{\mathcal{P}}$ alone---which converges to a biased fixed point---IE-VI preserves $V^\dagger$ as an exact fixed point: both terms in Equation~\eqref{eq:error_bound} multiply the current value error $\|V_k - V^\dagger\|_\infty$. The first term is the exact implicit-Euler contraction factor from Section~\ref{sec:implicit-integration-stiffness}, which improves monotonically toward zero as $h$ grows. The second term bounds the contraction loss from approximating the exact implicit step with $m$ rounds of surrogate defect correction.

Increasing $m$ decays this second term whenever $\rho(h) < 1$, or equivalently when we have
\begin{equation}
\label{eq:rho-contract-condition}
h \cdot \bigl(E_\infty - (1-\gamma)\bigr) < 1.
\end{equation}
Inequality~\eqref{eq:rho-contract-condition} compares the surrogate error $E_\infty$ against the slow decay rate $1-\gamma$ that sets the effective horizon of the Bellman residual flow. Their ratio defines the \emph{normalized model error},
\begin{equation}
\label{eq:model-error-ratio}
R_E := \frac{E_\infty}{1-\gamma}.
\end{equation}
Because $\lim_{h\to\infty}\rho(h) = R_E$, the parameter design splits into two regimes:

\paragraph{Low-error regime ($R_E < 1$).}
When $E_\infty < 1-\gamma$, Inequality~\eqref{eq:rho-contract-condition} holds for all $h > 0$. Sending $h \to \infty$ drives the exact implicit contraction term to zero while keeping $\lim_{h\to\infty}\rho(h) = R_E < 1$, so a single correction round ($m = 1$) contracts by at most $R_E$ per step. This $(h \to \infty, m = 1)$ limit recovers OS-VI \citep{RakhshaWangGhavamzadehFarahmand2022} (Proposition~\ref{prop:osvi-limit}).

\paragraph{High-error regime ($R_E \ge 1$).}
When $R_E \ge 1$, taking $h \to \infty$ gives $\rho(h) \to R_E \ge 1$, so the infinite-step limit no longer guarantees contraction. Instead, choosing a finite step size $h$ to cap $\rho(h) \le 1/2$ and setting $m$ to cancel the $O(1/(1-\gamma))$ prefactor in Equation~\eqref{eq:error_bound} yields the schedule
\begin{equation}
\label{eq:ievi-sufficient-parameters}
h = \frac{1}{(1-\gamma)(2R_E - 1)}, \qquad m = \left\lceil \log_2\left(\frac{8}{1-\gamma}\right) \right\rceil.
\end{equation}
Schedule~\eqref{eq:ievi-sufficient-parameters} guarantees an outer contraction factor of at most $1 - \frac{1}{4R_E}$ per step (Lemma~\ref{lem:per-step-modulus}) at a cost of $m$ true-model queries, and extends uniformly to all $R_E \ge 0$ upon replacing $R_E$ with $\bar{R}_E := \max\{1, R_E\}$. Multiplying the resulting outer iteration count by $m$ yields the query bounds in Theorem~\ref{thm:complexity} (proved in Appendix~\ref{app:deterministic-proofs}, including general $\epsilon \in (0,1)$ conventions and \hyperref[app:control]{greedy policy extraction for Control}).

\begin{theorem}[Iteration complexity and polylogarithmic acceleration]
\label{thm:complexity}
\label{thm:ievi-pe}
\label{thm:ievi-control}
\label{thm:polylog}
\label{cor:polylog-control}
For target precision $\epsilon \in (0, 1/e)$, IE-VI reaches relative value error $\|V_N - V^\dagger\|_\infty \le \epsilon\|V_0 - V^\dagger\|_\infty$ with the following true-model query complexity $Q(\epsilon)$:

\textup{\textbf{Low-error regime ($R_E < 1$).}} Under $h \to \infty$ and $m = 1$,
\begin{equation}
\label{eq:ievi-low-error-query-complexity}
Q(\epsilon) = O\left(\frac{1}{1-R_E}\log\frac{1}{\epsilon}\right).
\end{equation}

\textup{\textbf{High-error regime ($R_E \ge 1$).}} Under Schedule~\eqref{eq:ievi-sufficient-parameters},
\begin{equation}
\label{eq:ievi-query-complexity}
Q(\epsilon) = O\left(R_E \log\frac{1}{1-\gamma}\log\frac{1}{\epsilon}\right).
\end{equation}
The uniform finite-step version of Equation~\eqref{eq:ievi-query-complexity}, for all $R_E \ge 0$, is
\[
Q(\epsilon) = O\left(\bar{R}_E \log\frac{8}{1-\gamma}\log\frac{1}{\epsilon}\right).
\]

\textup{\textbf{Consequence: polylogarithmic horizon dependence.}} If $E_\infty \le C(1-\gamma)\log\frac{1}{1-\gamma}$ for a constant $C > 0$ independent of $\gamma$, then $R_E = O(\log\frac{1}{1-\gamma})$ and the uniform finite-step schedule achieves
\begin{equation}
\label{eq:ievi-polylog-query-complexity}
Q(\epsilon) = O\left(\log^2\frac{1}{1-\gamma}\log\frac{1}{\epsilon}\right).
\end{equation}
\end{theorem}

Theorem~\ref{thm:complexity} establishes both worst-case safety and long-horizon acceleration. Because $E_\infty \le 2\gamma$ implies $R_E = O(\frac{1}{1-\gamma})$ for any Markov kernel $\hat{\mathcal{P}}$, under the uniform finite-step schedule, IE-VI's worst-case query complexity never exceeds VI's $O(\frac{1}{1-\gamma}\log\frac{1}{\epsilon})$ bound by more than a $\log\frac{1}{1-\gamma}$ factor. Conversely, whenever $R_E$ grows at most logarithmically with the horizon $H := \frac{1}{1-\gamma}$, IE-VI reduces VI's linear dependence on $H$ to polylogarithmic---extending provable acceleration well beyond the $R_E < 1$ regime certified by OS-VI. Moreover, when $R_E$ is known, jointly tuning $h$ and $m$ in Equation~\eqref{eq:error_bound} further tightens the horizon dependence in Equation~\eqref{eq:ievi-polylog-query-complexity} from $\log^2 H$ to $\log H(1 + \log\log H)$ (Appendix~\ref{app:parameter-optimality}). Per step, $1-1/(4\bar{R}_E)$ beats VI's $\gamma$ exactly when $\bar{R}_E<H/4$.

\subsection{Adaptive IE-VI}
\label{sec:adaptive-ievi}

In Schedule~\eqref{eq:ievi-sufficient-parameters}, the correction depth $m$ depends only on the known discount factor $\gamma$, whereas the step size $h$ depends on the normalized model error $R_E$, which is rarely known in advance. Adaptive IE-VI selects $h$ online using the true Bellman residual $\mathrm{BR}(V) \in \{\mathrm{BR}^\pi(V), \mathrm{BR}^*(V)\}$, which costs one true-model query and sandwiches the unknown value error (Lemmas~\ref{lem:residual-error} and~\ref{lem:optimality-residual-error}):
\begin{equation}
\label{eq:residual-error-equivalence-body}
\frac{\|\mathrm{BR}(V)\|_\infty}{1+\gamma} \le \|V - V^\dagger\|_\infty \le \frac{\|\mathrm{BR}(V)\|_\infty}{1-\gamma}.
\end{equation}
By Equation~\eqref{eq:residual-error-equivalence-body}, reducing $\|\mathrm{BR}(V)\|_\infty$ to at most $\frac{\epsilon(1-\gamma)}{1+\gamma}\|\mathrm{BR}(V_0)\|_\infty$ certifies relative value error $\|V - V^\dagger\|_\infty \le \epsilon\|V_0 - V^\dagger\|_\infty$.

\paragraph{Doubling schedule with convergence guarantees.}
Our theoretical adaptive procedure (Algorithms~\ref{alg:a-ievi} and~\ref{alg:a-ievi-control} in Appendices~\ref{app:adaptive}--\ref{app:adaptive-control}) searches over hypotheses $\Lambda_i = 2^i$ for $\bar{R}_E$, starting at $\Lambda_0 = 1$. Epoch $i$ sets $h_i = [(1-\gamma)(2\Lambda_i - 1)]^{-1}$ and runs a prescribed number of $m$-round IE-VI updates (restarting from $V_0$ or from the point with the smallest residual among $V_0$ and previous epoch endpoints; Appendix~\ref{app:adaptive-incumbent}). If the resulting residual exceeds the target threshold, the algorithm doubles $\Lambda_{i+1} = 2\Lambda_i$, shrinks $h$, and retries. Theorems~\ref{thm:a-ievi} and~\ref{thm:adaptive-control} prove that this search terminates no later than the first epoch with $\Lambda_i \ge \bar{R}_E$, matching the uniform finite-step query bound of Theorem~\ref{thm:complexity} up to logarithmic overhead from residual certification.

\paragraph{Practical residual-stall schedule.}
To avoid epoch restarts and multi-round overhead in practice, we also use a one-round ($m = 1$) trajectory-wise variant (Algorithm~\ref{alg:adaptive-heuristic-control} in Appendix~\ref{app:adaptive-heuristic}). Starting from a large step size $h_{\mathrm{init}} \gg 1$ (approximating the OS-VI limit), it carries iterates forward along a single trajectory and shrinks $h \leftarrow \max\{h_{\min}, \beta h\}$ by a factor $\beta \in (0,1)$ whenever $\|\mathrm{BR}(V_k)\|_\infty$ fails to improve on the best residual recorded so far for $S$ consecutive steps. Section~\ref{sec:experiments} evaluates this practical schedule, while its formal termination bound remains open.


\subsection{\IEDyna{}: Implicit-Euler planning in reinforcement learning}
\label{sec:ie-dyna}

In tabular reinforcement learning, the true transition operator $\mathcal{P}$ is accessed through sampled environment transitions $(x_t,a_t,r_t,x_t')$ rather than exact expectations. \IEDyna{} brings implicit-Euler integration to the Dyna architecture \citep{Sutton1990}, where an agent simultaneously learns a surrogate model $\hat{\mathcal{P}}_t$ and plans value updates from interaction.

\IEDyna{} preserves the implicit-Euler structure of the Control update in Equations~\eqref{eq:control-defect-shifted}--\eqref{eq:control-surrogate-solve}, anchoring each step to the outer iterate $V_k$ with step size $h_k>0$ and planning under the damped discount $\gamma_{h_k}=h_k\gamma/(1+h_k)$, while replacing exact action-wise defect evaluations with a stochastic-approximation tracker $D_{k,j}(x,a)$.

During outer step $k$, $V_k$ remains fixed and $U_{k,0}:=V_k$. The defect tracker is carried over from the preceding outer step, with $D_0=0$. At inner stage $j$, after observing $(x_t,a_t,r_t,x_t')$, let $\bar{\mathcal{P}}_{k,j}:=\hat{\mathcal{P}}_{t+1}$ denote the surrogate updated using this sample. \IEDyna{} forms the single-sample defect target
\[
Y_{k,j}
:=
r_t+\gamma U_{k,j-1}(x_t')
-\gamma\bigl(\bar{\mathcal{P}}_{k,j}^{a_t}U_{k,j-1}\bigr)(x_t)
\]
and updates the visited coordinate:
\[
D_{k,j}(x_t,a_t)
\leftarrow
(1-\alpha_{n_t})D_{k,j-1}(x_t,a_t)
+\alpha_{n_t}Y_{k,j},
\]
with step size $\alpha_{n_t}\in(0,1]$ indexed by the visit count $n_t$, leaving unvisited coordinates unchanged. The tracker combines sampled rewards and successor values with the surrogate correction, avoiding a full evaluation of the true transition operator. Each inner planning step then solves the implicit-step surrogate optimality equation
\[
U_{k,j}(x)
=
\max_{a\in\mathcal{A}}
\left\{
\frac{1}{1+h_k}V_k(x)
+
\frac{h_k}{1+h_k}D_{k,j}(x,a)
+
\gamma_{h_k}\bigl(\bar{\mathcal{P}}_{k,j}^{a}U_{k,j}\bigr)(x)
\right\}.
\]
After $J$ inner stages, the algorithm sets $V_{k+1}:=U_{k,J}$ and carries the updated tracker into the next outer step.

Taking $h_k\to\infty$ removes the anchor $V_k$ and gives $\gamma_{h_k}\to\gamma$, recovering OS-Dyna \citep{RakhshaWangGhavamzadehFarahmand2022}. Keeping $h_k$ finite lets \IEDyna{} damp surrogate and sampling errors, as observed in Section~\ref{sec:experiments}. Appendix~\ref{app:ie-dyna} specifies the sampling model and gives the complete procedure in Algorithm~\ref{alg:ievi-dyna}. While our theoretical guarantees cover exact-operator IE-VI, Section~\ref{sec:experiments} evaluates \IEDyna{} empirically.


\section{Empirical results}
\label{sec:experiments}

\begin{figure}[t]
\centering
\includegraphics[width=\linewidth]{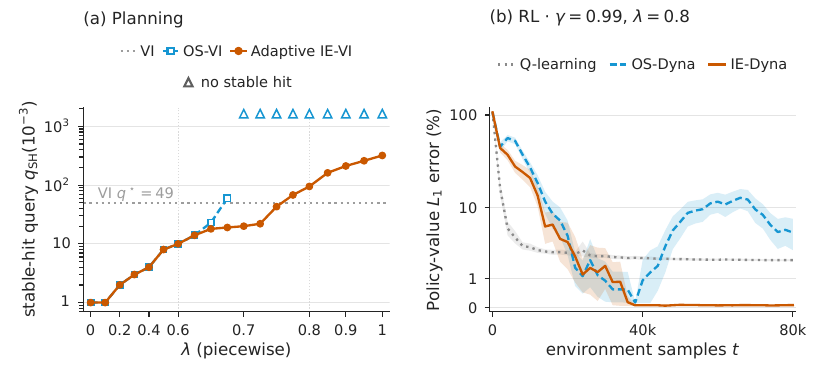}
\caption{\AIEVI{} reaches a stable hit across the full displayed Cliffwalk model-error grid, including settings where OS-VI does not.
(a) Planning at \(\gamma=0.99\) with support-uniform model error: stable-hit query indices \(q_{\mathrm{SH}}(10^{-3})\) for the practical one-round stall schedule, OS-VI, and VI. The budget is \(1000\) recorded outer attempts; \cref{app:exp-planning-implementations} gives the counting convention. Upward triangles mark no stable hit within budget. The piecewise horizontal scale expands the high-error region.
(b) RL at \(\gamma=0.99\), \(\lambda=0.8\) (support-uniform corruption): normalized all-state policy-value \(L_1\) error over \(80{,}000\) nominal samples. Curves show means and \(95\%\) pointwise bootstrap intervals over \(60\) held-out seeds. The vertical scale is logarithmic in one plus percentage error; ticks show percent.%
}
\label{fig:main-results}
\end{figure}

We evaluate IE-VI and \IEDyna{} on (i)~stability under large surrogate errors, (ii)~query scaling with the effective horizon $H=1/(1-\gamma)$, (iii)~total compute and wall-clock runtime once surrogate work is charged, and (iv)~sample efficiency in Dyna-style RL. Figure~\ref{fig:main-results} summarizes our main Control and RL results on a $6\times6$ stochastic Cliffwalk ($\gamma=0.99$), where the surrogate mixes its base model with a uniform distribution over each state-action support at corruption weight $\lambda\in[0,1]$. Corruption is applied to the true transition kernel in planning and to the learned empirical model in RL. Full protocols, sensitivity checks, and additional benchmarks on Maze, FrozenLake, and Four Rooms appear in Appendix~\ref{app:exp-details}.

\paragraph{Robustness to surrogate error in planning.}
Figure~\ref{fig:main-results}(a) reports the stable-hit index $q_{\mathrm{SH}}(10^{-3})$, the earliest recorded output from which the policy's normalized value error remains below $10^{-3}$ for the rest of the run. For low corruption ($\lambda\le0.65$), Adaptive IE-VI (using the practical stall schedule of Section~\ref{sec:adaptive-ievi}) tracks OS-VI closely and reaches the threshold substantially earlier than VI (stable-hit index $49$). At the tested levels $\lambda\ge0.70$, OS-VI's $h=\infty$ updates oscillate and fail to stabilize within the $1{,}000$-attempt budget, whereas Adaptive IE-VI reduces $h$ upon detecting residual stalls and reaches a stable hit at every tested corruption level through $\lambda=1$. Additional benchmarks show environment-dependent robustness gains (Figures~\ref{fig:four-rooms-control-gamma-comparison}--\ref{fig:four-rooms-pe-self-loop}).

\paragraph{Horizon scaling.}
Evaluating a fixed Cliffwalk policy across horizons $H\in[10,640]$ (Appendix~\ref{app:final-horizon}, Figure~\ref{fig:final-horizon-scaling}) illustrates the horizon--accuracy trade-off of Section~\ref{sec:analysis}. When empirical surrogates are estimated with $16H$ samples per state so that model error shrinks with $H$, IE-VI (using the refined $(h,m)$ schedule of Appendix~\ref{app:parameter-optimality}) exhibits sublinear query growth with log--log slope $0.66$ versus $1.01$ for VI ($1{,}251$ vs.\ $4{,}418$ median queries at $H=640$). Under a fixed budget of $80$ samples per state, $R_E$ grows with $H$ and both tested IE-VI schedules use more queries than VI at long horizons. OS-VI remains more query-efficient than IE-VI in this horizon study.

\paragraph{Surrogate computation.}
Charging inner surrogate sweeps via the weighted cost $C_\kappa=N_{\mathcal{P}}+\kappa N_{\hat{\mathcal{P}}}$ with relative surrogate cost $\kappa>0$ (Appendix~\ref{app:final-control}, Figure~\ref{fig:final-weighted-cost}) shows that query savings reduce total compute when $\kappa$ lies below a break-even threshold, approximately $1\%$ at $\lambda=0.70$. For $\lambda\ge0.775$, Adaptive IE-VI already uses more true-model queries than VI. Relaxing the inner solver's value-error tolerance from $10^{-8}$ to $10^{-2}$ cuts surrogate sweeps by a median factor of $2.6\times$ without changing true-model query counts across all $19$ corruption levels (Figure~\ref{fig:final-solve-accuracy}).

\paragraph{Wall-clock runtime.}
On a $10{,}000$-state advection--diffusion simulator ($\gamma=0.995$; Appendix~\ref{app:final-timing}, Figure~\ref{fig:final-solver-time}) where $\mathcal{P}$ integrates $128$ fine microsteps and $\hat{\mathcal{P}}$ uses $4$ to $32$ coarse steps, fixed-step IE-VI achieves paired mean solver speedups of $8.25\times$ (cheapest surrogate) down to $1.18\times$ (most expensive) over VI, and $6.04\times$ to $1.17\times$ when operator-preparation time is included.

\paragraph{Dyna-style reinforcement learning.}
On Cliffwalk ($\gamma=0.99$, $\lambda=0.8$, support-uniform corruption; Figure~\ref{fig:main-results}(b)), Q-Learning has lower integrated $L_1$ policy-value error over the first $40{,}000$ samples, while fixed-step \IEDyna{} reaches lower late-stage error. At the final evaluation, mean errors are $0.07\%$, $2.1\%$, and $5.1\%$ for \IEDyna{}, Q-Learning, and OS-Dyna, respectively. Appendix~\ref{app:ie-dyna-run-variant} details tuning and evaluation.


\section{Related work}
\label{sec:relatedwork}

\paragraph{Operator splitting and model correction.}
The closest planners to \IEVI are OS-VI~\citep{RakhshaWangGhavamzadehFarahmand2022} and MoCoVI~\citep{RakhshaKemertasGhavamzadehFarahmand2024}, which preserve \(V^\dagger\) using surrogate models (rate comparisons in \cref{app:related-work-extended}).
OS-VI is the \(h\to\infty\), \(m=1\) limit of \IEVI{} (\cref{prop:osvi-limit}); its supremum-norm bound certifies contraction for \(\RE<1\) and is otherwise inconclusive.
MoCoVI corrects \(\PKernelhat\) along past iterates under basis-approximation conditions.
\IEVI{} applies iterated defect correction~\citep{Stetter1978,BohmerStetter1984} to the finite-\(h\) resolvent~\citep{Rockafellar1976}, choosing \(h,m\) to guarantee convergence for arbitrary Markov surrogates. 
Its advantage over OS-VI is its robustness to larger surrogate error, and not the convergence speed.

\paragraph{Model-based RL and surrogate bias.}
Classical \Dyna{}~\citep{Sutton1990} and modern model-based RL~\citep{DeisenrothRasmussen2011,HafnerLillicrapBaNorouzi2020,SchrittwieserAntonoglou2019} use learned models for planning. For these methods, having model errors leads to biased values and ultimately decisions.
Short model rollouts~\citep{JannerFuZhangLevine2019} limit error propagation.
\IEVI{} preserves the true Bellman fixed point through true-model defect corrections, even under model error. \IEDyna{} extends the construction used in \IEVI with sampled corrections.

\paragraph{VI acceleration and continuous-time flows.}
There are several accelerated planning or RL methods that use the exact model: Anderson VI~\citep{GeistScherrer2018}, momentum VI~\citep{GoyalGrandClement2020}, PID-VI~\citep{FarahmandGhavamzadeh2021}, Anchored VI~\citep{LeeRyu2023}, and spectral deflation~\citep{Bertsekas1995,LeeRakhshaRyuFarahmand2025}.
These methods accelerate the Bellman operator updates through extrapolation, feedback controller design, anchoring, or spectral deflation.
Continuous-time optimization views~\citep{SuBoydCandes2016,WibisonoWilsonJordan2016} motivate algorithms through ODE discretizations.
\IEVI{} instead approximates implicit steps through surrogate planning, with acceleration guarantees governed by surrogate accuracy.


\section{Conclusion}
\label{sec:conclusion}

Viewing Value Iteration as the unit-step explicit-Euler discretization of the Bellman residual flow traces its long-horizon bottleneck to numerical stiffness and motivates implicit integration.
Approximating each implicit step via iterated defect correction reduces to solving a sequence of surrogate MDPs. 
Unlike prior fixed-point-preserving surrogate planners, suitable choices of the step size \(h\) and depth \(m\) guarantee convergence across all surrogates \(\PKernelhat\) and widen the model-error regime with provable acceleration over VI, reducing query complexity from linear to polylogarithmic in \(1/(1-\gamma)\).
Empirically, this translates into stable planning and RL (\IEDyna{}) under large model errors and faster runtimes when \(\PKernelhat\) is cheap.

This bridge between numerical analysis and surrogate planning opens several research directions: developing state-visitation weighted-norm guarantees, establishing stochastic convergence theory for \IEDyna{}, and designing algorithms based on other approaches to the integration of the Bellman residual flow, including using higher-order integrators.

%

\begin{ack}
We thank the anonymous reviewers for their constructive feedback.
We acknowledge the support of NSERC through the Discovery Grant program [2021-03701], Polytechnique Montréal’s PIED program, IVADO R$^3$AI grant and the Canada First Research Excellence Fund, and the Canada CIFAR AI Chairs Program.
Resources used in preparing this research were provided in part by the Government of Canada through CIFAR and the compute resources provided by Mila.
The authors declare no competing interests.
\end{ack}

\bibliography{references}
\clearpage

\appendix
\numberwithin{figure}{section}
\numberwithin{table}{section}
\section*{Appendix roadmap}
\textbf{Appendix Roadmap:} \cref{app:notation} establishes operator conventions and residual-error bounds. \cref{app:general_stiffness} derives exact stiffness ratios. \cref{app:shifted-reward} details the shifted-reward algebra used by \cref{alg:ievi-pe}, and \cref{app:deterministic-proofs} gives the exact-operator convergence proofs for Policy Evaluation and Control. \cref{app:parameter-details} justifies the parameter schedules. \cref{app:adaptive,app:adaptive-control,app:adaptive-heuristic} give the adaptive search variants. \cref{app:ie-dyna} specifies the tabular \IEDyna{} algorithm. \cref{app:disclosures} contains limitations and compute details. \cref{app:related-work-extended} provides extended related-work rate comparisons, and \cref{app:exp-details} details the empirical environments and sensitivity checks.


\section{Notation and residual bounds}
\label[appsec]{app:notation}

This appendix gathers the measure-theoretic conventions deferred from \cref{sec:setup}. The MDP \((\cX,\cA,\RKernel,\PKernel,\gamma)\) takes \(\cX\) and \(\cA\) to be measurable spaces. Value functions belong to the Banach space \(\BX\) of bounded measurable functions on \(\cX\), endowed with
\[
\norm{V}_\infty:=\sup_{x\in\cX}\abs{V(x)},
\qquad
\norm{S}_\infty:=\sup_{\norm{V}_\infty\le 1}\norm{SV}_\infty
\]
for bounded linear operators \(S:\BX\to\BX\); let \(\mathbf{1}\in\BX\) denote the constant function taking value \(1\) everywhere. For each action \(a\in\cA\), the reward kernel \(\RKernel(\cdot\mid x,a)\) has bounded mean
\[
R^a(x):=\int_{\RR} z\,\RKernel(dz\mid x,a),
\qquad
\sup_{a\in\cA}\norm{R^a}_\infty<\infty,
\]
and we also write \(R(x,a):=R^a(x)\). The transition kernel \(\PKernel(\cdot\mid\cdot,a)\) acts on \(\BX\) by
\[
(\PKernel^aV)(x):=\int_{\cX}V(y)\,\PKernel(dy\mid x,a),
\]
and \(\PKernelhat^a\) is defined analogously for the surrogate model. We assume that \(\cX\) and \(\cA\) are nonempty, and the standard measurability and selection regularity needed for the Bellman suprema in \cref{sec:setup} to define elements of \(\BX\). To cover also the suprema in the Control inner solves (\cref{app:control}), we assume that for all \(V_0,U,W\in\BX\) and \(c\ge0\) the function \(x\mapsto\sup_{a\in\cA}\{V_0(x)+cR^a(x)+(\PKernel^aU)(x)+(\PKernelhat^aW)(x)\}\) is measurable; this holds automatically when \(\cA\) is countable. A stationary policy \(\pi\) induces the Markov operator and expected reward function
\[
(\PKernelpi V)(x):=\int_{\cA}\int_{\cX}V(y)\,\PKernel(dy\mid x,a)\,\pi(da\mid x),
\qquad
r^\pi(x):=\int_{\cA}R^a(x)\,\pi(da\mid x),
\]
and \(\PKernelpihat\) is defined analogously. The induced operators \(\PKernelpi\) and \(\PKernelpihat\) are bounded linear Markov operators on \(\BX\), so
\[
\norm{\PKernelpi}_\infty=\norm{\PKernelpihat}_\infty=1.
\]
If the supremum in \((\Tstar V)(x)=\sup_{a\in\cA}\{R^a(x)+\gamma(\PKernel^aV)(x)\}\) is attained, \(\Tstar V=T^{\pi'}V\) for every deterministic greedy selector \(\pi'\) of \(V\) (with ties broken arbitrarily but fixed); otherwise the Control analysis uses near-optimal selectors with vanishing slack.

\begin{lemma}[Residual-error bounds]
\label[lemma]{lem:residual-error}
For every \(V\in\BX\),
\[
\frac{1}{1+\gamma}\norm{\BR(V)}_\infty
\le
\norm{V-V^\pi}_\infty
\le
\frac{1}{\dgap}\norm{\BR(V)}_\infty.
\]
\end{lemma}

\begin{proof}
Both bounds follow from operator-norm estimates on \(L^\pi=I-\gamma \PKernelpi\). For the upper bound, write \(\BR(V)=L^\pi(V^\pi-V)\), so \(V^\pi-V=(L^\pi)^{-1}\BR(V)\). Since \(\PKernelpi\) is a Markov operator on \(\BX\), \(\norm{\PKernelpi}_\infty=1\) and \(\gamma<1\), so the discounted Neumann series
\[
\bigl(L^\pi\bigr)^{-1}
=
\bigl(I-\gamma \PKernelpi\bigr)^{-1}
=
\sum_{t=0}^\infty\gamma^t(\PKernelpi)^t
\]
converges in operator norm. Therefore
\[
\begin{aligned}
\norm{(L^\pi)^{-1}}_\infty
&\le
\sum_{t=0}^\infty\gamma^t
=
\frac{1}{\dgap},\\
\norm{V^\pi-V}_\infty
&\le
\dgap^{-1}\norm{\BR(V)}_\infty.
\end{aligned}
\]
For the lower bound, the same identity gives
\[
\norm{\BR(V)}_\infty
\le
\norm{L^\pi}_\infty\norm{V^\pi-V}_\infty,
\]
and the triangle inequality together with the Markov-operator bound yields
\[
\norm{L^\pi}_\infty
=
\norm{I-\gamma \PKernelpi}_\infty
\le
\norm{I}_\infty+\gamma\norm{\PKernelpi}_\infty
=
1+\gamma.
\]
\end{proof}

The Policy Evaluation Bellman residual flow \(\dot V(t)=\BR(V(t))=r^\pi-L^\pi V(t)\) is a linear ODE on \(\BX\), with unique fixed point \(V^\pi\) and homogeneous dynamics \(V(t)-V^\pi=e^{-tL^\pi}(V(0)-V^\pi)\) governed by the Bellman semigroup \(\{e^{-tL^\pi}\}_{t\ge 0}\); the implicit-Euler resolvent \((I+hL^\pi)^{-1}\) is its discrete-time counterpart at horizon \(h\), with natural timescale \(1/\dgap\). The next two results state the semigroup norm bound and the iterated-resolvent representation underlying \cref{prop:resolvent-semigroup}; \IEVI{} (\cref{sec:algorithm}) realizes a finite truncation of the iterated-resolvent representation.

\begin{lemma}[Bellman-residual-flow semigroup norm]
\label[lemma]{lem:bellman-residual-flow-semigroup}
Let \(L\) be either \(L^\pi=I-\gamma \PKernelpi\) or \(\hat L^\pi=I-\gamma\PKernelpihat\). For every \(t\ge0\),
\[
\norm{\exp(-tL)}_\infty=e^{-\dgap t}.
\]
\end{lemma}

\begin{proof}
Write \(L=I-\gamma \PKernel_L\), where \(\PKernel_L\) is either \(\PKernelpi\) or \(\PKernelpihat\). Since \(-tI\) is a scalar multiple of the identity, it commutes with \(t\gamma \PKernel_L\), so
\[
\exp(-tL)
=
\exp(-tI+t\gamma \PKernel_L)
=
e^{-t}\exp(t\gamma \PKernel_L).
\]
The exponential series converges in operator norm. Since \(\PKernel_L\) is a Markov operator on \(\BX\), \(\norm{\PKernel_L}_\infty=1\), and submultiplicativity gives the upper bound
\[
\norm{\exp(t\gamma \PKernel_L)}_\infty
\le
\sum_{k=0}^\infty
\frac{(t\gamma)^k}{k!}
\norm{\PKernel_L}_\infty^k
=
e^{t\gamma}.
\]
The reverse inequality follows from the action on the constant function \(\mathbf{1}\). Since \(\PKernel_L\mathbf{1}=\mathbf{1}\), every power \(\PKernel_L^k\) fixes \(\mathbf{1}\), and therefore
\[
\begin{aligned}
\exp(t\gamma \PKernel_L)\mathbf{1}
&=
e^{t\gamma}\mathbf{1},\\
\norm{\exp(t\gamma \PKernel_L)}_\infty
&\ge
\frac{\norm{\exp(t\gamma \PKernel_L)\mathbf{1}}_\infty}{\norm{\mathbf{1}}_\infty}
=
e^{t\gamma}.
\end{aligned}
\]
Combining the upper and lower bounds gives
\[
\norm{\exp(t\gamma \PKernel_L)}_\infty=e^{t\gamma}.
\]
Multiplying by \(e^{-t}\) gives the claimed identity.
\end{proof}

\begin{remark}[Bellman semigroup as iterated resolvent]
\label{rem:bellman-semigroup-iterated-resolvent}
By the exponential formula \citep[Theorem~1.8.3]{Pazy1983},
\[
e^{-tL^\pi}
=
\lim_{n\to\infty}\left(I+\frac{t}{n}L^\pi\right)^{-n},
\]
so each backward-Euler step \((I+hL^\pi)^{-1}\) is one term of an iterated-resolvent discretization of the Bellman residual flow.
\end{remark}

\begin{proposition}[Resolvent stability]
\label[proposition]{prop:resolvent-semigroup}
For every \(h>0\),
\[
\begin{aligned}
K(h)^{-1}
&=
\frac{1}{h}
\int_0^{\infty} e^{-t/h}e^{-tL^\pi}\,dt,
\\
\hat K(h)^{-1}
&=
\frac{1}{h}
\int_0^{\infty} e^{-t/h}e^{-t\hat L^\pi}\,dt,
\end{aligned}
\]
where both integrals converge in operator norm on \(\BX\). Each resolvent is an exponentially weighted average of its Bellman semigroup with mean horizon \(h\). Consequently,
\[
\norm{K(h)^{-1}}_\infty
\le
\frac{1}{1+h\dgap},
\qquad
\norm{\hat K(h)^{-1}}_\infty
\le
\frac{1}{1+h\dgap}.
\]
\end{proposition}
\begin{proof}
Let \(L\in\{L^\pi,\hat L^\pi\}\). The operator \(A:=h^{-1}I+L\) is bounded, so \(-A\) generates the uniformly continuous semigroup \(\{e^{-tA}\}_{t\ge0}\). Since scalar multiples of the identity commute with \(L\), \(e^{-tA}=e^{-t/h}e^{-tL}\). By \cref{lem:bellman-residual-flow-semigroup},
\[
\norm{e^{-tA}}_\infty
\le
e^{-(h^{-1}+\dgap)t}.
\]
Thus the integral below converges in operator norm. Because \(A\) is bounded, \(t\mapsto e^{-tA}\) is norm-differentiable in \(\mathcal L(\BX)\), with derivative \(-Ae^{-tA}=-e^{-tA}A\). Integrating \(-\frac{d}{dt}e^{-tA}=Ae^{-tA}=e^{-tA}A\) over \([0,T]\) gives
\[
A\int_0^T e^{-tA}\,dt
=
\left(\int_0^T e^{-tA}\,dt\right)A
=
I-e^{-TA}.
\]
The boundary term vanishes in operator norm because
\[
\norm{e^{-TA}}_\infty
\le
e^{-(h^{-1}+\dgap)T}
\to0.
\]
Hence \(A^{-1}=\int_0^{\infty}e^{-tA}\,dt\), and therefore
\[
\left(h^{-1}I+L\right)^{-1}
=
\int_0^\infty e^{-t/h}e^{-tL}\,dt.
\]
Multiplying both sides by \(h^{-1}\) and using \(K(h)=I+hL^\pi\) and \(\hat K(h)=I+h\hat L^\pi\) yields the two claimed representations. The norm bounds follow by taking \(\lVert\cdot\rVert_\infty\) inside the integral and applying \(\lVert e^{-tL}\rVert_\infty=e^{-\dgap t}\).
\end{proof}

The same bound is also derived in \cref{lem:resolvent-defect} via Neumann series. The proposition supplies the stability bound used below: both resolvents contract uniformly in supremum norm, and the surrogate resolvent has the same unconditional bound as the true one.

For Control, the model-error scalar used in the body is the worst action-wise transition discrepancy
\[
\Einf
:=
\gamma\sup_{a\in\cA}\norm{\PKernelhat^a-\PKernel^a}_\infty.
\]
This quantity is the supremum of the induced policy-evaluation model errors over stationary policies; the supremum need not be attained.

\begin{proposition}[Action-wise model-error equivalence]
\label[proposition]{prop:control-error-equivalence}
Let \(\Pi\) be the set of stationary stochastic policies and define
\[
E_\Pi:=\sup_{\pi\in\Pi}\norm{\gamma(\PKernelpihat-\PKernelpi)}_\infty.
\]
Then \(E_\Pi=\Einf\).
\end{proposition}

\begin{proof}
For every stationary policy \(\pi\) and every \(V\in\BX\) with \(\norm{V}_\infty\le1\),
\[
\bigl(\gamma(\PKernelpihat-\PKernelpi)V\bigr)(x)
=
\gamma\int_{\cA}\bigl((\PKernelhat^a-\PKernel^a)V\bigr)(x)\,\pi(da\mid x).
\]
Taking absolute values gives
\[
\begin{aligned}
\abs*{\bigl(\gamma(\PKernelpihat-\PKernelpi)V\bigr)(x)}
&\le
\gamma\int_{\cA}\abs*{\bigl((\PKernelhat^a-\PKernel^a)V\bigr)(x)}\,\pi(da\mid x)
\\
&\le
\gamma\int_{\cA}\sup_{b\in\cA}\norm{\PKernelhat^b-\PKernel^b}_\infty\,\pi(da\mid x)
=
\Einf.
\end{aligned}
\]
Taking the supremum over \(x\in\cX\) and \(\norm{V}_\infty\le1\) yields
\[
\norm{\gamma(\PKernelpihat-\PKernelpi)}_\infty\le\Einf,
\]
and then \(E_\Pi\le\Einf\).

Conversely, fix \(\eta>0\). By the definition of the supremum over \(\cA\), choose \(a_\eta\in\cA\) such that
\[
\gamma\norm{\PKernelhat^{a_\eta}-\PKernel^{a_\eta}}_\infty
\ge
\Einf-\eta.
\]
Let \(\pi_{a_\eta}\) be the deterministic policy that selects \(a_\eta\) at every state. Then
\[
E_\Pi
\ge
\norm{\gamma(\PKernelhat^{\pi_{a_\eta}}-\PKernel^{\pi_{a_\eta}})}_\infty
=
\gamma\norm{\PKernelhat^{a_\eta}-\PKernel^{a_\eta}}_\infty
\ge
\Einf-\eta.
\]
Since \(\eta>0\) is arbitrary, \(E_\Pi\ge\Einf\). Thus \(E_\Pi=\Einf\).
\end{proof}

Recall from \cref{sec:setup} the Bellman optimality residual $\BR^\star(V):=\Tstar V-V$.

\begin{lemma}[Optimality residual-error bounds]
\label[lemma]{lem:optimality-residual-error}
For every \(V\in\BX\),
\[
\frac{1}{1+\gamma}\norm{\BR^\star(V)}_\infty
\le
\norm{V-V^\star}_\infty
\le
\frac{1}{\dgap}\norm{\BR^\star(V)}_\infty.
\]
\end{lemma}

\begin{proof}
Using \(V^\star=\Tstar V^\star\), decompose
\[
\BR^\star(V)
=
\Tstar V-\Tstar V^\star+V^\star-V.
\]
For the upper error bound, the reverse triangle inequality and the \(\gamma\)-contraction of \(\Tstar\) give
\[
\begin{aligned}
\norm{\BR^\star(V)}_\infty
&\ge
\norm{V^\star-V}_\infty
-
\norm{\Tstar V-\Tstar V^\star}_\infty\\
&\ge
\norm{V^\star-V}_\infty
-
\gamma\norm{V-V^\star}_\infty\\
&=
\dgap\norm{V-V^\star}_\infty.
\end{aligned}
\]
For the lower error bound, the triangle inequality gives
\[
\norm{\BR^\star(V)}_\infty
\le
\norm{\Tstar V-\Tstar V^\star}_\infty
+
\norm{V^\star-V}_\infty
\le
(1+\gamma)\norm{V-V^\star}_\infty.
\]
\end{proof}

\Cref{lem:optimality-residual-error} is the residual certificate used by the adaptive Control analogue in \cref{app:adaptive-control}.


\section{Numerical stiffness of the Bellman residual flow}
\label[appsec]{app:general_stiffness}

\subsection{Exact stiffness ratios for general state spaces}

This subsection gives the \(L_\infty\) stiffness-ratio calculation used in
\cref{sec:BRFlow}. The state space \((\cX,\Sigma)\) is measurable and all
singletons are measurable.

\begin{proposition}[Exact stiffness ratio for Policy Evaluation]
\label[proposition]{prop:linear_stiffness}
Fix an arbitrary policy \(\pi\). Let \(L^\pi\) act on \(\BX\) and define
\[
L^\pi=I-\gamma\PKernelpi,
\qquad
p_{\inf}:=\inf_{x\in\cX}\PKernelpi(\{x\}\mid x).
\]
Then
\[
\begin{gathered}
\rho_{\mathrm{stiff}}(L^\pi)
:=
\norm{L^\pi}_\infty\norm{(L^\pi)^{-1}}_\infty
=
\frac{1+\gamma-2\gamma p_{\inf}}{1-\gamma}.
\end{gathered}
\]
\end{proposition}

\begin{proof}
The inverse norm is exact. Since \(\PKernelpi\) is a Markov operator and
\(\gamma\in[0,1)\), the Neumann series gives
\[
(L^\pi)^{-1}
=
\sum_{t=0}^\infty \gamma^t(\PKernelpi)^t,
\qquad
\norm{(L^\pi)^{-1}}_\infty
\le
\frac{1}{1-\gamma}.
\]
The constant-one function \(\mathbf{1}\) satisfies
\[
\begin{gathered}
(L^\pi)^{-1}\mathbf{1}
=
\frac{1}{1-\gamma}\mathbf{1},
\qquad
\norm{\mathbf{1}}_\infty=1,
\qquad
\norm{(L^\pi)^{-1}}_\infty=\frac{1}{1-\gamma}.
\end{gathered}
\]

It remains to compute \(\norm{L^\pi}_\infty\). Fix
\(\norm{V}_\infty\le1\) and \(x\in\cX\), and write
\[
p(x):=\PKernelpi(\{x\}\mid x).
\]
Splitting the transition integral at \(\{x\}\) gives
\[
(L^\pi V)(x)
=
V(x)(1-\gamma p(x))
-\gamma\int_{\cX\setminus\{x\}}V(y)\,\PKernelpi(dy\mid x).
\]
Since \(1-\gamma p(x)>0\), the bound \(\abs{V(y)}\le1\) gives
\[
\abs{(L^\pi V)(x)}
\le
1-\gamma p(x)+\gamma(1-p(x))
=
1+\gamma-2\gamma p(x).
\]
Taking the supremum over \(x\) yields
\[
\norm{L^\pi}_\infty
\le
1+\gamma-2\gamma p_{\inf}.
\]

For the reverse inequality, fix \(\epsilon>0\). By the definition of the
infimum, choose \(x_\epsilon\in\cX\) with
\(p(x_\epsilon)<p_{\inf}+\epsilon\). The test function
\[
V_\epsilon(y)
:=
\begin{cases}
1, & y=x_\epsilon,\\
-1, & y\ne x_\epsilon
\end{cases}
\]
belongs to \(\BX\), because singletons are measurable, and
\(\norm{V_\epsilon}_\infty=1\). At \(x_\epsilon\),
\[
\begin{aligned}
(L^\pi V_\epsilon)(x_\epsilon)
&=
1-\gamma p(x_\epsilon)
-\gamma\int_{\cX\setminus\{x_\epsilon\}}(-1)\,\PKernelpi(dy\mid x_\epsilon)\\
&=
1+\gamma-2\gamma p(x_\epsilon).
\end{aligned}
\]
This gives
\[
\norm{L^\pi}_\infty
\ge
1+\gamma-2\gamma p(x_\epsilon)
\ge
1+\gamma-2\gamma(p_{\inf}+\epsilon).
\]
Letting \(\epsilon\downarrow0\) gives
\(\norm{L^\pi}_\infty\ge1+\gamma-2\gamma p_{\inf}\). Multiplying the two
operator norms proves the stiffness-ratio identity. If \(p_{\inf}<1\) and
\(\delta_\pi:=1-p_{\inf}\), then
\[
\rho_{\mathrm{stiff}}(L^\pi)
=
1+\frac{2\gamma\delta_\pi}{1-\gamma}
\to\infty
\qquad\text{as }\gamma\uparrow1.
\]
\end{proof}

\begin{proposition}[Exact stiffness ratio for Control]
\label{prop:nonlinear_stiffness}
Let
\[
F(V):=V-\Tstar V=-\BR^\star(V)
\]
on \(\BX\). Let \(L_F\) and \(M_F\) be the optimal constants satisfying
\[
\begin{aligned}
\norm{F(V)-F(U)}_\infty
&\le
L_F\norm{V-U}_\infty,
\\
\norm{V-U}_\infty
&\le
M_F\norm{F(V)-F(U)}_\infty.
\end{aligned}
\]
Set \(\rho_{\mathrm{stiff}}(F):=L_FM_F\) and
\(p_{\inf}^\star:=\inf_{x\in\cX,\;a\in\cA}\PKernel^a(\{x\}\mid x)\).
Then
\[
\rho_{\mathrm{stiff}}(F)
=
\frac{1+\gamma-2\gamma p_{\inf}^\star}{1-\gamma}.
\]
\end{proposition}

\begin{proof}
For the inverse constant, write \(D:=V-U\). The optimality operator is a
\(\gamma\)-contraction in \(\norm{\cdot}_\infty\), so
\[
\begin{aligned}
\norm{F(V)-F(U)}_\infty
&=
\norm{D-(\Tstar V-\Tstar U)}_\infty\\
&\ge
\norm{D}_\infty-\norm{\Tstar V-\Tstar U}_\infty\\
&\ge
(1-\gamma)\norm{D}_\infty.
\end{aligned}
\]
This gives \(M_F\le(1-\gamma)^{-1}\). Equality follows by taking
\(U=0\) and \(V=c\mathbf{1}\) with \(c>0\). Since
\[
\begin{aligned}
\Tstar(c\mathbf{1})
&=
\Tstar0+\gamma c\mathbf{1},\\
F(c\mathbf{1})-F(0)
&=
c(1-\gamma)\mathbf{1},
\end{aligned}
\]
and \(M_F=(1-\gamma)^{-1}\).

For the forward constant, fix \(x\in\cX\), \(\eta>0\), and
\(D:=V-U\). Choose \(a_V\in\cA\) with
\[
(\Tstar V)(x)
\le
R^{a_V}(x)+\gamma(\PKernel^{a_V}V)(x)+\eta.
\]
Evaluating \(\Tstar U\) at the same action gives
\[
(\Tstar V)(x)-(\Tstar U)(x)
\le
\gamma(\PKernel^{a_V}D)(x)+\eta.
\]
The same argument with \(U\) and \(V\) interchanged gives an action
\(a_U\) such that
\[
\begin{aligned}
(\Tstar U)(x)-(\Tstar V)(x)
&\le
\gamma(\PKernel^{a_U}(-D))(x)+\eta,\\
F(V)(x)-F(U)(x)
&=
D(x)-((\Tstar V)(x)-(\Tstar U)(x)),
\end{aligned}
\]
so the two one-sided bounds imply
\[
\abs{F(V)(x)-F(U)(x)}
\le
\sup_{a\in\cA}
\abs{D(x)-\gamma(\PKernel^aD)(x)}
+\eta.
\]
Letting \(\eta\downarrow0\), applying the singleton-isolation estimate from
\cref{prop:linear_stiffness} to each action kernel, and taking the supremum
over \(x\) gives
\[
L_F\le1+\gamma-2\gamma p_{\inf}^\star.
\]

For the reverse inequality, fix \(\epsilon>0\) and choose
\((x_\epsilon,a_\epsilon)\) such that
\[
\PKernel^{a_\epsilon}(\{x_\epsilon\}\mid x_\epsilon)
<
p_{\inf}^\star+\epsilon.
\]
Let \(U=0\) and, for \(c>0\), define
\[
V_c(y)
:=
\begin{cases}
-c, & y=x_\epsilon,\\
c, & y\ne x_\epsilon.
\end{cases}
\]
Then \(\norm{V_c-U}_\infty=c\). The action \(a_\epsilon\) gives
\[
(\Tstar V_c)(x_\epsilon)
\ge
R^{a_\epsilon}(x_\epsilon)
+\gamma c
\left(1-2\PKernel^{a_\epsilon}(\{x_\epsilon\}\mid x_\epsilon)\right).
\]
Therefore
\[
\begin{aligned}
F(V_c)(x_\epsilon)-F(U)(x_\epsilon)
&=
-c-(\Tstar V_c)(x_\epsilon)+(\Tstar0)(x_\epsilon)\\
&\le
-c\left(1+\gamma
-2\gamma\PKernel^{a_\epsilon}(\{x_\epsilon\}\mid x_\epsilon)\right)
+\Delta_R,
\end{aligned}
\]
where
\[
\Delta_R:=(\Tstar0)(x_\epsilon)-R^{a_\epsilon}(x_\epsilon)
\]
is independent of \(c\). For large enough \(c\), the right side is
negative. Taking absolute values and dividing by \(c\) gives
\[
\frac{\norm{F(V_c)-F(U)}_\infty}{\norm{V_c-U}_\infty}
\ge
1+\gamma
-2\gamma\PKernel^{a_\epsilon}(\{x_\epsilon\}\mid x_\epsilon)
-\frac{\Delta_R}{c}.
\]
Let \(c\to\infty\) and then \(\epsilon\downarrow0\). This gives
\[
L_F\ge1+\gamma-2\gamma p_{\inf}^\star.
\]
Multiplying \(L_F\) by \(M_F\) proves the claimed stiffness ratio. If
\(p_{\inf}^\star<1\) and \(\delta_\star:=1-p_{\inf}^\star\), then
\[
\rho_{\mathrm{stiff}}(F)
=
1+\frac{2\gamma\delta_\star}{1-\gamma}
\to\infty
\qquad\text{as }\gamma\uparrow1.
\]
\end{proof}

\subsection{A two-state stiffness example}
\label[appsec]{app:two-state-stiffness}
\label{sec:two-state-stiffness}

We give the two-state PE example referenced in \cref{sec:implicit-integration-stiffness}, on which explicit and implicit Euler admit a closed-form supremum-norm analysis.
Consider an MDP with the state space \(\cX=\{x_1,x_2\}\), a single action (so PE and Control coincide), deterministic transitions that swap
states (\(x_1\to x_2\) and \(x_2\to x_1\) with probability \(1\)), and
rewards \(r(x_1)=1\), \(r(x_2)=0\); that is,
$\PKernelpi=\left[ \begin{smallmatrix}0&1\\1&0\end{smallmatrix} \right]$
and $r^\pi=(1,0)^\top$.
The linear operator \(L^\pi=I-\gamma\PKernelpi\) is diagonal in the
modal basis \(e_\pm=(1,\pm 1)^\top\):
$L^\pi e_+=\dgap\,e_+$ and $L^\pi e_-=(1+\gamma)\,e_-$.
The reward decomposes evenly across the two modes,
\(r^\pi=\tfrac12 e_+ + \tfrac12 e_-\), so starting from \(V_0=0\) the
initial error excites both.

\paragraph{Explicit Euler.}
The explicit-Euler step \(V_{k+1}=V_k+h\BR(V_k)\) yields the error
recursion \(V_{k+1}-V^\pi=(I-hL^\pi)(V_k-V^\pi)\).
For this MDP, $\norm{I-hL^\pi}_\infty=\abs{1-h}+h\gamma$. The recursion
is a strict contraction precisely for \(0<h<2/(1+\gamma)\); inside that
stable range the modulus is minimized at \(h=1\) with value \(\gamma\), which is the conventional \(\VI{}\) step. Every horizon-scale choice
\(h\asymp 1/\dgap\) leaves the stable range as \(\gamma\uparrow 1\).

\paragraph{Implicit Euler.}
The implicit-Euler step yields the error recursion
\(V_{k+1}-V^\pi=(I+hL^\pi)^{-1}(V_k-V^\pi)\). A direct row-sum
calculation (\cref{app:two-state-stiffness-calculation}) gives
\begin{equation}
\label{eq:two-state-implicit}
\norm{(I+hL^\pi)^{-1}}_\infty=\frac{1}{1+h\dgap}
\qquad\text{for every } h>0,
\end{equation}
so the horizon-scale choice \(h=1/\dgap\) yields modulus
\(1/2\) regardless of \(\gamma\).

\paragraph{What the example shows.}
The two eigenvalues of \(L^\pi\) sit at separated scales: the slow mode
\(e_+\) at \(\dgap\), which sets the horizon scale, and the fast mode
\(e_-\) at \(1+\gamma\), which is bounded away from zero. Their ratio
\((1+\gamma)/\dgap\) is the \emph{stiffness ratio} of
\(L^\pi\) and diverges as \(\gamma\uparrow 1\). Explicit Euler
propagates errors by the single multiplier \(I-hL^\pi\), so the fast
eigenvalue caps the admissible step size and no stable step achieves a
supremum-norm modulus below \(\gamma\). Implicit Euler instead inverts
\(I+hL^\pi\); the inverse acts on the constant function (a slow-mode
eigenvector) as multiplication by \(1/(1+h\dgap)\), and that same
factor controls the entire supremum norm. Inverting the operator rather
than multiplying by it removes the fast mode's cap on the step size,
the standard numerical-analysis remedy for stiffness~\citep[Ch.~IV]{HairerWanner1996}.


\subsubsection{Calculation of the two-state Bellman-residual-flow stiffness}
\label[appsec]{app:two-state-stiffness-calculation}

We verify the two-state calculation used above. Consider the single-action two-state MDP
with
\[
\PKernelpi=
\begin{bmatrix}
0 & 1\\
1 & 0
\end{bmatrix},
\qquad
r^\pi=(1,0)^\top,
\qquad
L^\pi=I-\gamma\PKernelpi=
\begin{bmatrix}
1 & -\gamma\\
-\gamma & 1
\end{bmatrix}.
\]
Policy Evaluation and Control coincide because there is only one action.

\paragraph{Mode decomposition and fixed point.}
Let
\[
e_+=(1,1)^\top,
\qquad
e_-=(1,-1)^\top.
\]
Then \(\PKernelpi e_+=e_+\) and \(\PKernelpi e_-=-e_-\). It follows that
\[
L^\pi e_+=\dgap e_+,
\qquad
L^\pi e_-=(1+\gamma)e_-.
\]
For any reward vector, write the value error as \(e(t):=V(t)-V^\pi=(e_1(t),e_2(t))^\top\). It decomposes into a uniform component and a difference component:
\[
e(t)=\underbrace{\frac{e_1(t)+e_2(t)}{2}}_{a(t)}e_+
+\underbrace{\frac{e_1(t)-e_2(t)}{2}}_{b(t)}e_-.
\]
The transition operator swaps the two entries, preserving the uniform component and reversing the difference component. Consequently, \(\dot e=-L^\pi e\) gives
\[
\dot a=-(1-\gamma)a,
\qquad
\dot b=-(1+\gamma)b.
\]
Equivalently, \(e(t)=e^{-tL^\pi}e(0)\). Thus, the \(e_+\) mode decays at rate \(\dgap\), while the \(e_-\) mode decays at rate \(1+\gamma\). Reducing the uniform component by a fixed factor requires continuous time of order \(1/\dgap\), while the difference component decays on a timescale that remains bounded as \(\gamma\to1\). The ratio between the fast and slow rates is
\[
\frac{1+\gamma}{\dgap},
\]
which diverges as \(\gamma\uparrow 1\).

The reward decomposes as \(r^\pi=(1,0)^\top=\frac12 e_+ + \frac12 e_-\).
Therefore
\[
V^\star=V^\pi=(L^\pi)^{-1}r^\pi
=
\frac{1}{2\dgap}e_+
+
\frac{1}{2(1+\gamma)}e_-.
\]
From \(V_0=0\), the initial error \(-V^\pi\) has both a slow
horizon-scale component and a fast alternating component.

The same separation appears in the exact \(L_\infty\) stiffness ratio
of \(L^\pi\). Since the induced \(L_\infty\) matrix norm is the maximum
absolute row sum, \(\norm{L^\pi}_\infty=1+\gamma\). The inverse is
\[
(L^\pi)^{-1}
=
\frac{1}{1-\gamma^2}
\begin{bmatrix}
1 & \gamma\\
\gamma & 1
\end{bmatrix},
\]
so \(\norm{(L^\pi)^{-1}}_\infty=(1+\gamma)/(1-\gamma^2)=1/\dgap\), and
\[
\rho_{\mathrm{stiff}}(L^\pi)
=
\norm{L^\pi}_\infty\norm{(L^\pi)^{-1}}_\infty
=
\frac{1+\gamma}{\dgap}.
\]

\paragraph{Explicit Euler.}
For the Bellman residual flow \(\dot V=r^\pi-L^\pi V\), the explicit-Euler step with step
size \(h\) is
\[
V_{k+1}=V_k+h(r^\pi-L^\pi V_k).
\]
Subtracting the fixed point \(V^\pi\), which satisfies \(r^\pi-L^\pi V^\pi=0\),
gives the error recursion and its matrix form:
\[
\begin{aligned}
V_{k+1}-V^\pi
&=
(I-hL^\pi)(V_k-V^\pi),
\\
I-hL^\pi
&=
\begin{bmatrix}
1-h & h\gamma\\
h\gamma & 1-h
\end{bmatrix}.
\end{aligned}
\]
The induced norm is \(\norm{I-hL^\pi}_\infty=\abs{1-h}+h\gamma\).
The step is a strict contraction in supremum norm if and only if this
quantity is less than \(1\).

If \(0<h\le1\), then
\[
\abs{1-h}+h\gamma
=
1-h+h\gamma
=
1-h\dgap.
\]
This is less than \(1\) for every \(h\in(0,1]\), and it is decreasing on
this interval. Its minimum over \(0<h\le1\) occurs at \(h=1\), where the
modulus is
\[
1-\dgap=\gamma.
\]

If \(h>1\), then
\[
\abs{1-h}+h\gamma
=
h-1+h\gamma
=
h(1+\gamma)-1.
\]
The strict-contraction condition is \(h(1+\gamma)-1<1\), or
\(h<2/(1+\gamma)\).
On the interval \(h>1\), the function \(h(1+\gamma)-1\) is increasing,
and its limit as \(h\downarrow1\) is \(\gamma\). No \(h>1\) gives a
contraction modulus smaller than \(\gamma\).

Combining the two cases, explicit Euler is a strict supremum-norm
contraction if and only if
\[
0<h<\frac{2}{1+\gamma},
\]
and the minimizer of the contraction modulus over all such steps is
\(h=1\), with modulus \(\gamma\). At \(h=1\), the update is
\(V_{k+1}=V_k+\BR(V_k)=T^\pi V_k\), which is ordinary \(\VI{}\).

\paragraph{Implicit Euler.}
A component with decay rate \(\lambda\) is multiplied by \(1/(1+h\lambda)\) under implicit Euler, whereas explicit Euler multiplies it by \(1-h\lambda\). Both error components are therefore damped by implicit Euler for every \(h>0\).
The implicit-Euler step and its linear system form are
\[
\begin{aligned}
V_{k+1}=V_k+h(r^\pi-L^\pi V_{k+1}),
&\qquad
(I+hL^\pi)V_{k+1}=V_k+hr^\pi.
\end{aligned}
\]
Subtracting the fixed point gives the error recursion and the matrices
needed below:
\[
\begin{aligned}
V_{k+1}-V^\pi
&=
(I+hL^\pi)^{-1}(V_k-V^\pi),
\\
I+hL^\pi
&=
\begin{bmatrix}
1+h & -h\gamma\\
-h\gamma & 1+h
\end{bmatrix},
\\
(I+hL^\pi)^{-1}
&=
\frac{1}{(1+h)^2-(h\gamma)^2}
\begin{bmatrix}
1+h & h\gamma\\
h\gamma & 1+h
\end{bmatrix}.
\end{aligned}
\]
For \(h>0\) and \(\gamma\in(0,1)\), all entries of this inverse are
nonnegative. Its induced supremum norm is its row sum:
\[
\begin{aligned}
\norm{(I+hL^\pi)^{-1}}_\infty
&=
\frac{1+h+h\gamma}{(1+h)^2-(h\gamma)^2}
\\
&=
\frac{1+h(1+\gamma)}
{(1+h-h\gamma)(1+h+h\gamma)}
\\
&=
\frac{1+h(1+\gamma)}
{(1+h\dgap)(1+h(1+\gamma))}
\\
&=
\frac{1}{1+h\dgap}.
\end{aligned}
\]
The implicit-Euler step is a strict supremum-norm contraction for every
\(h>0\). With \(h=1/\dgap\), its contraction modulus is
\[
\frac{1}{1+(1/\dgap)\dgap}
=
\frac12.
\]

\begin{figure}[!t]
\centering
\includegraphics[width=\linewidth]{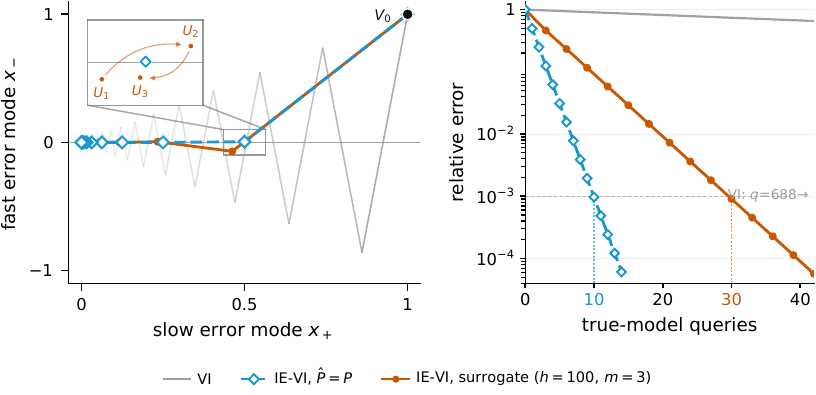}
\caption{Two-state swap MDP at \(\gamma=0.99\), \(h=100\). \textbf{(a)}~Modal coordinates \((x_+,x_-)\): \VI{} (grey, rendered at contraction \(0.86\) for legibility) zigzags in \(\abs{x_-}\le x_+\); exact \IEVI{} with \(\PKernelpihat=\PKernelpi\) (open blue diamonds, dashed) lands at \(x_-=1/200\), next to the slow eigenvector \(x_-=0\), in one outer step; surrogate \IEVI{} with the asymmetric self-loop \(a=0.6,b=0\) and \(m=3\) (orange filled circles) reaches a nearby point in three inner defect-correction rounds. \textbf{(b)}~Relative \(L_\infty\) value-function error against charged true-model queries; the \(10^{-3}\) threshold is crossed at \(q=10\) for exact \IEVI{}, \(q=30\) for surrogate \IEVI{}, and \(q=688\) for \VI{}. The rendering choice, inset details, and closed-form derivation of the three crossings are described below and in \cref{eq:two-state-surrogate-slow-mode}.}
\label{fig:two-state-modal}
\end{figure}

\paragraph{Asymmetric self-loop surrogate (figure construction).}
\Cref{fig:two-state-modal} renders \VI{}, exact \IEVI{} (\(\PKernelpihat=\PKernelpi\),
\(m=1\)), and \IEVI{} with an asymmetric self-loop surrogate on this MDP, all
in modal coordinates \((x_+,x_-)\) defined by the basis
\(e_+=(1,1)^\top, e_-=(1,-1)^\top\). The surrogate transition operator is
\[
\PKernelpihat
=
\begin{bmatrix}
a & 1-a\\
1-b & b
\end{bmatrix},
\qquad a=0.6,\quad b=0,
\]
so state \(x_1\) self-loops with probability \(a=0.6\) under \(\PKernelpihat\)
while state \(x_2\) keeps the true swap dynamics. Because
\(\PKernelpihat\neq\PKernelpi\), the surrogate resolvent \(\hat K(h)^{-1}\) is not
the true resolvent; the algorithm closes the gap through the \(m\) inner
defect-correction rounds of \cref{alg:ievi-pe}. With \(\PKernelpihat=\PKernelpi\),
\(m=1\) recovers the exact implicit-Euler step.

The figure uses \(\gamma=0.99\) (so \(\dgap=10^{-2}\)), \(h=1/\dgap=100\),
and \(m=3\). In the phase portrait, the grey \VI{} trajectory is rendered
with contraction \(0.86\) for legibility: step \(n\) is drawn at
\((0.86^n,(-1)^n0.86^n)\) in these coordinates, preserving the cone shape
\(\abs{x_-}\le x_+\). The true \(\gamma=0.99\) trajectory would need
\(\sim 300\) zigzags to fill the same viewport. The floating inset zooms into the box of the left panel
and shows the three inner iterates \(U_1,U_2,U_3\) and the exact-resolvent
target. The inset's vertical axis is restricted to \([-0.3,0.3]\) so the
\(x_-=0\) reference line crosses its geometric midline; within this symmetric
viewport the inner-iterate vertical positions are placed illustratively, and
the algorithm and parameter choices are unchanged.

The right panel plots the relative \(L_\infty\) value-function error
\(\|V_k-V^\star\|_\infty/\|V_0-V^\star\|_\infty\) against charged true-model
queries. Once IE-VI's first outer step kills the fast mode, the slow
eigenvector dominates this norm, so the curves track \(\gamma^q\) for \VI{}
and \(2^{-q}\) for exact \IEVI{} with \(h=1/\dgap\); surrogate \IEVI{} uses
the same \(m=3\) recurrence as the left panel, with outer iterate \(k\)
plotted at query count \(q=mk\). At the \(10^{-3}\) threshold, exact
\IEVI{} crosses at \(q=10\), surrogate \IEVI{} crosses at \(q=30\), and
\VI{} crosses at \(q=688\).

\paragraph{Closed-form slow-mode contraction with the asymmetric surrogate.}
\label{para:two-state-surrogate-analysis}
This paragraph gives a closed form for the \IEVI{} error operator on the
two-state swap MDP with the surrogate above and recovers
\cref{fig:two-state-modal}'s three threshold-crossings analytically.

\emph{Modal action of \(\PKernelpihat\).} Every two-state stochastic
matrix fixes \(e_+\) with eigenvalue \(1\), so \(\PKernelpihat\) and
\(\PKernelpi\) share the slow eigenpair. In the modal basis,
\[
\PKernelpihat
=
\begin{bmatrix}
1 & a-b\\
0 & a+b-1
\end{bmatrix},
\qquad
\PKernelpi-\PKernelpihat
=
\begin{bmatrix}
0 & -(a-b)\\
0 & -(a+b)
\end{bmatrix}.
\]
Both are upper-triangular; the surrogate's fast-mode eigenvalue is
\(a+b-1\), and its modal coupling is \(a-b\).

\emph{Modal action of \(\hat K(h)^{-1}\).} Set
\(\hat\beta:=1+\gamma(1-a-b)\), the fast-mode eigenvalue of
\(\hat L^\pi:=I-\gamma\PKernelpihat\). Then \(\hat K(h)^{-1}\) is also
upper-triangular in the modal basis,
\[
\hat K(h)^{-1}
=
\begin{bmatrix}
\dfrac{1}{1+h\dgap}
&
\dfrac{h\gamma(a-b)}{(1+h\dgap)(1+h\hat\beta)}\\[4pt]
0 & \dfrac{1}{1+h\hat\beta}
\end{bmatrix},
\]
and its \((+,+)\) entry equals the exact-resolvent slow-mode rate
\(1/(1+h\dgap)\) of \cref{prop:resolvent-semigroup}, recovered without
appeal to any surrogate-quality assumption.

\emph{Linear error operator.} The \IEVI{} error
\(e_k:=V_k-V^\pi\) satisfies \(e_{k+1}=\mathsf M_m\,e_k\). Define
\[
A:=\hat K(h)^{-1},
\qquad
B:=h\gamma(\PKernelpi-\PKernelpihat).
\]
The polynomial comes from the inner error recurrence. Put
\(\tilde e_j:=U_j-V^\pi\). Subtracting the fixed-point identity for \(V^\pi\)
from the shifted-reward equation for \(U_j\) gives
\[
\tilde e_j=Ae_k+AB\tilde e_{j-1},
\qquad
\tilde e_0=e_k.
\]
Unrolling this recurrence through \(m\) inner rounds yields
\[
\mathsf M_m
=
(AB)^m+\sum_{j=0}^{m-1}(AB)^jA.
\]
In modal coordinates both \(A\) and \(B\) are upper-triangular and the
\((+,+)\) entry of \(B\) is zero, so for every \(m\ge 1\),
\begin{equation}
\label{eq:two-state-surrogate-slow-mode}
[\mathsf M_m]_{++}=\frac{1}{1+h\dgap}.
\end{equation}
The slow mode contracts at the exact-implicit rate \(1/(1+h\dgap)\)
per outer step, irrespective of the surrogate's fast-mode eigenvalue
\(a+b-1\) or modal coupling \(a-b\); only the fast-mode entry and the
fast--slow off-diagonal of \(\mathsf M_m\) are surrogate-dependent.

\emph{Specialization at the figure's parameters.} For
\(a=0.6,b=0,\gamma=0.99,h=100,m=3\),
\[
\mathsf M_3
=
\begin{bmatrix}
1/2 & -7.50\\
0 & -7.0\times 10^{-2}
\end{bmatrix}
\quad
\text{(modal basis).}
\]
The figure normalizes by the initial modal coordinates of
\(V_0-V^\pi\); under this normalization \(\mathsf M_3\) becomes
\(\Bigl[\begin{smallmatrix}1/2 & -3.77\times 10^{-2}\\[2pt]
0 & -7.0\times 10^{-2}\end{smallmatrix}\Bigr]\), and iterating from
\((x_+(0),x_-(0))=(1,1)\),
\[
\abs{x_+(k)}=1,\ 0.462,\ 0.234,\ 0.117,\ 0.058,\ \ldots,
\]
the surrogate sequence in panel (b).

\emph{Threshold-crossings at \(10^{-3}\).} The relative \(L_\infty\)
error tracks \(\abs{x_+}\) once the fast component is small.
\(\VI{}\) contracts at rate \(\gamma\) per query, so
\(q=\lceil\log(10^{-3})/\log\gamma\rceil=688\); exact \IEVI{}
\((\PKernelpihat=\PKernelpi,m=1)\) contracts at \(1/2\) per query, giving
\(q=\lceil\log_2(10^3)\rceil=10\); surrogate \IEVI{} contracts at
\(1/2\) per outer step at \(m=3\) charged queries per outer step,
giving \(q=30\).


\section{Exact shifted-reward derivation}
\label[appsec]{app:shifted-reward}

This appendix expands the algebra used in \cref{alg:ievi-pe}. The exact implicit-Euler policy-evaluation step solves
\[
\begin{alignedat}{2}
K(h)Z_h^\pi(V_k)&=V_k+hr^\pi,
&\qquad
K(h)&:=I+hL^\pi.
\end{alignedat}
\]
Write \(b_k:=V_k+hr^\pi\). Since
\[
\begin{aligned}
\hat K(h)&:=I+h\hat L^\pi=(1+h)I-h\gamma\PKernelpihat,\\
D^\pi&:=L^\pi-\hat L^\pi=\gamma(\PKernelpihat-\PKernelpi),\\
K(h)&=\hat K(h)+hD^\pi,
\end{aligned}
\]
the corresponding defect-correction step solves
\[
\begin{aligned}
\hat K(h)U_{j+1}
&=b_k-hD^\pi U_j
\\
&=
V_k+h\bigl(r^\pi+\gamma(\PKernelpi-\PKernelpihat)U_j\bigr)
\\
&=
V_k+h\Delta^\pi(U_j).
\end{aligned}
\]
Dividing by \(1+h\) yields the surrogate Bellman equation as the operator identity on \(\BX\), with \(\gamma_h:=h\gamma/(1+h)\):
\[
\begin{aligned}
\left(I-\gamma_h\PKernelpihat\right)U_{j+1}
&=
\tilde r[V_k,U_j],
\\
\tilde r[V,U]
&=
\frac{1}{1+h}V
+\frac{h}{1+h}\Delta^\pi(U),
\end{aligned}
\]
where \(\Delta^\pi(U):=r^\pi+\gamma(\PKernelpi-\PKernelpihat)U\). Thus each inner round computes the value function of a surrogate MDP on \(\BX\), with a shifted reward and effective discount \(\gamma_h\).

\begin{proposition}[Truncated computation of the implicit step]
\label[proposition]{prop:truncated-solve}
Let \(Y^\pi:=-h\hat K(h)^{-1}D^\pi\). After \(m\) inner rounds,
\[
V_{k+1}
=
V_k+h
\left(\sum_{j=0}^{m-1}(Y^\pi)^j\right)
\hat K(h)^{-1}\BR(V_k).
\]
\end{proposition}

Equivalently, the inner loop computes a truncated Neumann expansion of the true resolvent based at the surrogate resolvent. Let \(Z_h^\pi(V_k)\) be the exact implicit-Euler target. The error recursion
\[
U_m-Z_h^\pi(V_k)=(Y^\pi)^m\bigl(V_k-Z_h^\pi(V_k)\bigr)
\]
and the factorization \(K(h)=\hat K(h)(I-Y^\pi)\) give
\[
\bigl(I-(Y^\pi)^m\bigr)K(h)^{-1}
=
\left(\sum_{j=0}^{m-1}(Y^\pi)^j\right)\hat K(h)^{-1}.
\]
The \(m\) inner rounds compute the first \(m\) terms of the Neumann expansion of \(K(h)^{-1}\), with truncation operator \((Y^\pi)^mK(h)^{-1}\). This identity is the one used in \cref{lem:ievi-contraction} to decompose the iteration's error operator.

\begin{proof}
The inner loop can be written
\[
U_{j+1}=\hat K(h)^{-1}b_k+Y^\pi U_j.
\]
Let \(Z_h^\pi(V_k)\) solve the exact implicit system \(K(h)Z_h^\pi(V_k)=b_k\). Then \(Z_h^\pi(V_k)=\hat K(h)^{-1}b_k+Y^\pi Z_h^\pi(V_k)\), so
\[
\begin{aligned}
U_{j+1}-Z_h^\pi(V_k)&=Y^\pi(U_j-Z_h^\pi(V_k)).
\\
U_m&=Z_h^\pi(V_k)+(Y^\pi)^m(V_k-Z_h^\pi(V_k)).
\end{aligned}
\]
The exact implicit displacement is \(Z_h^\pi(V_k)-V_k=hK(h)^{-1}\BR(V_k)\). It remains to identify the truncated resolvent inside the inner loop. Since \(K(h)=\hat K(h)+hD^\pi\) and \(Y^\pi=-h\hat K(h)^{-1}D^\pi\),
\[
K(h)
=
\hat K(h)\left(I+h\hat K(h)^{-1}D^\pi\right)
=
\hat K(h)(I-Y^\pi).
\]
The inverses used here are well defined because
\[
\hat K(h)
=
(1+h)\left(I-\gamma_h\PKernelpihat\right),
\]
and \(\PKernelpihat\) is a Markov operator, so
\[
\norm{\gamma_h\PKernelpihat}_\infty
=
\gamma_h
<1.
\]
Thus the right-hand factor is invertible by the Neumann series. The same argument with \(\PKernelpi\) in place of \(\PKernelpihat\) proves that \(K(h)\) is invertible. Since \(K(h)=\hat K(h)(I-Y^\pi)\), we have \(I-Y^\pi=\hat K(h)^{-1}K(h)\), so \(I-Y^\pi\) is invertible and
\[
K(h)^{-1}
=
(I-Y^\pi)^{-1}\hat K(h)^{-1}.
\]
The finite geometric identity
\[
I-(Y^\pi)^m
=
\left(\sum_{j=0}^{m-1}(Y^\pi)^j\right)(I-Y^\pi)
\]
is an ordinary operator identity. Right-multiplying both sides by \((I-Y^\pi)^{-1}\) and using associativity gives
\[
\bigl(I-(Y^\pi)^m\bigr)(I-Y^\pi)^{-1}
=
\left(\sum_{j=0}^{m-1}(Y^\pi)^j\right)(I-Y^\pi)(I-Y^\pi)^{-1}
=
\sum_{j=0}^{m-1}(Y^\pi)^j.
\]
Right-multiplying this identity by \(\hat K(h)^{-1}\) and using \(K(h)^{-1}=(I-Y^\pi)^{-1}\hat K(h)^{-1}\) gives
\[
(I-(Y^\pi)^m)K(h)^{-1}
=
\left(\sum_{j=0}^{m-1}(Y^\pi)^j\right)\hat K(h)^{-1},
\]
which is the truncated-resolvent identity. Combining it with the inner-error relation and the displacement identity gives
\[
\begin{aligned}
U_m-V_k
&=
\bigl(I-(Y^\pi)^m\bigr)(Z_h^\pi(V_k)-V_k)\\
&=
h\bigl(I-(Y^\pi)^m\bigr)K(h)^{-1}\BR(V_k)\\
&=
h\left(\sum_{j=0}^{m-1}(Y^\pi)^j\right)\hat K(h)^{-1}\BR(V_k).
\end{aligned}
\]
Since \(V_{k+1}=U_m\), adding \(V_k\) to both sides proves the claim.
\end{proof}

\begin{proposition}[Arbitrary precision of the iterated defect correction for Policy Evaluation and Control]
\label[proposition]{prop:arbitrary_precision}
Consider the exact implicit-Euler target \(Z_h^\dagger(V_k)\) evaluated at
outer iterate \(V_k\). For Policy Evaluation,
\(Z_h^\pi(V_k)=K(h)^{-1}(V_k+h r^\pi)\); for Control,
\(Z_h^\star(V_k)\) is the unique solution to the exact implicit optimality
equation. Let the corresponding Bellman residual be defined as
\(\BR^\dagger(V_k)\), representing either \(\BR(V_k)\) or
\(\BR^\star(V_k)\), and let
\(\RE:=\frac{\Einf}{1-\gamma}\) denote the normalized model error.

The algorithm branches its parameter choices and behavior based on the error
ratio:
\begin{enumerate}
\item \textbf{The Low-Error Regime \((\RE<1)\).} The algorithm takes the limit
\(h\to\infty\) and sets the inner loop depth \(m=1\). In this limit, the exact
resolvent contraction term vanishes, and the defect contraction base reduces to
\(\rho(h)\to\RE<1\).
\item \textbf{The High-Error Regime \((\RE\ge1)\).} The defect-correction
contraction base \(\rho(h):=\frac{h\Einf}{1+h(1-\gamma)}\) is strictly less
than \(1\) if and only if the step size \(h>0\) is chosen within the admissible
domain
\[
h\in\left(0,\frac{1}{(1-\gamma)(\RE-1)}\right),
\]
where \(1/0\) is interpreted as \(\infty\). To ensure this, the algorithm sets
\[
h=\frac{1}{(1-\gamma)(2\RE-1)},
\]
which gives \(\rho(h)\le1/2\).
\end{enumerate}
When \(h\) is chosen within its valid regime, the iterated defect correction
procedure refines the approximation to the exact true implicit step to
arbitrary precision. Defining the explicit initial displacement bound as
\[
E_{\mathrm{init}}
:=
\frac{h}{1+h(1-\gamma)}
\norm{\BR^\dagger(V_k)}_\infty,
\]
the approximation error after \(m\ge 0\) inner rounds initialized at \(U_0=V_k\)
satisfies
\[
\norm{U_m-Z_h^\dagger(V_k)}_\infty
\le
\rho(h)^m E_{\mathrm{init}}.
\]
For every desired precision \(\epsilon>0\), guaranteeing
\(\norm{U_m-Z_h^\dagger(V_k)}_\infty\le\epsilon\) requires at most
\(m(\epsilon)\) inner rounds. The depth also depends on the fixed values of
\(\rho(h)\) and \(E_{\mathrm{init}}\) and is defined as
\[
m(\epsilon)
=
\begin{dcases}
0,
& \text{if } E_{\mathrm{init}}\le\epsilon,\\[2pt]
1,
& \text{if } E_{\mathrm{init}}>\epsilon \text{ and } \rho(h)=0,\\[2pt]
\left\lceil
\dfrac{\ln(E_{\mathrm{init}}/\epsilon)}{\ln(1/\rho(h))}
\right\rceil,
& \text{if } E_{\mathrm{init}}>\epsilon \text{ and } 0<\rho(h)<1.
\end{dcases}
\]
Furthermore, under the High-Error schedule (\(\RE\ge1\),
\(h=[(1-\gamma)(2\RE-1)]^{-1}\)), the required inner depth is bounded by
the base-2 envelope
\[
m(\epsilon)
\le
\max\left\{
0,
\left\lceil\log_2(E_{\mathrm{init}}/\epsilon)\right\rceil
\right\}.
\]
\end{proposition}

\begin{proof}
We first derive the exact analytical domain for finite \(h\) that guarantees
\(\rho(h)<1\). The strict contraction condition requires
\[
\frac{h\Einf}{1+h(1-\gamma)}<1
\iff
h\Einf<1+h(1-\gamma)
\iff
h\bigl(\Einf-(1-\gamma)\bigr)<1.
\]
Dividing by the strictly positive scalar \(1-\gamma\) exposes the dependency on
the normalized error ratio \(\RE=\frac{\Einf}{1-\gamma}\):
\[
h(1-\gamma)(\RE-1)<1.
\]
If \(\RE<1\), then \(\RE-1<0\). Since \(h(1-\gamma)>0\), the left-hand side is
strictly negative, so the inequality holds for arbitrarily large step sizes
\(h\in(0,\infty)\). Conversely, if \(\RE\ge1\), isolating \(h\) mandates
\[
h<\frac{1}{(1-\gamma)(\RE-1)},
\]
where \(1/0\) is interpreted as \(\infty\).

Under the branched algorithmic choices, the Low-Error Regime \(\RE<1\) takes
the limit \(h\to\infty\) with \(m=1\), meeting the condition and evaluating an
OS-VI step. As \(h\to\infty\), \(1/(1+h(1-\gamma))\to0\) and
\(\rho(h)=\Einf/(h^{-1}+1-\gamma)\to\RE\). In the High-Error Regime \(\RE\ge1\), the schedule sets
\[
h=[(1-\gamma)(2\RE-1)]^{-1}.
\]
Because \(\RE\ge1\), we have \(2\RE-1\ge \RE>0\), so the chosen \(h\) lies in
the strictly contractive domain. \Cref{prop:parameter-choice} proves that this
choice gives \(\rho(h)\le1/2\). Assuming \(h\) is drawn from the valid domain,
we prove the geometric contraction bound.

\textbf{Part 1: Policy Evaluation (Linear Defect Correction).}
Following \cref{alg:ievi-pe}, the \(j\)-th inner round computes the exact
solution \(U_j\) to the surrogate equation
\((I-\gamma_h\PKernelpihat)U_j=\tilde r_j^\pi\). We explicitly expand the
shifted reward from the algorithm definition:
\[
\tilde r_j^\pi
=
\frac{1}{1+h}V_k
+
\frac{h}{1+h}
\Bigl(
r^\pi+\gamma(\PKernelpi-\PKernelpihat)U_{j-1}
\Bigr).
\]
Multiplying the surrogate equation by \(1+h\) and substituting
\(\gamma_h=\frac{h\gamma}{1+h}\) yields
\[
\bigl((1+h)I-h\gamma\PKernelpihat\bigr)U_j
=
V_k+h r^\pi
+
h\gamma(\PKernelpi-\PKernelpihat)U_{j-1}.
\]
We recognize the left-hand operator as
\(I+h(I-\gamma\PKernelpihat)=I+h\hat L^\pi=\hat K(h)\). On the right side, the
defect operator is
\[
D^\pi
:=
L^\pi-\hat L^\pi
=
\gamma(\PKernelpihat-\PKernelpi),
\]
meaning \(h\gamma(\PKernelpi-\PKernelpihat)=-hD^\pi=\hat K(h)-K(h)\).
Substituting these identities yields
\[
\hat K(h)U_j
=
V_k+h r^\pi
+
\bigl(\hat K(h)-K(h)\bigr)U_{j-1}.
\]
Subtracting \(\hat K(h)U_{j-1}\) from both sides and left-multiplying by the
inverse operator \(\hat K(h)^{-1}\) recovers the standard linear defect
correction update:
\[
U_j
=
U_{j-1}
+
\hat K(h)^{-1}\bigl(V_k+h r^\pi-K(h)U_{j-1}\bigr).
\]
Since the exact target satisfies \(K(h)Z_h^\pi(V_k)=V_k+h r^\pi\), substituting
this into the recurrence and subtracting \(Z_h^\pi(V_k)\) yields the error
dynamics:
\[
U_j-Z_h^\pi(V_k)
=
\left(I-\hat K(h)^{-1}K(h)\right)
\bigl(U_{j-1}-Z_h^\pi(V_k)\bigr).
\]
The error-propagation operator is
\[
Y^\pi
:=
I-\hat K(h)^{-1}K(h)
=
\hat K(h)^{-1}\bigl(\hat K(h)-K(h)\bigr)
=
-h\hat K(h)^{-1}D^\pi.
\]
Unrolling over \(m\) rounds yields
\[
\norm{U_m-Z_h^\pi(V_k)}_\infty
\le
\norm{Y^\pi}_\infty^m
\norm{V_k-Z_h^\pi(V_k)}_\infty.
\]

By \cref{lem:resolvent-defect},
\(\norm{\hat K(h)^{-1}}_\infty\le\frac{1}{1+h(1-\gamma)}\).
Submultiplicativity bounds the modulus as
\(\norm{Y^\pi}_\infty\le\frac{h\Einf}{1+h(1-\gamma)}=\rho(h)\). The initial
displacement is derived by subtracting
\(K(h)V_k=(I+hL^\pi)V_k=V_k+hL^\pi V_k\) from the exact system
\(K(h)Z_h^\pi(V_k)=V_k+h r^\pi\), yielding
\[
K(h)\bigl(Z_h^\pi(V_k)-V_k\bigr)
=
h(r^\pi-L^\pi V_k)
=
h\BR(V_k).
\]
Inverting \(K(h)\) provides the explicit bound
\[
\norm{Z_h^\pi(V_k)-V_k}_\infty
\le
\frac{h}{1+h(1-\gamma)}
\norm{\BR(V_k)}_\infty
=
E_{\mathrm{init}}.
\]

\textbf{Part 2: Control (Nonlinear Defect Correction).}
For Control, the extension in \cref{sec:ievi-pe} uses the same outer-inner
structure, solving a surrogate MDP exactly in each inner round.
\Cref{lem:control-surrogate-contraction} establishes that this is equivalent to
finding the unique fixed point of the strictly contractive operator
\(\hat T_{h,V_k,U_{j-1}}\). By the definition of \(\Psi_{h,V_k}\) (\cref{app:control}),
this solution is the output of the action-parameterized operator
\(\Psi_{h,V_k}(U_{j-1})\). Thus, the algorithmic step maps flawlessly to
\[
U_j=\Psi_{h,V_k}(U_{j-1}).
\]

Because the space of bounded measurable functions \(\BX\) equipped with the
supremum norm is a complete Banach space, and
\cref{lem:control-inner-lipschitz} establishes that \(\Psi_{h,V_k}\) is
strictly \(\rho(h)\)-Lipschitz, the conditions for the Banach fixed-point
theorem are fully satisfied. \Cref{lem:control-shifted-equivalence} establishes
that the exact implicit step \(Z_h^\star(V_k)\) is precisely the unique fixed
point of \(\Psi_{h,V_k}\). Therefore, the metric distance to the target
strictly decays:
\[
\begin{aligned}
\norm{U_j-Z_h^\star(V_k)}_\infty
&=
\norm{
\Psi_{h,V_k}(U_{j-1})
-
\Psi_{h,V_k}(Z_h^\star(V_k))
}_\infty\\
&\le
\rho(h)\norm{U_{j-1}-Z_h^\star(V_k)}_\infty.
\end{aligned}
\]
Unrolling identically yields
\[
\norm{U_m-Z_h^\star(V_k)}_\infty
\le
\rho(h)^m\norm{V_k-Z_h^\star(V_k)}_\infty.
\]

To bound the initial displacement tightly, multiply the exact implicit
optimality equation (uniquely solvable by
\cref{lem:control-exact-implicit-contraction})
\[
Z_h^\star(V_k)
=
\frac{1}{1+h}V_k
+
\frac{h}{1+h}\Tstar Z_h^\star(V_k)
\]
by \(1+h\) and subtract \((1+h)V_k\):
\[
(1+h)\bigl(Z_h^\star(V_k)-V_k\bigr)
=
h\bigl(\Tstar Z_h^\star(V_k)-V_k\bigr).
\]
Adding and subtracting \(h\Tstar V_k\) inside the right-hand parentheses gives
\[
(1+h)\bigl(Z_h^\star(V_k)-V_k\bigr)
=
h\bigl(\Tstar Z_h^\star(V_k)-\Tstar V_k\bigr)
+
h\bigl(\Tstar V_k-V_k\bigr).
\]
Recognizing \(\Tstar V_k-V_k=\BR^\star(V_k)\), we take the supremum norm and
apply the triangle inequality alongside the rigorous \(\gamma\)-contraction
property of the Bellman optimality operator \(\Tstar\) (\Cref{rem:tstar-gamma-contraction}):
\[
\begin{aligned}
(1+h)\norm{Z_h^\star(V_k)-V_k}_\infty
&\le
h\gamma\norm{Z_h^\star(V_k)-V_k}_\infty
+
h\norm{\BR^\star(V_k)}_\infty,\\
\bigl(1+h(1-\gamma)\bigr)
\norm{Z_h^\star(V_k)-V_k}_\infty
&\le
h\norm{\BR^\star(V_k)}_\infty.
\end{aligned}
\]
Dividing by the scalar strictly isolates the identical initial error bound:
\[
\norm{Z_h^\star(V_k)-V_k}_\infty
\le
\frac{h}{1+h(1-\gamma)}
\norm{\BR^\star(V_k)}_\infty
=
E_{\mathrm{init}}.
\]

\textit{Part 3: Unified finite-step formula.}
We solve for \(m\) to guarantee \(\rho(h)^mE_{\mathrm{init}}\le\epsilon\). By
choice of \(h\), \(0\le\rho(h)<1\). If \(E_{\mathrm{init}}\le\epsilon\), the
condition is met at \(m=0\). If \(E_{\mathrm{init}}>\epsilon\) and the surrogate
is exact \((\rho(h)=0)\), then exactly \(m=1\) round yields an error of
\(0\le\epsilon\). If \(E_{\mathrm{init}}>\epsilon\) and \(0<\rho(h)<1\),
isolating \(m\) yields \(\rho(h)^m\le\epsilon/E_{\mathrm{init}}\). Because
\(\ln(\rho(h))\) is strictly negative, dividing by it reverses the inequality,
yielding
\[
m\ge\frac{\ln(E_{\mathrm{init}}/\epsilon)}{\ln(1/\rho(h))}.
\]
Taking the ceiling gives the needed integer round count. Under the High-Error
schedule, \(\rho(h)\le1/2\), so
\(\ln(1/\rho(h))\ge\ln(2)\). Substituting the smaller denominator gives
\[
\left\lceil
\frac{\ln(E_{\mathrm{init}}/\epsilon)}{\ln(1/\rho(h))}
\right\rceil
\le
\left\lceil\log_2(E_{\mathrm{init}}/\epsilon)\right\rceil.
\]
The cases \(m(\epsilon)=0\) and \(m(\epsilon)=1\) also obey the envelope, since
\(E_{\mathrm{init}}>\epsilon\) gives
\(\lceil\log_2(E_{\mathrm{init}}/\epsilon)\rceil\ge1\).
\end{proof}

\begin{proposition}[\IEVI{} subsumes OS-VI in the \(h\to\infty\), \(m=1\) limit]
\label[proposition]{prop:osvi-limit}
Recall the defect-corrected reward \(\Delta^\pi(V):=r^\pi+\gamma(\PKernelpi-\PKernelpihat)V\). Let the OS-VI policy-evaluation update be the standard operator-splitting equation for target \(U\), given \(V\):
\[
\hat L^\pi U=\Delta^\pi(V)
\]
\citep{RakhshaWangGhavamzadehFarahmand2022}. Equivalently, its residual form is
\[
T_{\mathrm{OS}}(V):=V+(\hat L^\pi)^{-1}\BR(V).
\]
The one-round \IEVI{} update is
\[
T_h^{\IEVI}(V):=V+h\hat K(h)^{-1}\BR(V).
\]
For every fixed \(V\), \(T_h^{\IEVI}(V)\to T_{\mathrm{OS}}(V)\) as \(h\to\infty\). The convergence is uniform over every bounded supremum-norm ball.
\end{proposition}

\begin{remark}[OS-VI as a shifted-reward limit]
The identity \(\hat L^\pi U=\Delta^\pi(V)\) is equivalent to \(U=\Delta^\pi(V)+\gamma\PKernelpihat U\). Thus OS-VI solves a surrogate policy-evaluation problem whose reward is the defect-corrected reward \(\Delta^\pi(V)\) under discount \(\gamma\). One-round \IEVI{} solves the corresponding surrogate problem with reward \((1+h)^{-1}V+h(1+h)^{-1}\Delta^\pi(V)\) and discount \(\gamma_h\); sending \(h\to\infty\) gives the OS-VI equation.
\end{remark}

\begin{proof}
We first verify the residual form. From \(L^\pi=I-\gamma \PKernelpi\) and \(\hat L^\pi=I-\gamma\PKernelpihat\),
\[
\gamma(\PKernelpi-\PKernelpihat)
=
\hat L^\pi-L^\pi.
\]
Substituting this identity into \(\hat L^\pi U=\Delta^\pi(V)\) gives
\[
\begin{aligned}
\hat L^\pi U
&=
r^\pi+\hat L^\pi V-L^\pi V.
\\
\hat L^\pi(U-V)
&=
r^\pi-L^\pi V
=
\BR(V).
\end{aligned}
\]
Since \(\PKernelpihat\) is a Markov operator and \(\gamma<1\), \(\hat L^\pi=I-\gamma\PKernelpihat\) is invertible by the discounted Neumann series. Thus \(U=V+(\hat L^\pi)^{-1}\BR(V)=T_{\mathrm{OS}}(V)\).
Subtracting \(V^\pi\) from the residual form and using \(r^\pi=L^\pi V^\pi\) gives
\[
\begin{aligned}
T_{\mathrm{OS}}(V)-V^\pi
&=
V-V^\pi+(\hat L^\pi)^{-1}\BR(V)\\
&=
V-V^\pi-(\hat L^\pi)^{-1}L^\pi(V-V^\pi)\\
&=
(\hat L^\pi)^{-1}(\hat L^\pi-L^\pi)(V-V^\pi).
\end{aligned}
\]
Since \(\hat L^\pi-L^\pi=\gamma(\PKernelpi-\PKernelpihat)\), the OS-VI error operator around the true fixed point is
\[
T_{\mathrm{OS}}(V)-V^\pi
=
(\hat L^\pi)^{-1}\gamma(\PKernelpi-\PKernelpihat)(V-V^\pi),
\]
and hence the standard supremum-norm bound
\[
\norm{T_{\mathrm{OS}}(V)-V^\pi}_\infty
\le
\frac{\gamma\norm{\PKernelpi-\PKernelpihat}_\infty}{1-\gamma}
\norm{V-V^\pi}_\infty
=
\RE\norm{V-V^\pi}_\infty.
\]
This is the OS-VI comparison factor used in \cref{sec:analysis}.

The implicit-step operator in the one-round \IEVI{} update can be rewritten as
\[
\begin{aligned}
h\hat K(h)^{-1}
&=
\left(\frac{1}{h}I+\hat L^\pi\right)^{-1}.
\end{aligned}
\]
Define the resolvent difference used below by
\[
\Xi_h
:=
\left(\frac{1}{h}I+\hat L^\pi\right)^{-1}-(\hat L^\pi)^{-1}.
\]
By the resolvent identity \(A^{-1}-B^{-1}=A^{-1}(B-A)B^{-1}\), with \(A=h^{-1}I+\hat L^\pi\) and \(B=\hat L^\pi\),
\[
\Xi_h
=
-\frac{1}{h}
\left(\frac{1}{h}I+\hat L^\pi\right)^{-1}
(\hat L^\pi)^{-1}.
\]
The discounted Neumann-series bound gives \(\norm{(\hat L^\pi)^{-1}}_\infty\le1/\dgap\) for the surrogate Bellman generator. For the resolvent of \(-\hat L^\pi\) at parameter \(1/h\), recall that \(\gamma_h=h\gamma/(1+h)=\gamma/(1+1/h)\) and factor
\[
\frac{1}{h}I+\hat L^\pi
=
\frac{1+h}{h}
\left(I-\gamma_h\PKernelpihat\right).
\]
Since \(\gamma_h<1\) and \(\norm{\PKernelpihat}_\infty=1\),
\[
\begin{aligned}
\norm*{
\left(I-\gamma_h\PKernelpihat\right)^{-1}
}_\infty
&\le
\sum_{t=0}^\infty \gamma_h^t
=
\frac{1}{1-\gamma_h}
=
\frac{1+h}{1+h\dgap},
\\
\norm*{\left(\frac{1}{h}I+\hat L^\pi\right)^{-1}}_\infty
&\le
\frac{h}{1+h}\frac{1+h}{1+h\dgap}
=
\frac{h}{1+h\dgap},
\\
\norm{\Xi_h}_\infty
&\le
\frac{1}{h}\frac{h}{1+h\dgap}\frac{1}{\dgap}
=
\frac{1}{\dgap(1+h\dgap)}
\xrightarrow[h\to\infty]{}0.
\end{aligned}
\]
For a fixed \(V\),
\[
\norm{T_h^{\IEVI}(V)-T_{\mathrm{OS}}(V)}_\infty
\le
\norm{\Xi_h}_\infty\norm{\BR(V)}_\infty,
\]
which proves pointwise convergence. If \(\mathcal{B}_R:=\{V:\norm{V}_\infty\le R\}\), then
\[
\begin{aligned}
\sup_{V\in\mathcal{B}_R}\norm{\BR(V)}_\infty
&\le
\norm{r^\pi}_\infty+(1+\gamma)R,
\\
\sup_{V\in\mathcal{B}_R}
\norm{T_h^{\IEVI}(V)-T_{\mathrm{OS}}(V)}_\infty
&\le
\norm{\Xi_h}_\infty
\left(\norm{r^\pi}_\infty+(1+\gamma)R\right).
\end{aligned}
\]
Writing \(C_R:=\norm{r^\pi}_\infty+(1+\gamma)R\), the last display and the bound on \(\Xi_h\) give
\[
\sup_{V\in\mathcal{B}_R}
\norm{T_h^{\IEVI}(V)-T_{\mathrm{OS}}(V)}_\infty
\le
\frac{C_R}{\dgap(1+h\dgap)}
\xrightarrow[h\to\infty]{}0.
\]
This proves uniform convergence on \(\mathcal{B}_R\).
\end{proof}


\section{Convergence proofs}
\label[appsec]{app:deterministic-proofs}

This appendix supplies the algebra deferred from \cref{sec:analysis}. The policy-evaluation proof first identifies the exact error-propagation operator for \cref{alg:ievi-pe}. The control proof then repeats the same parameter-choice calculation for the nonlinear optimality map, using the action-wise shifted-reward realization in \cref{eq:control-defect-shifted,eq:control-surrogate-solve}.

\subsection{Policy-evaluation proofs}
\label[appsec]{app:pe}

Throughout this subsection we use the defect and inner-loop operators introduced in \cref{app:shifted-reward}:
\[
D^\pi
\;:=\;
L^\pi - \hat L^\pi
\;=\;
\gamma(\PKernelpihat - \PKernelpi),
\qquad
Y^\pi
\;:=\;
-h\hat K(h)^{-1} D^\pi.
\]
The proof of \cref{lem:ievi-contraction} derives the defect-correction residual
\(R_{h,m}=h(Y^\pi)^mK(h)^{-1}L^\pi\) used in the contraction bound.

\begin{proposition}[Fidelity preservation]
\label[proposition]{prop:ievi-fixed-point}
For every \(h>0\), every integer \(m\ge 1\), and every Markov surrogate \(\PKernelhat\), the \IEVI{} iteration map fixes \(V^\pi\): \(\Phi_h^m(V^\pi)=V^\pi\).
\end{proposition}

\begin{proof}
Set \(V_k=U_0=V^\pi\). Using \(r^\pi=L^\pi V^\pi\), the defect-corrected reward at \(V^\pi\) satisfies \(\Delta^\pi(V^\pi)=r^\pi+\gamma(\PKernelpi-\PKernelpihat)V^\pi=V^\pi-\gamma\PKernelpihat V^\pi\), so the shifted reward is \(\tilde r[V^\pi,V^\pi]=(I-\gamma_h\PKernelpihat)V^\pi\). The inner equation \cref{eq:pe-surrogate-solve} then reads \((I-\gamma_h\PKernelpihat)U_1=(I-\gamma_h\PKernelpihat)V^\pi\), giving \(U_1=V^\pi\) by uniqueness; induction gives \(U_j=V^\pi\) for all \(j\le m\).
\end{proof}

\Cref{prop:ievi-fixed-point} establishes \(\Phi_h^m(V^\pi)=V^\pi\); we use it freely below.

\begin{lemma}[Resolvent and defect bounds]
\label[lemma]{lem:resolvent-defect}
For every \(h>0\), the operators \(K(h)=I+hL^\pi\) and \(\hat K(h)=I+h\hat L^\pi\) are invertible. Let \(\rho(h):=h\Einf/(1+h\dgap)\). Then
\[
\begin{aligned}
\norm{K(h)^{-1}}_\infty&\le\frac{1}{1+h\dgap},
\qquad
\norm{\hat K(h)^{-1}}_\infty\le\frac{1}{1+h\dgap},\\
\norm{Y^\pi}_\infty&\le\rho(h),
\qquad
\norm{K(h)^{-1}L^\pi}_\infty
\le
\frac{1+\gamma+h\dgap}{(1+h)(1+h\dgap)}.
\end{aligned}
\]
\end{lemma}

\begin{proof}
Write \(\gamma_h:=h\gamma/(1+h)\).
The true resolvent factors as
\[
K(h)
=
(1+h)\left(I-\gamma_h \PKernelpi\right).
\]
Since \(\PKernelpi\) is a Markov operator,
\[
\norm{\gamma_h \PKernelpi}_\infty
=
\gamma_h
<1.
\]
Therefore the inverse exists by the Neumann series, and
\[
\norm{K(h)^{-1}}_\infty
\le
\frac{1}{1+h}
\sum_{t=0}^\infty
\gamma_h^t
=
\frac{1}{1+h\dgap}.
\]
The same factorization with \(\PKernelpihat\) gives the same bound for \(\hat K(h)^{-1}\). Since \(Y^\pi=-h\hat K(h)^{-1}D^\pi\), the bound on \(\norm{Y^\pi}_\infty\) follows from submultiplicativity and \(\norm{D^\pi}_\infty=\Einf\).

It remains to bound \(K(h)^{-1}L^\pi\). Fix \(V\in\BX\) and set \(U:=K(h)^{-1}V\). The equation \(K(h)U=V\) is equivalent to
\[
U
=
\frac{1}{1+h}V
+
\gamma_h \PKernelpi U.
\]
Subtracting \(V\) and using the Markov-operator bound gives
\[
\begin{aligned}
\norm{U-V}_\infty
&\le
\frac{h}{1+h}
\left(\gamma\norm{U}_\infty+\norm{V}_\infty\right)\\
&\le
\frac{h}{1+h}
\left(\frac{\gamma}{1+h\dgap}+1\right)
\norm{V}_\infty\\
&=
\frac{h(1+\gamma+h\dgap)}{(1+h)(1+h\dgap)}
\norm{V}_\infty,
\end{aligned}
\]
where the second line uses \(\norm{K(h)^{-1}}_\infty\le(1+h\dgap)^{-1}\). Since \(K(h)=I+hL^\pi\), we have \(K(h)^{-1}-I=-hK(h)^{-1}L^\pi\). Thus \(U-V=-hK(h)^{-1}L^\pi V\), so taking the supremum over \(\norm{V}_\infty\le1\) gives
\[
\norm{hK(h)^{-1}L^\pi}_\infty
\le
\frac{h(1+\gamma+h\dgap)}{(1+h)(1+h\dgap)}.
\]
Dividing by \(h>0\) proves the stated bound.
\end{proof}

The following result is helpful.
\begin{proposition}[Constant-vector eigenidentity]
\label[proposition]{prop:constant-vector-lower-bound}
For every \(h>0\) and \(m\ge 1\), \(\hat M_h^m\mathbf{1}=(1+h\dgap)^{-1}\mathbf{1}\), where \(\mathbf{1}\in\BX\) is the constant-one function.
\end{proposition}

\begin{proof}
\(\PKernelpi\mathbf{1}=\PKernelpihat\mathbf{1}=\mathbf{1}\), so \(D^\pi\mathbf{1}=0\) and \(Y^\pi\mathbf{1}=-h\hat K(h)^{-1}D^\pi\mathbf{1}=0\); the residual \(h(Y^\pi)^mK(h)^{-1}L^\pi\mathbf{1}\) vanishes on \(\mathbf{1}\). Since \(L^\pi\mathbf{1}=\dgap\mathbf{1}\), \(K(h)^{-1}\mathbf{1}=(1+h\dgap)^{-1}\mathbf{1}\).
\end{proof}

\begin{proof}[Proof of \cref{lem:ievi-contraction}]
By \cref{prop:truncated-solve},
\[
V_{k+1}
=
V_k+h
\left(\sum_{j=0}^{m-1}(Y^\pi)^j\right)
\hat K(h)^{-1}\BR(V_k).
\]
Since \(r^\pi=L^\pi V^\pi\),
\[
\BR(V_k)
=
r^\pi-L^\pi V_k
=
-L^\pi(V_k-V^\pi).
\]
Subtracting \(V^\pi\) from the update therefore gives
\[
V_{k+1}-V^\pi
=
\left[I-h\left(\sum_{j=0}^{m-1}(Y^\pi)^j\right)\hat K(h)^{-1}L^\pi\right](V_k-V^\pi).
\]
The geometric identity from \cref{prop:truncated-solve} gives
\[
\left(\sum_{j=0}^{m-1}(Y^\pi)^j\right)\hat K(h)^{-1}
=
(I-(Y^\pi)^m)K(h)^{-1}.
\]
Substituting this identity into the error recursion gives the unsimplified error-propagation operator
\[
\hat M_h^m
=
I-h(I-(Y^\pi)^m)K(h)^{-1}L^\pi
=
I-hK(h)^{-1}L^\pi
+h(Y^\pi)^mK(h)^{-1}L^\pi.
\]
Because \(K(h)=I+hL^\pi\), we have \(hL^\pi=K(h)-I\), and multiplying by \(K(h)^{-1}\) gives
\[
\begin{aligned}
hK(h)^{-1}L^\pi
&=
K(h)^{-1}(K(h)-I)
=
I-K(h)^{-1}.
\\
I-hK(h)^{-1}L^\pi
&=
K(h)^{-1},
\end{aligned}
\]
and the error-propagation operator admits the resolvent-defect decomposition:
\[
\hat M_h^m
=
\underbrace{K(h)^{-1}}_{\textup{resolvent contraction}}
+
\underbrace{h(Y^\pi)^mK(h)^{-1}L^\pi}_{\textup{defect-correction residual }R_{h,m}}.
\]
Taking induced norms and applying \cref{lem:resolvent-defect},
\[
\norm{\hat M_h^m}_\infty
\le
\frac{1}{1+h\dgap}
+
\rho(h)^m
\frac{h(1+\gamma+h\dgap)}{(1+h)(1+h\dgap)}.
\]
For Control, \(V_{k+1}=U_m\) with \(U_0=V_k\) and \(U_{j+1}=\Psi_{h,V_k}(U_j)\) (\cref{app:control}), so \cref{eq:error_bound} with \(V^\dagger=V^\star\) is \cref{lem:control-finite-inner-error}.
\end{proof}

The constant-vector eigenidentity \(\hat M_h^m\mathbf{1}=(1+h\dgap)^{-1}\mathbf{1}\) of \cref{prop:constant-vector-lower-bound} combined with \(\norm{\mathbf{1}}_\infty=1\) yield the operator-norm lower bound \(\norm{\hat M_h^m}_\infty\ge 1/(1+h\dgap)\) used in the discussion of \cref{lem:ievi-contraction}.

\begin{proposition}[Step-size choice]
\label[proposition]{prop:parameter-choice}
Let \(\Lambda\ge1\) and \(\Lambda\ge\RE\). Set
\(h_\Lambda:=[\dgap(2\Lambda-1)]^{-1}\). Then
\[
\begin{gathered}
\rho(h_\Lambda)\le\frac{1}{2},
\qquad
\frac{1}{1+h_\Lambda\dgap}=1-\frac{1}{2\Lambda},
\qquad
\frac{h_\Lambda}{1+h_\Lambda\dgap}=\frac{1}{2\dgap\Lambda}.
\end{gathered}
\]
\end{proposition}

\begin{proof}
Since \(h_\Lambda\dgap=(2\Lambda-1)^{-1}\), we have \(1+h_\Lambda\dgap=2\Lambda/(2\Lambda-1)\). This gives \(1/(1+h_\Lambda\dgap)=1-1/(2\Lambda)\) and \(h_\Lambda/(1+h_\Lambda\dgap)=1/(2\dgap\Lambda)\). The defect-correction base is
\[
\begin{aligned}
\rho(h_\Lambda)
&=
\frac{h_\Lambda\Einf}{1+h_\Lambda\dgap}
=
\frac{\Einf/\dgap}{2\Lambda}
=
\frac{\RE}{2\Lambda}
\le
\frac{1}{2}.
\end{aligned}
\]
\end{proof}

\begin{lemma}[Per-step modulus under the parameter choice]
\label[lemma]{lem:per-step-modulus}
Let \(\Lambda\ge1\) and \(\Lambda\ge\RE\), let
\(h=h_\Lambda=[\dgap(2\Lambda-1)]^{-1}\), and let
\(m=\ceil{\log_2(8/\dgap)}\). Then
\[
\frac{1}{1+h\dgap}
+
\rho(h)^m
\frac{h(1+\gamma+h\dgap)}{(1+h)(1+h\dgap)}
\le
1-\frac{1}{2\Lambda}+\frac{1}{8\Lambda}
=
1-\frac{3}{8\Lambda}
\le
1-\frac{1}{4\Lambda}.
\]
\end{lemma}

\begin{proof}
By \cref{prop:parameter-choice}, \(\rho(h)\le1/2\), so \(\rho(h)^m\le\dgap/8\); also \(1/(1+h\dgap)=1-1/(2\Lambda)\) and \(h/(1+h\dgap)=1/(2\dgap\Lambda)\). The defect-correction prefactor factors as
\[
\frac{h(1+\gamma+h\dgap)}{(1+h)(1+h\dgap)}
=
\frac{h}{1+h\dgap}\cdot\frac{1+\gamma+h\dgap}{1+h}.
\]
Using \(\dgap=1-\gamma\),
\[
\frac{1+\gamma+h\dgap}{1+h}
=
1+\gamma\frac{1-h}{1+h}
\le
1+\gamma\le 2,
\]
so the rational coefficient is at most \(1/(\dgap\Lambda)\) and the defect-correction residual is at most \((\dgap/8)\cdot 1/(\dgap\Lambda)=1/(8\Lambda)\). Combining the resolvent and defect bounds gives the displayed chain.
\end{proof}

\begin{proof}[Proof of \cref{thm:ievi-pe,thm:polylog}]
We split the proof according to the two algorithmic regimes.

\textbf{Part 1: Low-Error Regime \((\RE<1)\).}
Set \(m=1\) and take the limit \(h\to\infty\). By
\cref{prop:truncated-solve,prop:osvi-limit}, this update reduces to OS-VI. In this limit, the exact
resolvent contraction term \(1/(1+h\dgap)\) goes to zero, and the per-step
contraction modulus converges to
\[
\lim_{h\to\infty}\rho(h)=\RE.
\]
Therefore
\[
\norm{V_N-V^\pi}_\infty
\le
\RE^N\norm{V_0-V^\pi}_\infty.
\]
Because \(m=1\), each outer step costs one true-model query. The relative error
\(\eps\) is reached when \(\RE^N\le\eps\), which for \(\RE>0\) requires
\[
N\ge\frac{\ln(1/\eps)}{\ln(1/\RE)};
\]
for \(\RE=0\), one step suffices. Using \(\ln(1/\RE)\ge 1-\RE\), the iteration complexity is
\[
O\!\left(\frac{1}{1-\RE}\log\frac{1}{\eps}\right).
\]

\textbf{Part 2: High-Error Regime \((\RE\ge1)\).}
Use the finite step-size schedule
\[
h=\frac{1}{\dgap(2\RE-1)},
\qquad
m=\ceil{\log_2(8/\dgap)}.
\]
By \cref{lem:ievi-contraction} and \cref{lem:per-step-modulus} applied with
\(\Lambda=\RE\), \(h=h_{\RE}\), and \(m=\ceil{\log_2(8/\dgap)}\),
\[
\norm{V_{k+1}-V^\pi}_\infty
\le
\left(1-\frac{1}{4\RE}\right)\norm{V_k-V^\pi}_\infty.
\]
Therefore,
\[
\norm{V_N-V^\pi}_\infty
\le
\left(1-\frac{1}{4\RE}\right)^N
\norm{V_0-V^\pi}_\infty.
\]
Using \((1-x)^N\le e^{-xN}\) for \(x\in(0,1)\), the right side is at most \(\eps\norm{V_0-V^\pi}_\infty\) whenever
\[
N\ge 4\RE\ln(1/\eps).
\]
The choice \(N=\ceil{4\RE\ln(1/\eps)}\) suffices. Each outer iteration uses
\(m=\ceil{\log_2(8/\dgap)}\) true-model correction rounds. Since
\(\Einf\le2\gamma\), \(\RE\ge1\) forces \(\gamma\ge1/3\), so
\(\log_2(8/\dgap)\le7\log_2(1/\dgap)\), and the total query
complexity is
\[
N\cdot m
=
O\!\left(\RE\log\frac{1}{\dgap}\log\frac{1}{\eps}\right).
\]

\textit{Sublinear model-error acceleration.}
Assume \(\Einf\le C_0\dgap\log(1/\dgap)\) for some constant \(C_0\ge0\), and
let \(C_1\) be \(C_0\) times the conversion factor to base \(2\). This implies
\[
\RE\le C_1\log_2(1/\dgap).
\]
Use the uniform finite-step schedule, that is, Part 2 with \(\RE\) replaced by
\(\REbar:=\max\{1,\RE\}\) (\cref{lem:per-step-modulus} allows every
\(\Lambda\ge\max\{1,\RE\}\)); this also covers \(\RE<1\). Since
\(\REbar\le1+C_1\log_2(1/\dgap)\), substituting into the Part 2 step count gives
\[
\ceil{4\REbar\ln(1/\eps)}
\le
4\bigl(1+C_1\log_2(1/\dgap)\bigr)\ln(1/\eps)+1,
\]
and the inner depth satisfies
\[
\ceil{\log_2(8/\dgap)}
\le
\log_2(8/\dgap)+1.
\]
Multiplying the two bounds gives
\[
Q(\eps)
\le
\Bigl[4\bigl(1+C_1\log_2(1/\dgap)\bigr)\ln(1/\eps)+1\Bigr]
\Bigl[\log_2(8/\dgap)+1\Bigr].
\]
It remains only to bound the displayed product by a constant multiple of \(x^2L_\eps\). Set
\[
x:=\log_2(8/\dgap)
=
3+\log_2(1/\dgap)
\ge
3,
\qquad
L_\eps:=\max\{1,\ln(1/\eps)\}.
\]
Then \(1+C_1\log_2(1/\dgap)\le1+C_1x\) and \(L_\eps\ge1\) give
\[
4(1+C_1x)\ln(1/\eps)+1
\le
(5+4C_1x)L_\eps.
\]
The lower bound \(x\ge3\) also gives the auxiliary estimates
\[
\begin{aligned}
\log_2(8/\dgap)+1
&\le
\frac{4}{3}x,
\qquad
(5+4C_1x)L_\eps
\le
\left(\frac{5}{3}+4C_1\right)xL_\eps.
\end{aligned}
\]
Combining these estimates yields
\[
Q(\eps)
\le
C_2x^2L_\eps
\]
for a constant \(C_2\) depending only on the constant in the hypothesis.
Substituting back \(x=\log_2(8/\dgap)\) gives
\[
Q(\eps)
=
O\!\left(\log^2(8/\dgap)\max\{1,\log(1/\eps)\}\right).
\]
For \(\eps\le e^{-1}\), this reduces to the usual \(\log^2(8/\dgap)\log(1/\eps)\) scaling.
\end{proof}

\subsection{Control proof}
\label[appsec]{app:control}

For Control, write \(\gamma_h:=h\gamma/(1+h)\), and define the action-wise defect-corrected reward at inner argument \(U\) by
\[
\Delta^a(U)
:=
R^a+\gamma(\PKernel^a-\PKernelhat^a)U.
\]
The action-parameterized shifted reward \(\tilde r^a[V,U]\in\BX\) is
\[
\tilde r^a[V,U]
:=
\frac{1}{1+h}V
+
\frac{h}{1+h}\Delta^a(U).
\]
For fixed \(V\), let \(\Psi_{h,V}(U)\) be the optimal value function of the surrogate MDP with transition operators \(\PKernelhat^a\), rewards \(\tilde r^a[V,U]\), and effective discount \(\gamma_h\):
\[
\Psi_{h,V}(U)(x)
=
\sup_{a\in\cA}
\left\{
\tilde r^a[V,U](x)
+
\gamma_h(\PKernelhat^a\Psi_{h,V}(U))(x)
\right\}.
\]
Starting from \(U_0=V\) and setting \(U_{j+1}=\Psi_{h,V}(U_j)\) gives the action-parameterized shifted-reward realization of \(\Phi_h^{\star,m}\) given by \cref{eq:control-defect-shifted,eq:control-surrogate-solve}.

\IEVI{} for Control replaces the linear generator \(L^\pi\) with the nonlinear operator \(I-\Tstar\). The mechanism differs from the linear case: in place of a literal operator identity, fidelity rests on a nonlinear fixed-point equivalence and the inner loop is bounded through a Lipschitz-to-target argument. The same contraction-modulus bound still appears.

\begin{lemma}[Accretivity of $I-\Tstar$]
\label[lemma]{lem:optimality-accretive}
\(\Tstar\) is a \(\gamma\)-contraction on \((\BX,\norm{\cdot}_\infty)\), so \(I-\Tstar\) is accretive: for every \(U,W\in\BX\) and \(\lambda>0\),
\[
\norm{U-W+\lambda\bigl((I-\Tstar)U-(I-\Tstar)W\bigr)}_\infty\ge\norm{U-W}_\infty.
\]
\end{lemma}

\begin{proof}
Set \(D=U-W\) and \(G=\Tstar U-\Tstar W\). The \(\gamma\)-contraction of \(\Tstar\) gives \(\norm{G}_\infty\le\gamma\norm{D}_\infty\); the triangle inequality then yields \(\norm{(1+\lambda)D-\lambda G}_\infty\ge(1+\lambda)\norm{D}_\infty-\lambda\norm{G}_\infty\ge(1+\lambda(1-\gamma))\norm{D}_\infty\ge\norm{D}_\infty\).
\end{proof}

Accretivity is the nonlinear analogue of the linear stability bound \(\norm{(I+\lambda L^\pi)^{-1}}_\infty\le 1\); together with the range condition (\cref{lem:control-exact-implicit-contraction}), it gives the Crandall--Liggett interpretation \citep{CrandallLiggett1971} of the exact implicit-Euler step as a term in an iterated-resolvent discretization of the Control Bellman residual flow. The exact implicit target \(Z_h^\star(V_k)\) is the unique fixed point of \(Z\mapsto(1+h)^{-1}V_k+h(1+h)^{-1}\Tstar Z\), a strict \(\gamma_h\)-contraction (\cref{lem:control-exact-implicit-contraction}). 


\begin{remark}[$\gamma$-contraction of $\Tstar$ under $\eps$-suboptimal selectors]
\label[remark]{rem:tstar-gamma-contraction}
Fix arbitrary \(U,W\in\BX\), \(x\in\cX\), and \(\eta>0\). Choose \(a_U\in\cA\) with \((\Tstar U)(x)\le R^{a_U}(x)+\gamma(\PKernel^{a_U}U)(x)+\eta\); evaluating \(\Tstar W\) at the same action gives \((\Tstar W)(x)\ge R^{a_U}(x)+\gamma(\PKernel^{a_U}W)(x)\). Subtracting yields \((\Tstar U)(x)-(\Tstar W)(x)\le\gamma\norm{U-W}_\infty+\eta\); swapping \(U,W\), sending \(\eta\downarrow0\), and taking the supremum over \(x\) gives \(\norm{\Tstar U-\Tstar W}_\infty\le\gamma\norm{U-W}_\infty\).
\end{remark}

\begin{lemma}[Exact nonlinear implicit-Euler contraction]
\label[lemma]{lem:control-exact-implicit-contraction}
For every \(h>0\) and every \(V\in\BX\), the exact implicit-Euler optimality equation
\[
Z
=
\frac{1}{1+h}V+\frac{h}{1+h}\Tstar Z
\]
has a unique solution \(Z_h^\star(V)\) and
\[
\norm{Z_h^\star(V)-V^\star}_\infty
\le
\frac{1}{1+h\dgap}\norm{V-V^\star}_\infty.
\]
\end{lemma}

\begin{proof}
Define \(F_V(Z):=(1+h)^{-1}V+h(1+h)^{-1}\Tstar Z\). \Cref{rem:tstar-gamma-contraction} gives that \(\Tstar\) is a \(\gamma\)-contraction on the complete metric space \((\BX,\norm{\cdot}_\infty)\). Therefore, for every \(Z,W\in\BX\),
\[
\norm{F_V(Z)-F_V(W)}_\infty
\le
\gamma_h\norm{Z-W}_\infty
\]
and \(\gamma_h<1\). Thus \(F_V\) is a strict contraction, so \(Z_h^\star(V)\) exists and is unique by the contraction mapping theorem. Subtracting the fixed-point identity \(V^\star=(1+h)^{-1}V^\star+h(1+h)^{-1}\Tstar V^\star\) from the defining equation for \(Z_h^\star(V)\) yields
\[
(1+h)(Z_h^\star(V)-V^\star)
=
(V-V^\star)+h(\Tstar Z_h^\star(V)-\Tstar V^\star).
\]
Taking supremum norms and using the \(\gamma\)-contraction of \(\Tstar\),
\[
(1+h)\norm{Z_h^\star(V)-V^\star}_\infty
\le
\norm{V-V^\star}_\infty
+h\gamma\norm{Z_h^\star(V)-V^\star}_\infty.
\]
Rearranging gives the stated bound.
\end{proof}

\begin{lemma}[Fixed shifted-reward surrogate contraction]
\label[lemma]{lem:control-surrogate-contraction}
For fixed \(h>0\), \(V\in\BX\), and \(U\in\BX\), define
\[
(\hat T_{h,V,U}Z)(x)
:=
\sup_{a\in\cA}
\left\{
\tilde r^a[V,U](x)+\gamma_h(\PKernelhat^aZ)(x)
\right\}.
\]
Then \(\hat T_{h,V,U}\) is a strict supremum-norm contraction on \(\BX\) with modulus \(\gamma_h\), and it has a unique fixed point.
\end{lemma}

\begin{proof}
Fix \(Z_1,Z_2\in\BX\), \(x\in\cX\), and \(\eta>0\). Choose \(a_\eta\) so that
\[
(\hat T_{h,V,U}Z_1)(x)
\le
\tilde r^{a_\eta}[V,U](x)
+\gamma_h(\PKernelhat^{a_\eta}Z_1)(x)+\eta.
\]
Evaluating \(\hat T_{h,V,U}Z_2\) at the same action gives
\[
(\hat T_{h,V,U}Z_2)(x)
\ge
\tilde r^{a_\eta}[V,U](x)
+\gamma_h(\PKernelhat^{a_\eta}Z_2)(x).
\]
The shifted reward cancels, so
\[
(\hat T_{h,V,U}Z_1)(x)-(\hat T_{h,V,U}Z_2)(x)
\le
\gamma_h(\PKernelhat^{a_\eta}(Z_1-Z_2))(x)+\eta
\le
\gamma_h\norm{Z_1-Z_2}_\infty+\eta.
\]
Exchanging \(Z_1\) and \(Z_2\), sending \(\eta\downarrow0\), and taking the supremum over \(x\) gives
\[
\norm{\hat T_{h,V,U}Z_1-\hat T_{h,V,U}Z_2}_\infty
\le
\gamma_h\norm{Z_1-Z_2}_\infty.
\]
Since \(\gamma_h<1\), the Banach fixed-point theorem gives the unique fixed point.
\end{proof}

\begin{lemma}[Equivalence to the action-wise shifted-reward surrogate MDP]
\label[lemma]{lem:control-shifted-equivalence}
The exact implicit value \(Z_h^\star(V)\) is the unique fixed point of \(U\mapsto\Psi_{h,V}(U)\).
\end{lemma}

\begin{proof}
Let \(Z=Z_h^\star(V)\). Pointwise, the exact implicit equation is
\[
Z(x)
=
\frac{1}{1+h}V(x)
+
\frac{h}{1+h}
\sup_{a\in\cA}
\left\{
R^a(x)+\gamma(\PKernel^aZ)(x)
\right\}.
\]
The term \(V(x)/(1+h)\) is independent of \(a\), so it may be moved inside the supremum. Substituting \(\PKernel^aZ=\PKernelhat^aZ+(\PKernel^a-\PKernelhat^a)Z\) inside the action value gives
\[
\begin{aligned}
Z(x)
&=
\sup_{a\in\cA}
\left\{
\frac{1}{1+h}V(x)
+
\frac{h}{1+h}\bigl(R^a+\gamma(\PKernel^a-\PKernelhat^a)Z\bigr)(x)
+
\gamma_h(\PKernelhat^aZ)(x)
\right\}
\\
&=
\sup_{a\in\cA}
\left\{
\frac{1}{1+h}V(x)
+
\frac{h}{1+h}\Delta^a(Z)(x)
+
\gamma_h(\PKernelhat^aZ)(x)
\right\}
\\
&=
\sup_{a\in\cA}
\left\{
\tilde r^a[V,Z](x)
+
\gamma_h
(\PKernelhat^aZ)(x)
\right\}.
\end{aligned}
\]
This is exactly the surrogate Bellman equation defining \(\Psi_{h,V}(Z)\), so \(Z\) is a fixed point by the uniqueness in \cref{lem:control-surrogate-contraction}.
To prove uniqueness for the outer fixed-point equation, let \(W=\Psi_{h,V}(W)\). Then \(W\) obeys
\[
W(x)
=
\sup_{a\in\cA}
\left\{
\tilde r^a[V,W](x)
+
\gamma_h
(\PKernelhat^aW)(x)
\right\}.
\]
Substituting the definition of \(\tilde r^a[V,W]\) cancels the surrogate-model terms inside each action value and yields
\[
W(x)
=
\frac{1}{1+h}V(x)
+
\frac{h}{1+h}
\sup_{a\in\cA}
\left\{
R^a(x)+\gamma(\PKernel^aW)(x)
\right\}.
\]
Equivalently, \(W=(1+h)^{-1}V+h(1+h)^{-1}\Tstar W\). By \cref{lem:control-exact-implicit-contraction}, this equation has the unique solution \(Z_h^\star(V)\). Hence every fixed point of \(U\mapsto\Psi_{h,V}(U)\) equals \(Z_h^\star(V)\).
\end{proof}

\begin{lemma}[Control inner-map Lipschitz bound]
\label[lemma]{lem:control-inner-lipschitz}
For fixed \(V\), the map \(U\mapsto\Psi_{h,V}(U)\) is \(\rho(h)\)-Lipschitz in supremum norm:
\[
\norm{\Psi_{h,V}(U)-\Psi_{h,V}(W)}_\infty
\le
\rho(h)\norm{U-W}_\infty.
\]
\end{lemma}

\begin{proof}
Let \(Z_U=\Psi_{h,V}(U)\) and \(Z_W=\Psi_{h,V}(W)\). Fix \(x\in\cX\) and \(\eta>0\). By the definition of the supremum in the surrogate Bellman equation for \(Z_U(x)\), choose \(a_U\in\cA\) such that
\[
Z_U(x)
\le
\tilde r^{a_U}[V,U](x)+\gamma_h(\PKernelhat^{a_U}Z_U)(x)+\eta.
\]
Evaluating the surrogate Bellman equation for \(Z_W(x)\) at the same action and subtracting gives
\[
\begin{aligned}
Z_W(x)
&\ge
\tilde r^{a_U}[V,W](x)+\gamma_h(\PKernelhat^{a_U}Z_W)(x),
\\
Z_U(x)-Z_W(x)
&\le
\tilde r^{a_U}[V,U](x)-\tilde r^{a_U}[V,W](x)
+
\gamma_h(\PKernelhat^{a_U}(Z_U-Z_W))(x)+\eta.
\end{aligned}
\]
Bounding the right-hand side yields
\[
Z_U(x)-Z_W(x)
\le
\sup_{a\in\cA}\norm{\tilde r^a[V,U]-\tilde r^a[V,W]}_\infty
+
\gamma_h\norm{Z_U-Z_W}_\infty
+
\eta.
\]
Reversing the roles of \(U\) and \(W\) gives the same upper bound for \(Z_W(x)-Z_U(x)\). Sending \(\eta\downarrow0\), taking the supremum over \(x\), and rearranging gives
\[
\norm{Z_U-Z_W}_\infty
\le
\frac{1}{1-\gamma_h}
\sup_{a\in\cA}\norm{\tilde r^a[V,U]-\tilde r^a[V,W]}_\infty.
\]
The shifted-reward difference isolates the defect-corrected reward:
\[
\begin{aligned}
\tilde r^a[V,U]-\tilde r^a[V,W]
&=
\frac{h}{1+h}\bigl(\Delta^a(U)-\Delta^a(W)\bigr)
\\
&=
\gamma_h(\PKernel^a-\PKernelhat^a)(U-W),
\\
&\Rightarrow
\sup_{a\in\cA}\norm{\tilde r^a[V,U]-\tilde r^a[V,W]}_\infty
\le
\frac{h}{1+h}\Einf\norm{U-W}_\infty.
\end{aligned}
\]
Since \((1-\gamma_h)^{-1}=(1+h)/(1+h\dgap)\), the claim follows.
\end{proof}

\begin{lemma}[Finite-inner-loop control error]
\label[lemma]{lem:control-finite-inner-error}
Let \(U_0=V\) and \(U_{j+1}=\Psi_{h,V}(U_j)\). Then
\[
\norm{U_m-V^\star}_\infty
\le
\left(
\frac{1}{1+h\dgap}
+
\rho(h)^m
\frac{h(1+\gamma+h\dgap)}{(1+h)(1+h\dgap)}
\right)
\norm{V-V^\star}_\infty.
\]
\end{lemma}

\begin{proof}
By \cref{lem:control-shifted-equivalence}, \(Z_h^\star(V)\) is the unique fixed point of \(\Psi_{h,V}\). Applying \cref{lem:control-inner-lipschitz} for \(m\) inner rounds gives
\[
\norm{U_m-Z_h^\star(V)}_\infty
\le
\rho(h)^m\norm{V-Z_h^\star(V)}_\infty.
\]
To bound the displacement, subtract \(V\) from the exact implicit equation:
\[
Z_h^\star(V)-V
=
\frac{h}{1+h}\bigl(\Tstar Z_h^\star(V)-V\bigr)
=
\frac{h}{1+h}\bigl(\Tstar Z_h^\star(V)-\Tstar V^\star+V^\star-V\bigr),
\]
where the second equality adds and subtracts \(V^\star=\Tstar V^\star\). Taking supremum norms and applying the triangle inequality, the \(\gamma\)-contraction of \(\Tstar\), and \cref{lem:control-exact-implicit-contraction},
\[
\begin{aligned}
\norm{Z_h^\star(V)-V}_\infty
&\le
\frac{h}{1+h}\bigl(\norm{\Tstar Z_h^\star(V)-\Tstar V^\star}_\infty+\norm{V^\star-V}_\infty\bigr)\\
&\le
\frac{h}{1+h}\bigl(\gamma\norm{Z_h^\star(V)-V^\star}_\infty+\norm{V-V^\star}_\infty\bigr)\\
&\le
\frac{h}{1+h}\left(\frac{\gamma}{1+h\dgap}+1\right)\norm{V-V^\star}_\infty\\
&=
\frac{h(1+\gamma+h\dgap)}{(1+h)(1+h\dgap)}\norm{V-V^\star}_\infty.
\end{aligned}
\]
Combining this displacement bound with the triangle inequality gives
\[
\begin{aligned}
\norm{U_m-V^\star}_\infty
&\le
\norm{Z_h^\star(V)-V^\star}_\infty
+\rho(h)^m\norm{V-Z_h^\star(V)}_\infty\\
&\le
\left(
\frac{1}{1+h\dgap}
+
\rho(h)^m
\frac{h(1+\gamma+h\dgap)}{(1+h)(1+h\dgap)}
\right)
\norm{V-V^\star}_\infty.
\end{aligned}
\]
\end{proof}

\begin{proof}[Proof of \cref{thm:ievi-control,cor:polylog-control}]
We split the proof by the model-error ratio.

\textbf{Part 1: Low-Error Regime \((\RE<1)\).}
Set \(m=1\) and take the limit \(h\to\infty\). Solving the shifted-reward surrogate problem gives the OS-VI update \(Z_{\mathrm{OS}}(U)\), the optimal value function of the surrogate MDP with transition operators \(\PKernelhat^a\), rewards \(\Delta^a(U)\), and discount \(\gamma\). Indeed, \(\tilde r^a[V,U]+\gamma_h\PKernelhat^aZ-(\Delta^a(U)+\gamma\PKernelhat^aZ)=(1+h)^{-1}(V-\Delta^a(U)-\gamma\PKernelhat^aZ)\) for every \(Z\in\BX\); taking \(Z=Z_{\mathrm{OS}}(U)\) and using the \(\gamma_h\)-contraction of \(\hat T_{h,V,U}\) (\cref{lem:control-surrogate-contraction}) gives \(\norm{\Psi_{h,V}(U)-Z_{\mathrm{OS}}(U)}_\infty\le c/((1+h)\dgap)\) with \(c:=\sup_{a\in\cA}\norm{V-\Delta^a(U)-\gamma\PKernelhat^aZ_{\mathrm{OS}}(U)}_\infty\) independent of \(h\), so the one-round update \(\Psi_{h,V}(V)\) converges to \(Z_{\mathrm{OS}}(V)\). In this limit, the exact resolvent contraction term
\((1+h\dgap)^{-1}\) goes to zero, and \(\rho(h)\to\RE\). The combined
per-step contraction modulus is \(\RE\). Since \(m=1\), each outer iteration
uses one action-wise true-model query. The value-iterate complexity is
\[
O\!\left(\frac{1}{1-\RE}\log\frac{1}{\eps}\right).
\]
The extraction of an \(\eps\)-optimal greedy policy tightens the value target
by a factor of \(\dgap\), giving the policy-extraction complexity
\[
O\!\left(\frac{1}{1-\RE}\log\frac{1}{\eps\dgap}\right).
\]

\textbf{Part 2: High-Error Regime \((\RE\ge1)\).}
Set \(\Lambda=\RE\), \(h=h_{\RE}=1/(\dgap(2\RE-1))\), and
\(m=\ceil{\log_2(8/\dgap)}\). By \cref{lem:control-finite-inner-error} and
\cref{lem:per-step-modulus}, one control update contracts the value iterate by
at most \(1-\frac{1}{4\RE}\). After
\(N=\ceil{4\RE\ln(1/\eps)}\) outer control updates,
\[
\norm{V_N-V^\star}_\infty
\le
\left(1-\frac{1}{4\RE}\right)^N
\norm{V_0-V^\star}_\infty
\le
\eps\norm{V_0-V^\star}_\infty.
\]
Each inner round requires one action-wise true-model application
\(V\mapsto\{\PKernel^aV\}_{a\in\cA}\), while solving the surrogate MDP is
uncharged. Since \(\Einf\le2\gamma\), \(\RE\ge1\) forces \(\gamma\ge1/3\), so
\(\log_2(8/\dgap)\le7\log_2(1/\dgap)\), and the query count \(N\cdot m\) is
\[
O\!\left(\RE\log\frac{1}{\dgap}\log\frac{1}{\eps}\right).
\]

\textbf{Policy extraction.}
Let \(\pi_k\) satisfy
\[
T^{\pi_k}V_k\ge \Tstar V_k-\xi_k\mathbf{1},
\]
and write \(\PKernel^{\pi_k}\) for its Markov operator. Since
\(V^{\pi_k}=T^{\pi_k}V^{\pi_k}\) and \(V^\star=\Tstar V^\star\), the fixed-point
expansion gives
\(V^{\pi_k}-V^\star=(I-\gamma\PKernel^{\pi_k})^{-1}(T^{\pi_k}V^\star-\Tstar V^\star)\),
and the Neumann series gives
\(\norm{(I-\gamma\PKernel^{\pi_k})^{-1}}_\infty\le1/\dgap\). Since
\(T^{\pi_k}\le\Tstar\), \(\norm{T^{\pi_k}V_k-\Tstar V_k}_\infty\le\xi_k\), so the
\(\gamma\)-contraction of \(T^{\pi_k}\) and of \(\Tstar\) gives
\(\norm{T^{\pi_k}V^\star-\Tstar V^\star}_\infty\le2\gamma\norm{V_k-V^\star}_\infty+\xi_k\).
Together,
\[
\norm{V^{\pi_k}-V^\star}_\infty
\le
\frac{2\gamma}{\dgap}\norm{V_k-V^\star}_\infty
+\frac{\xi_k}{\dgap}.
\]
If \(V_0=V^\star\), the initial policy is bounded by the \(\xi_0\) term.
Assume \(V_0\ne V^\star\). In the High-Error Regime, set
\[
N_{\mathrm{pol}}
=
\ceil{4\RE\max\left\{0,\ln\left(\frac{4\gamma}{\eps\dgap}\right)\right\}}.
\]
The value-iterate contraction gives
\[
\norm{V_{N_{\mathrm{pol}}}-V^\star}_\infty
\le
\min\left\{1,\frac{\eps\dgap}{4\gamma}\right\}
\norm{V_0-V^\star}_\infty.
\]
By \cref{lem:optimality-residual-error},
\[
\frac{1}{1+\gamma}\norm{\BR^\star(V_0)}_\infty
\le
\norm{V_0-V^\star}_\infty.
\]
If the extracted policy satisfies
\[
\xi_{N_{\mathrm{pol}}}
\le
\frac{\eps\dgap}{2(1+\gamma)}
\norm{\BR^\star(V_0)}_\infty,
\]
then
\[
\xi_{N_{\mathrm{pol}}}
\le
\frac{\eps\dgap}{2}\norm{V_0-V^\star}_\infty,
\qquad
\norm{V^{\pi_{N_{\mathrm{pol}}}}-V^\star}_\infty
\le
\eps\norm{V_0-V^\star}_\infty.
\]
Multiplying \(N_{\mathrm{pol}}\) by \(m=\ceil{\log_2(8/\dgap)}\) counts the
inner-round true-model applications, and one final action-wise query extracts
the terminal greedy policy:
\[
Q_{\mathrm{pol}}(\eps)
\le
N_{\mathrm{pol}}\ceil{\log_2(8/\dgap)}+1.
\]

\textit{Sublinear model-error acceleration for Control.}
Assume \(\Einf\le C_0\dgap\log(1/\dgap)\), and put
\[
x:=\log_2(8/\dgap),
\qquad
L_\eps:=\max\{1,\ln(1/\eps)\}.
\]
Use the uniform finite-step schedule, that is, Part 2 with \(\RE\) replaced by
\(\REbar:=\max\{1,\RE\}\); this also covers \(\RE<1\). The assumption bounds
\(\RE\le C_0x\), so \(\REbar\le1+C_0x\). By Part 2,
\[
Q(\eps)
\le
\ceil{4\REbar\ln(1/\eps)}
\ceil{\log_2(8/\dgap)}.
\]
The first factor is at most
\[
\ceil{4\REbar\ln(1/\eps)}
\le
4(1+C_0x)L_\eps+1
\le
\left(\frac{5}{3}+4C_0\right)xL_\eps,
\]
and the second is \(\ceil{x}\le x+1\le4x/3\). This proves the value-iterate
rate.

For the policy-value statement, set
\[
L_{\mathrm{pol}}
:=
\max\left\{1,\ln\left(\frac{4\gamma}{\eps\dgap}\right)\right\}.
\]
The same ceiling bounds give
\[
N_{\mathrm{pol}}\le C_1xL_{\mathrm{pol}},
\qquad
C_1:=\frac{5}{3}+4C_0.
\]
Since \(\ceil{x}\le4x/3\), \(x\ge3\), and \(L_{\mathrm{pol}}\ge1\),
\[
\begin{aligned}
Q_{\mathrm{pol}}(\eps)
&\le
N_{\mathrm{pol}}\ceil{x}+1\\
&\le
\left(\frac{4}{3}C_1+\frac{1}{9}\right)x^2L_{\mathrm{pol}}.
\end{aligned}
\]
Since \(L_{\mathrm{pol}}=O\!\bigl(\max\{1,\log(1/(\eps\dgap))\}\bigr)\), the
stated policy-value bound follows.
\end{proof}


\section{Parameter choices and optimality discussion}
\label[appsec]{app:parameter-details}

\subsection{Known-parameter choices}
\label{app:parameter-known}

In the High-Error Regime \(\RE\ge1\), the known-parameter algorithm uses
\(h=h_{\RE}\), where
\[
h_\Lambda:=[\dgap(2\Lambda-1)]^{-1}.
\]
\cref{prop:parameter-choice} shows the more general fact needed below: every
choice of \(\Lambda\ge\RE\ge1\) gives \(\rho(h_\Lambda)\le1/2\) and the same
modulus calculation as \cref{thm:ievi-pe}, with \(\RE\) replaced by
\(\Lambda\).

\subsection{Simultaneous tuning of the contraction-modulus bound}
\label{app:parameter-optimality}

In the High-Error Regime, the deterministic bounds use the parameter choices
\(h=h_{\RE}\) and \(m=\ceil{\log_2(8/\dgap)}\). These constants make the proof
uniform over surrogate accuracies. This subsection optimizes the
contraction-modulus bound over \(h\) and \(m\). The bound is
\[
\mu(h,m)
:=
\frac{1}{1+h\dgap}
+
\rho(h)^m
\frac{h(1+\gamma+h\dgap)}{(1+h)(1+h\dgap)},
\qquad
\rho(h)=\frac{h\Einf}{1+h\dgap},
\]
where the first term is the exact resolvent contraction and the second term is the defect-correction residual after \(m\) rounds. Increasing \(h\) improves the exact resolvent factor, but it also increases the defect-correction base \(\rho(h)\). As \(h\to\infty\), \(\rho(h)\to\Einf/\dgap=\RE\), so the weak-surrogate case \(\RE\ge1\) requires a finite-step tradeoff.

\begin{theorem}[Simultaneous tuning of the contraction-modulus bound]
\label{thm:simultaneous-envelope-tuning}
Let \(\gamma\in(0,1)\), \(\dgap=1-\gamma\), \(\Einf\ge0\), and
\(\RE=\Einf/\dgap\). Assume the High-Error Regime \(\RE\ge1\). Let
\(\Lambda\ge\RE\ge1\), and define
\[
m_{\mathrm{env}}^\star
:=
\min\left\{
m\in\{1,2,\ldots\}:
\exists h>0\ \textup{such that }\mu(h,m)\le 1-\frac{1}{4\Lambda}
\right\}
\]
(the set is nonempty by part 2, since \((4\Lambda/\RE)^m\ge4^m\) eventually exceeds \(8e(m+1)\min\{1/\dgap,\Lambda\}\)).
The following statements hold.
\begin{enumerate}
\item
\[
\left(\frac{4\Lambda}{\RE}\right)^{m_{\mathrm{env}}^\star}
>
(m_{\mathrm{env}}^\star+1)\min\{1/\dgap,\RE\}.
\]
\item If an integer \(m\ge1\) satisfies
\[
\left(\frac{4\Lambda}{\RE}\right)^m
\ge
8e(m+1)\min\{1/\dgap,\Lambda\},
\]
then there exists \(h>0\) such that
\(\mu(h,m)\le1-1/(4\Lambda)\). In particular,
\(m_{\mathrm{env}}^\star\le m\).
\item If \(\Lambda=\RE\ge1\), \(Y:=\min\{1/\dgap,\RE\}\), and
\(X:=8eY\), then
\[
\frac{1}{2}\log_2 Y+\frac{1}{2}
<
m_{\mathrm{env}}^\star
\le
\ceil{
\frac{1}{2}\log_2 X+\log_2(1+\log_2 X)
}.
\]
\end{enumerate}
\end{theorem}

\begin{proof}
Set
\[
u:=\frac{h\dgap}{1+h\dgap}\in(0,1).
\]
Then \(1-u=(1+h\dgap)^{-1}\), \(\rho(h)=u\RE\), and
\[
\frac{h(1+\gamma+h\dgap)}{(1+h)(1+h\dgap)}
=
uK(u),
\qquad
K(u):=\frac{1+\gamma(1-u)}{\dgap+\gamma u}.
\]
The target inequality \(\mu(h,m)\le1-1/(4\Lambda)\) is equivalent to
\[
u(u\RE)^mK(u)\le u-\frac{1}{4\Lambda}.
\]
Dividing by \(u^{m+1}\) gives
\begin{equation}
\label{eq:joint-envelope-target}
\RE^mK(u)
\le
u^{-m}-\frac{1}{4\Lambda}u^{-m-1}.
\end{equation}
The numerator of \(K(u)\) is larger than \(1\), and the denominator is
\(\dgap+\gamma u=1-\gamma(1-u)<1\), so \(K(u)>1\).

Let \(m\) and \(u\) satisfy
\eqref{eq:joint-envelope-target}. The right side of
\eqref{eq:joint-envelope-target} must be positive, so
\(u>1/(4\Lambda)\). Since \(K(u)>1\),
\[
\RE^m
<
u^{-m}\left(1-\frac{1}{4\Lambda u}\right)
<
u^{-m},
\]
which implies \(u<1/\RE\). The denominator of \(K(u)\) obeys
\(\dgap+\gamma u<\dgap+u<\dgap+1/\RE\), which gives
\[
K(u)>\frac{1}{\dgap+1/\RE}.
\]
Writing \(c:=1/(4\Lambda)\) and
\[
f_m(u):=u^{-m}-cu^{-m-1},
\]
\eqref{eq:joint-envelope-target} gives
\(\RE^m/(\dgap+1/\RE)<f_m(u)\). The derivative
\[
f_m'(u)
=
u^{-m-2}\bigl((m+1)c-mu\bigr)
\]
shows that \(f_m\) has its maximum at \(u=c(m+1)/m\), with
\[
\max_{u>0} f_m(u)
=
c^{-m}
\left(\frac{m}{m+1}\right)^m
\frac{1}{m+1}
\le
\frac{(4\Lambda)^m}{2(m+1)}.
\]
The last inequality uses \((1+1/m)^m\ge2\). Since
\[
\frac{1}{\dgap+1/\RE}
\ge
\frac{1}{2}\min\{1/\dgap,\RE\},
\]
every feasible \(m\) satisfies
\[
(m+1)\min\{1/\dgap,\RE\}
<
\left(\frac{4\Lambda}{\RE}\right)^m.
\]
Applying this to \(m=m_{\mathrm{env}}^\star\) proves the lower bound.

For the sufficient condition, fix an integer \(m\ge1\) and choose
\[
u:=\frac{m+1}{4\Lambda m}.
\]
Since \(\Lambda\ge1\), this choice lies in \((0,1)\). It corresponds to
the step size \(h=u/(\dgap(1-u))\). For this \(u\),
\[
f_m(u)
=
(4\Lambda)^m
\left(\frac{m}{m+1}\right)^m
\frac{1}{m+1}
\ge
\frac{(4\Lambda)^m}{e(m+1)},
\]
because \((1+1/m)^{-m}\ge e^{-1}\). The numerator of \(K(u)\) is at most
\(1+\gamma<2\), while its denominator is at least
\(\max\{\dgap,1/(4\Lambda)\}\), since
\(\dgap+\gamma u\ge\dgap\) and
\(\dgap+\gamma u\ge u\ge1/(4\Lambda)\). Therefore
\[
K(u)
\le
\frac{2}{\max\{\dgap,1/(4\Lambda)\}}
\le
8\min\{1/\dgap,\Lambda\}.
\]
The target \eqref{eq:joint-envelope-target} is met whenever
\[
\RE^m\,8\min\{1/\dgap,\Lambda\}
\le
\frac{(4\Lambda)^m}{e(m+1)},
\]
which is the stated sufficient condition.

It remains to prove the displayed finite bounds for \(\Lambda=\RE\ge1\).
The lower bound reduces to
\[
4^{m_{\mathrm{env}}^\star}
>
(m_{\mathrm{env}}^\star+1)Y.
\]
Taking base-two logarithms and using
\(\log_2(m_{\mathrm{env}}^\star+1)\ge1\) gives
\[
2m_{\mathrm{env}}^\star>1+\log_2Y.
\]
For the upper bound, let \(L:=\log_2X\) and set
\[
m_0:=
\ceil{
\frac{1}{2}L+\log_2(1+L)
}.
\]
Since \(X\ge8e\), we have \(L>4\). Then
\[
\begin{aligned}
4^{m_0}&\ge X(1+L)^2,\\
m_0+1
&\le
\frac{1}{2}L+\log_2(1+L)+2
\le
(1+L)^2,
\end{aligned}
\]
where the last inequality follows from \(L>4\). This gives
\[
4^{m_0}\ge X(m_0+1),
\]
so the sufficient condition holds with \(m=m_0\).
\end{proof}

For \(\RE\le1\), the same construction can use the error upper bound \(1\).
It then gives \(m=5\) and \(h=3/(7\dgap)\), with outer contraction factor
at most \(3/4\), since the bound is monotone in the model error. This provides
a constant-depth finite-step alternative to the infinite-step limit, including
near \(\RE=1\). Query expressions for general \(0<\eps<1\) use
\(\max\{1,\log(1/\eps)\}\). The companion lower bound concerns optimization
of the stated contraction bound, not all planning algorithms.

For the uniform conservative schedule, comparing its outer factor with
\(\gamma\) establishes only a per-outer-step comparison. A sufficient
comparison per true-model application is
\[
1-\frac{1}{4\REbar}<\gamma^m,
\]
because each \IEVI{} step costs \(m\) applications. Neither comparison
includes surrogate computation.

The preceding theorem fixes the contraction target
\(1-1/(4\Lambda)\). The next statement gives the corresponding lower
bound for the cost factor that multiplies \(\ln(1/\eps)\) in the
contraction proof.

\begin{proposition}[Cost lower bound for simultaneous tuning]
\label[proposition]{prop:simultaneous-envelope-cost}
Assume the High-Error Regime \(\RE\ge1\), set
\(Y:=\min\{1/\dgap,\RE\}\), and suppose \(Y>2\). For every \(h>0\) and integer
\(m\ge1\) with \(\mu(h,m)<1\),
\[
\frac{m}{1-\mu(h,m)}
\ge
e\RE\ln(Y/2).
\]
There are also choices of \(h\) and \(m\), with \(\Lambda=\RE\), such that
\[
\frac{m}{1-\mu(h,m)}
\le
4\RE
\ceil{
\frac{1}{2}\log_2(8eY)+\log_2(1+\log_2(8eY))
}.
\]
\end{proposition}

\begin{proof}
Use the same fractional step \(u=h\dgap/(1+h\dgap)\) and write
\(s:=u\RE\). If \(\mu(h,m)<1\), then
\[
s^mK(u)<1.
\]
Since \(K(u)>1\), we have \(s<1\). Also
\[
1-\mu(h,m)
=
u(1-s^mK(u))
\le
u
=
\frac{s}{\RE}.
\]
The same lower bound on \(K(u)\) used above gives
\[
K(u)>
\frac{1}{\dgap+1/\RE}
\ge
\frac{Y}{2}.
\]
Therefore \(s^m<2/Y\). Since \(Y>2\),
\[
m\ln(1/s)>\ln(Y/2).
\]
Combining these inequalities yields
\[
\frac{m}{1-\mu(h,m)}
\ge
\RE\frac{m}{s}
>
\RE\frac{\ln(Y/2)}{s\ln(1/s)}
\ge
e\RE\ln(Y/2),
\]
because \(\sup_{0<s<1}s\ln(1/s)=1/e\).

For the upper bound, take the constructive choice from
\cref{thm:simultaneous-envelope-tuning} with \(\Lambda=\RE\) and
\[
m
=
\ceil{
\frac{1}{2}\log_2(8eY)+\log_2(1+\log_2(8eY))
}.
\]
Then \(\mu(h,m)\le1-1/(4\RE)\), which gives
\[
\frac{m}{1-\mu(h,m)}
\le
4\RE m.
\]
\end{proof}

When \(\RE\) scales as \(1/\dgap\), \cref{prop:simultaneous-envelope-cost} gives a lower bound of order
\(\RE\log(1/\dgap)\) for the cost factor \(m/(1-\mu(h,m))\) under simultaneous tuning of
\(h\) and \(m\). The parameter choice in the main theorem has the same order,
since it gives \(1-\mu(h_{\RE},m)\ge1/(4\RE)\) and
\(m=\ceil{\log_2(8/\dgap)}\). For smaller \(\RE\), the result identifies
the part of the parameter choice that is conservative: simultaneous tuning
depends on \(\log\min\{1/\dgap,\RE\}\) rather than only on
\(\log(1/\dgap)\). In particular, if \(\Einf\le C\dgap\log H\) with \(H=1/\dgap\),
then \(\REbar=O(\log H)\) gives depth \(m=O(1+\log\log H)\), and
\(\ceil{4\REbar\ln(1/\eps)}\) outer steps give the bound
\(O(\log H(1+\log\log H)\log(1/\eps))\) quoted after \cref{thm:complexity}.

\section{Adaptive policy evaluation}
\label[appsec]{app:adaptive}

The parameter schedule requires knowledge of \(\RE\), which is rarely available
in advance. \AIEVI{} replaces this with a doubling search over hypotheses
\(\Lambda_i=2^i\), each epoch tested against the residual certificate
\[
\frac{1}{1+\gamma}\norm{\BR(V)}_\infty
\le
\norm{V-V^\pi}_\infty
\le
\frac{1}{\dgap}\norm{\BR(V)}_\infty
\]
(\cref{lem:residual-error}). The search starts at \(\Lambda_0=1\) and finds
the first epoch with \(\Lambda_i\ge1\) and \(\Lambda_i\ge\RE\). If
\(\RE<1\), the initial hypothesis \(\Lambda_0=1\) is already a valid upper
bound for the schedule.

\begin{theorem}[\AIEVI{} complexity]
\label{thm:a-ievi}
With \(K_\eps:=\max\{1,\ln(1/\eps)+2\ln((1+\gamma)/\dgap)\}\), \AIEVI{} for Policy Evaluation reaches relative error \(\eps\) using at most
\[
Q(\eps)
\le
\begin{dcases}
C\ln(8/\dgap)(K_\eps+1), & \text{if } \RE<1,\\[2pt]
C\ln(8/\dgap)\bigl(\RE K_\eps+\log_2(2\RE)\bigr),
& \text{if } \RE\ge1
\end{dcases}
\]
true-model queries, for an explicit universal constant \(C\le 32\).
\end{theorem}

Compared with the uniform finite-step schedule in \cref{thm:ievi-pe},
the adaptive bound retains the linear dependence on \(\REbar\), replaces
\(\log(1/\eps)\) by \(K_\eps\) up to additive constants, and adds
the displayed search overhead.

\begin{algorithm}[!htbp]
\caption{\AIEVI{} for policy evaluation}
\label{alg:a-ievi}
\begin{algorithmic}
\Require Initial value function \(V_0\), target relative precision \(\eps\in(0,1)\)
\State Compute \(B_0\gets\norm{\BR(V_0)}_\infty\)
\If{\(B_0=0\)}
  \State \Return \(V_0\)
\EndIf
\State Set \(T_\eps\gets\eps\dgap B_0/(1+\gamma)\)
\State Set \(K_\eps\gets\max\{1,\ln(1/\eps)+2\ln((1+\gamma)/\dgap)\}\)
\State Initialize \(\Lambda_0\gets 1\)
\For{\(i=0,1,2,\ldots\)}
  \State Set \(h_i\gets[\dgap(2\Lambda_i-1)]^{-1}\), \(m_i\gets\ceil{\log_2(8/\dgap)}\), and \(N_i\gets\ceil{4\Lambda_iK_\eps}\)
  \State Restart \(W\gets V_0\)
  \For{\(k=1,\ldots,N_i\)}
    \State Set \(W\gets\Phi_{h_i}^{m_i}(W)\)
  \EndFor
  \If{\(\norm{\BR(W)}_\infty\le T_\eps\)}
    \State \Return \(W\)
  \EndIf
  \State Set \(\Lambda_{i+1}\gets2\Lambda_i\)
\EndFor
\end{algorithmic}
\end{algorithm}

The restart in \cref{alg:a-ievi} is part of the proof contract: the first successful epoch is analyzed from the common initial error \(\norm{V_0-V^\pi}_\infty\), so failed earlier hypotheses do not enter that epoch's error term. The theorem here analyzes the restarted algorithm; \cref{cor:adaptive-incumbent} gives a version that retains the best-residual epoch endpoint.

\begin{lemma}[Adaptive residual threshold]
\label[lemma]{lem:adaptive-threshold}
Let
\[
K_\eps:=\max\left\{1,\ln(1/\eps)+2\ln\left(\frac{1+\gamma}{\dgap}\right)\right\}.
\]
Then
\[
e^{-K_\eps}
\le
\eps\left(\frac{\dgap}{1+\gamma}\right)^2.
\]
\end{lemma}

\begin{proof}
Let \(X:=\ln(1/\eps)+2\ln((1+\gamma)/\dgap)\). Since \(K_\eps=\max\{1,X\}\ge X\) and \(z\mapsto e^{-z}\) is decreasing,
\[
e^{-K_\eps}
\le
e^{-X}
=
\eps\left(\frac{\dgap}{1+\gamma}\right)^2.
\]
\end{proof}

\begin{lemma}[Successful-epoch contraction for \AIEVI{}]
\label[lemma]{lem:a-ievi-successful-epoch}
Let \(i^\star\) be the first epoch such that
\(\Lambda_{i^\star}\ge1\) and \(\Lambda_{i^\star}\ge\RE\). During epoch
\(i^\star\),
\[
\norm{\hat M_{h_{i^\star}}^{m_{i^\star}}}_\infty
\le
1-\frac{1}{4\Lambda_{i^\star}}.
\]
\end{lemma}

\begin{proof}
Because the search gives \(\Lambda_{i^\star}\ge1\) and
\(\Lambda_{i^\star}\ge\RE\), \cref{lem:resolvent-defect}, applied in induced norm
to the decomposition \(\hat M_h^m=K(h)^{-1}+h(Y^\pi)^mK(h)^{-1}L^\pi\) from the
proof of \cref{lem:ievi-contraction}, and
\cref{lem:per-step-modulus} apply with \(\Lambda=\Lambda_{i^\star}\),
\(h=h_{i^\star}\), and \(m=m_{i^\star}\), giving
\[
\norm{\hat M_{h_{i^\star}}^{m_{i^\star}}}_\infty
\le
1-\frac{1}{4\Lambda_{i^\star}}.
\]
\end{proof}

\begin{lemma}[Restarted doubling query count]
\label[lemma]{lem:adaptive-query-count}
Let \(K\ge1\), \(m=\ceil{\log_2(8/\dgap)}\), and \(\Lambda_i=2^i\). Let
\(i^\star\) be the first index with \(\Lambda_{i^\star}\ge1\) and
\(\Lambda_{i^\star}\ge\RE\). Suppose epochs \(0,\ldots,i^\star\) use
\(N_i=\ceil{4\Lambda_iK}\) outer updates, each outer update costs \(m\) charged
correction rounds, each epoch ends with one residual check, and there is one
initial residual evaluation. Then the total charged query count satisfies
\[
Q
\le
\begin{dcases}
C\ln(8/\dgap)(K+1), & \text{if } \RE<1,\\[2pt]
C\ln(8/\dgap)\bigl(\RE K+\log_2(2\RE)\bigr),
& \text{if } \RE\ge1
\end{dcases}
\]
for a universal constant \(C\le32\).
\end{lemma}

\begin{proof}
The accounting assumption gives
\[
Q
\le
1+\sum_{i=0}^{i^\star}\bigl(m\ceil{4\Lambda_iK}+1\bigr).
\]
Using \(\ceil{x}\le x+1\) and \(\sum_{i=0}^{i^\star}\Lambda_i=2\Lambda_{i^\star}-1\),
\[
Q
\le
1+4mK(2\Lambda_{i^\star}-1)+(m+1)(i^\star+1).
\]
If \(\RE<1\), then \(\Lambda_0=1\) is accepted, so \(i^\star=0\). Therefore
\[
Q
\le
1+4mK+(m+1)
\le
4mK+m+2.
\]
Set \(x:=\log_2(8/\dgap)\). Since \(x\ge3\) and \(m\le4x/3\), this is bounded
by \(C\ln(8/\dgap)(K+1)\) for a universal \(C\le32\).

If \(\RE=1\), then \(i^\star=0\), \(\Lambda_{i^\star}=1<2\RE\), and \(i^\star+1=1<2+\log_2\RE\).
If \(\RE>1\), then \(i^\star\ge1\) and the previous epoch satisfies \(\Lambda_{i^\star-1}<\RE\), so
\(\Lambda_{i^\star}<2\RE\) and \(i^\star+1<2+\log_2\RE\). In both cases,
\[
\Lambda_{i^\star}\le2\RE,
\qquad
i^\star+1\le2+\log_2\RE.
\]
Hence
\[
Q
\le
16mK\RE
+(m+1)(2+\log_2\RE)+1.
\]
Set \(x:=\log_2(8/\dgap)\) and \(L:=\log_2(2\RE)\). Since \(x\ge3\) and \(L\ge1\),
\[
\begin{alignedat}{2}
2+\log_2\RE&\le2L,
&\qquad
m&\le\frac{4}{3}x,
\\
m+1&\le\frac{5}{3}x,
&\qquad
1&\le\frac{1}{3}xL.
\end{alignedat}
\]
Substitution gives
\[
\begin{aligned}
Q
&\le
\frac{64}{3}x\RE K+\frac{11}{3}xL
\\
&\le
22x(\RE K+L).
\end{aligned}
\]
Converting the outer logarithm from base \(2\) to the natural base gives the displayed bound with \(C\le22/\ln 2<32\).
\end{proof}

\begin{proof}[Proof of \cref{thm:a-ievi}]
If \(B_0=0\), then \(\BR(V_0)=0\), so \(V_0=V^\pi\) and the claim is immediate. Assume \(B_0>0\).

Let \(i^\star\) be the first epoch satisfying
\(\Lambda_{i^\star}\ge1\) and \(\Lambda_{i^\star}\ge\RE\). By
\cref{lem:ievi-contraction,lem:per-step-modulus} with \(\Lambda=\Lambda_{i^\star}\),
\(h=h_{i^\star}\), and \(m=m_{i^\star}\), after \(N_{i^\star}\) restarted outer
updates in that epoch,
\[
\norm{W-V^\pi}_\infty
\le
\left(1-\frac{1}{4\Lambda_{i^\star}}\right)^{N_{i^\star}}
\norm{V_0-V^\pi}_\infty
\le
e^{-K_\eps}\norm{V_0-V^\pi}_\infty.
\]
By \cref{lem:adaptive-threshold},
\[
\begin{aligned}
e^{-K_\eps}
&\le
\eps\left(\frac{\dgap}{1+\gamma}\right)^2.
\\
\norm{\BR(W)}_\infty
&\le
(1+\gamma)\norm{W-V^\pi}_\infty
\le
\eps\frac{\dgap^2}{1+\gamma}\norm{V_0-V^\pi}_\infty.
\end{aligned}
\]
By \cref{lem:residual-error}, \(B_0\ge\dgap\norm{V_0-V^\pi}_\infty\). Hence the last display is at most
\[
\eps\frac{\dgap B_0}{1+\gamma}
=
T_\eps.
\]
\Cref{alg:a-ievi} terminates no later than the first successful epoch.

Let \(W_{\mathrm{out}}\) denote the value returned by the algorithm. Its stopping test and \cref{lem:residual-error} give
\[
\norm{W_{\mathrm{out}}-V^\pi}_\infty
\le
\frac{1}{\dgap}\norm{\BR(W_{\mathrm{out}})}_\infty
\le
\frac{T_\eps}{\dgap}
=
\frac{\eps B_0}{1+\gamma}
\le
\eps\norm{V_0-V^\pi}_\infty,
\]
where the last inequality uses the lower bound on the value error at \(V_0\) in \cref{lem:residual-error}.

\Cref{lem:adaptive-query-count} applies with \(K=K_\eps\), where the charged
queries are policy-evaluation true-model applications. This gives the stated
dual-regime bounds.
\end{proof}

\section{Adaptive control variant}
\label[appsec]{app:adaptive-control}

The adaptive Control analogue uses the same restarted doubling search, but replaces the policy-evaluation residual by the optimality residual
\[
\BR^\star(V)=\Tstar V-V.
\]
Given \(B_0^\star:=\norm{\BR^\star(V_0)}_\infty\), it sets
\[
T_\eps^\star:=\frac{\eps\dgap B_0^\star}{1+\gamma},
\qquad
K_\eps:=\max\{1,\ln(1/\eps)+2\ln((1+\gamma)/\dgap)\},
\]
and in epoch \(i\) applies \(N_i=\ceil{4\Lambda_iK_\eps}\) updates of the control map \(\Phi_{h_i}^{\star,m_i}\), with \(h_i=[\dgap(2\Lambda_i-1)]^{-1}\) and \(m_i=\ceil{\log_2(8/\dgap)}\), restarted from \(V_0\). The algorithm returns once \(\norm{\BR^\star(W)}_\infty\le T_\eps^\star\).

\begin{algorithm}[!htbp]
\caption{\AIEVI{} for control}
\label{alg:a-ievi-control}
\begin{algorithmic}
\Require Initial value function \(V_0\), target relative precision \(\eps\in(0,1)\)
\State Compute \(B_0^\star\gets\norm{\BR^\star(V_0)}_\infty\)
\If{\(B_0^\star=0\)}
  \State \Return \(V_0\)
\EndIf
\State Set \(T_\eps^\star\gets\eps\dgap B_0^\star/(1+\gamma)\)
\State Set \(K_\eps\gets\max\{1,\ln(1/\eps)+2\ln((1+\gamma)/\dgap)\}\)
\State Initialize \(\Lambda_0\gets1\)
\For{\(i=0,1,2,\ldots\)}
  \State Set \(h_i\gets[\dgap(2\Lambda_i-1)]^{-1}\), \(m_i\gets\ceil{\log_2(8/\dgap)}\), and \(N_i\gets\ceil{4\Lambda_iK_\eps}\)
  \State Restart \(W\gets V_0\)
  \For{\(k=1,\ldots,N_i\)}
    \State Set \(W\gets\Phi_{h_i}^{\star,m_i}(W)\)
  \EndFor
  \If{\(\norm{\BR^\star(W)}_\infty\le T_\eps^\star\)}
    \State \Return \(W\)
  \EndIf
  \State Set \(\Lambda_{i+1}\gets2\Lambda_i\)
\EndFor
\end{algorithmic}
\end{algorithm}

\begin{theorem}[Adaptive Control complexity]
\label{thm:adaptive-control}
The restarted adaptive Control variant returns \(W\) satisfying
\[
\norm{W-V^\star}_\infty
\le
\eps\norm{V_0-V^\star}_\infty
\]
within the same dual-regime iteration-complexity limits as \cref{thm:a-ievi}:
\[
Q(\eps)
\le
\begin{dcases}
C\ln(8/\dgap)(K_\eps+1), & \text{if } \RE<1,\\[2pt]
C\ln(8/\dgap)\bigl(\RE K_\eps+\log_2(2\RE)\bigr),
& \text{if } \RE\ge1,
\end{dcases}
\]
with policy-evaluation true-model queries replaced by action-wise true-model
applications \(V\mapsto\{\PKernel^aV\}_{a\in\cA}\).
\end{theorem}

\begin{proof}
If \(B_0^\star=0\), then \(\BR^\star(V_0)=0\), so \(V_0=V^\star\).
Otherwise, let \(i^\star\) be the first epoch with \(\Lambda_{i^\star}\ge1\)
and \(\Lambda_{i^\star}\ge\RE\). By \cref{lem:control-finite-inner-error} and
\cref{lem:per-step-modulus} applied with \(\Lambda=\Lambda_{i^\star}\),
\(h=h_{i^\star}\), and \(m=m_{i^\star}\), one control update in epoch
\(i^\star\) satisfies
\[
\norm{\Phi_{h_{i^\star}}^{\star,m_{i^\star}}(V)-V^\star}_\infty
\le
\left(1-\frac{1}{4\Lambda_{i^\star}}\right)
\norm{V-V^\star}_\infty.
\]
After \(N_{i^\star}\) restarted updates,
\[
\norm{W-V^\star}_\infty
\le
e^{-K_\eps}\norm{V_0-V^\star}_\infty
\le
\eps\left(\frac{\dgap}{1+\gamma}\right)^2
\norm{V_0-V^\star}_\infty.
\]
Here the second inequality uses \cref{lem:adaptive-threshold}.
Using \cref{lem:optimality-residual-error},
\[
\norm{\BR^\star(W)}_\infty
\le
(1+\gamma)\norm{W-V^\star}_\infty
\le
\eps\frac{\dgap^2}{1+\gamma}\norm{V_0-V^\star}_\infty
\le
\frac{\eps\dgap B_0^\star}{1+\gamma}
=
T_\eps^\star.
\]
The algorithm terminates no later than epoch \(i^\star\). Let \(W\) be the returned value function. The upper bound on the value error in \cref{lem:optimality-residual-error} gives
\[
\norm{W-V^\star}_\infty
\le
\frac{1}{\dgap}\norm{\BR^\star(W)}_\infty.
\]
The stopping test gives \(\norm{\BR^\star(W)}_\infty\le T_\eps^\star\), hence
\[
\norm{W-V^\star}_\infty
\le
\frac{T_\eps^\star}{\dgap}
=
\frac{\eps B_0^\star}{1+\gamma}.
\]
Finally, the lower bound on the value error applied at \(V_0\) gives
\[
\begin{aligned}
B_0^\star
&=
\norm{\BR^\star(V_0)}_\infty
\le
(1+\gamma)\norm{V_0-V^\star}_\infty,
\\
\norm{W-V^\star}_\infty
&\le
\eps\norm{V_0-V^\star}_\infty.
\end{aligned}
\]

\Cref{lem:adaptive-query-count} applies with \(K=K_\eps\), where the charged
queries are action-wise true-model applications
\(V\mapsto\{\PKernel^aV\}_{a\in\cA}\). This gives the stated dual-regime query
bound.
\end{proof}

\section{Adaptive epochs initialized from a residual incumbent}
\label[appsec]{app:adaptive-incumbent}

The restarted analysis protects each successful epoch from errors accumulated
under earlier, unsuccessful parameter choices. We can preserve this protection
while keeping useful progress: retain the epoch endpoint with the smallest true
Bellman residual and start the next epoch from it.

\begin{corollary}[Epochs initialized from a residual incumbent]
\label[corollary]{cor:adaptive-incumbent}
In the exact-operator setting of \cref{thm:a-ievi,thm:adaptive-control}, let
\(0<\eps<1\) and
\(B(V):=\norm{TV-V}_\infty\), using \(T=T^\pi\) for Policy Evaluation and
\(T=\Tstar\) for Control. Assume \(B_0:=B(V_0)>0\), and set
\[
K:=\max\left\{1,\ln(1/\eps)+2\ln\left(\frac{1+\gamma}{\dgap}\right)\right\}.
\]
The epoch parameters are
\[
\begin{alignedat}{2}
\Lambda_i&:=2^i,
&\qquad h_i&:=[\dgap(2\Lambda_i-1)]^{-1},\\
m&:=\ceil{\log_2(8/\dgap)},
&\qquad N_i&:=\ceil{4\Lambda_iK}.
\end{alignedat}
\]
Initialize \(Z=V_0\). At epoch \(i\), apply \(N_i\) exact \(m\)-round
updates with step size \(h_i\) to \(Z\) to obtain \(W\), and retain whichever
of \(Z\) and \(W\) has smaller residual, keeping \(Z\) on ties. Stop when the retained residual is
at most \(\eps\dgap B_0/(1+\gamma)\). With the incumbent residual cached,
this procedure has the same true-model query bound and relative value-error
guarantee as the restarted procedure, for both Policy Evaluation and Control.
\end{corollary}

\begin{proof}
The retained iterate always satisfies \(B(Z)\le B_0\), hence
\(\norm{Z-V^\dagger}_\infty\le B_0/\dgap\). At the first epoch with
\(\Lambda_i\ge\max\{1,\RE\}\), the contraction bound of
\cref{lem:ievi-contraction} (\cref{lem:control-finite-inner-error} for Control)
with \cref{lem:per-step-modulus} gives
\[
\norm{W-V^\dagger}_\infty
\le
\left(1-\frac{1}{4\Lambda_i}\right)^{N_i}\frac{B_0}{\dgap}
\le
e^{-K}\frac{B_0}{\dgap}.
\]
Consequently, by \cref{lem:adaptive-threshold},
\[
B(W)
\le
(1+\gamma)e^{-K}\frac{B_0}{\dgap}
\le
\frac{\eps\dgap B_0}{1+\gamma}.
\]
The retained iterate meets the same threshold and therefore the relative-error
target, by \cref{lem:residual-error,lem:optimality-residual-error}. Comparing
cached residuals adds no true-model query: the cost through epoch \(i\) remains
at most
\[
1+\sum_{j=0}^{i}(mN_j+1).
\]
The original query-count argument in \cref{lem:adaptive-query-count} applies.
\end{proof}

If \(B_0=0\), return \(V_0\) immediately. This corollary concerns prescribed
epochs in which the inner planning problems are solved exactly; it does not establish a bound for the practical
one-round stall schedule.

\section{Numerical one-round updates}
\label[appsec]{app:numerical-one-round}

The main analysis assumes that each surrogate planning problem is solved exactly. For the one-round update,
numerical error enters as an additive perturbation, which allows us to quantify
the accuracy needed from the inner solver.

Let \(F_h(V)\) be the exact one-round update with \(h>0\), and write
\(E=\Einf\), with the action-wise error used for
Control. Suppose the numerical output satisfies
\[
\norm{\widetilde V_{k+1}-F_{h_k}(\widetilde V_k)}_\infty\le\delta_k.
\]
The error \(e_k:=\norm{\widetilde V_k-V^\dagger}_\infty\) then obeys
\[
e_{k+1}\le\mu_1(h_k)e_k+\delta_k,
\]
where substitution of \(m=1\) into \cref{lem:ievi-contraction} gives
\begin{equation}
\label{eq:one-round-modulus}
\mu_1(h)
=
\frac{1}{1+h\dgap}
+
\frac{h^2E(1+\gamma+h\dgap)}{(1+h)(1+h\dgap)^2}.
\end{equation}
If \(\mu_1(h_k)\le q<1\) and \(\delta_k\le\bar\delta\) uniformly,
induction yields
\[
e_k\le q^k e_0+\bar\delta\frac{1-q^k}{1-q}.
\]
Thus a fixed accuracy for the surrogate value computation gives a bound on the error floor. A shifted
surrogate Bellman residual at most \(\tau_k\) provides the value-error bound
\(\delta_k\le\tau_k/(1-\gamma_{h_k})\).

The residual monitored by the adaptive procedure admits a direct bound as
well. With \(B(V):=\norm{TV-V}_\infty\),
\begin{equation}
\label{eq:one-round-residual}
B(F_h(V))\le\frac{1+hE}{1+h\dgap}B(V).
\end{equation}
For Control, define
\[
S_V(W)(x)
:=
\sup_{a\in\cA}\left\{
R^a(x)+\gamma(\PKernel^a V)(x)
+\gamma\bigl(\PKernelhat^a(W-V)\bigr)(x)
\right\};
\]
for Policy Evaluation, use the fixed-policy counterpart. Then \(S_V\) is a
\(\gamma\)-contraction, \(S_V(V)=TV\), and
\[
\norm{TW-S_V(W)}_\infty\le E\norm{W-V}_\infty.
\]
The last inequality follows from the action-wise bound and the inequality for
differences of suprema. The exact one-round equation
\(F=V/(1+h)+hS_V(F)/(1+h)\) gives
\[
\begin{aligned}
\norm{F-V}_\infty&\le\frac{h}{1+h\dgap}B(V),\\
S_V(F)-F&=\frac{F-V}{h}.
\end{aligned}
\]
Combining these relations proves \cref{eq:one-round-residual}. For a numerical
output \(\widetilde F\) within \(\delta\) of \(F\), the
\((1+\gamma)\)-Lipschitz property of \(B\) gives
\[
B(\widetilde F)
\le
\frac{1+hE}{1+h\dgap}B(V)+(1+\gamma)\delta.
\]
When \(E<\dgap\) and \(B(V)>0\), exact updates strictly decrease the
residual. Numerical updates do so if
\[
(1+\gamma)\delta
<
\left(1-\frac{1+hE}{1+h\dgap}\right)B(V).
\]
At \(E=\dgap\) the exact bound gives only nonincrease; above it the bound
does not certify decrease. These sufficient conditions do not give a
termination theorem for the practical stall schedule. The true-residual
stopping certificate still applies whenever its target is met and the true
residual is evaluated exactly.

\section{Practical residual-driven adaptive schedule}
\label[appsec]{app:adaptive-heuristic}

The practical Control studies use a one-round \AIEVI{} schedule that reduces \(h\) when the Bellman residual stalls, carrying the current iterate forward instead of restarting from \(V_0\) at a doubled error hypothesis. \Cref{alg:adaptive-heuristic-control} describes this schedule. Its reference parameters are \(h_{\mathrm{init}}=10^6\), \(h_{\min}=1\), \(\beta=0.1\), and \(S=3\), with one defect-correction round per outer update. \Cref{fig:threshold-criterion-sensitivity,fig:aievi-schedule-sensitivity} examine threshold and schedule sensitivity for this practical variant. The separate common-solver study specifies its numerical solver and stopping rule in \cref{app:final-control}. \Cref{fig:main-results}\,(a) uses this practical schedule with the numerical implementation described in \cref{app:exp-planning-implementations}.

The endpoint choices have direct numerical interpretations. The floor \(h_{\min}=1\) sets the lower end of the schedule at the unit Bellman-residual-flow time scale; under explicit Euler, this unit step is ordinary \VI{} (\cref{sec:setup}). The initial value \(h_{\mathrm{init}}=10^6\) represents the opposite end of the same scale. With \(m=1\), \IEVI{} tends to OS-VI as \(h\to\infty\) (\cref{prop:osvi-limit}); for \(\gamma=0.99\), \(h_{\mathrm{init}}\dgap=10^4\), so the first attempted step lies in this large-\(h\) regime while using ordinary floating-point arithmetic. The remaining parameters \(\beta\) and \(S\) are schedule choices; \cref{fig:aievi-schedule-sensitivity} reports their sensitivity at \(q_{\mathrm{SH}}(10^{-3})\).

\begin{algorithm}[!htbp]
\caption{Practical one-round residual-driven adaptive schedule for control}
\label{alg:adaptive-heuristic-control}
\begin{algorithmic}
\Require Initial value \(V_0\), initial step and floor \(h_{\mathrm{init}}\ge h_{\min}>0\), decay factor \(\beta\in(0,1)\), integer stall patience \(S\ge 1\), integer query budget \(Q\ge 1\)
\State Compute \(U^a\gets \PKernel^aV_0\) for all \(a\in\cA\); set \(B^\star\gets\norm{\BR^\star(V_0)}_\infty\)
\State Initialize \(V\gets V_0\), \(h\gets h_{\mathrm{init}}\), \(c\gets 0\), \(q\gets 1\)
\While{\(q<Q\)}
  \State Form \(\tilde r^a[V,V]\gets\frac{1}{1+h}V+\frac{h}{1+h}\bigl(R^a+\gamma(U^a-\PKernelhat^aV)\bigr)\) for each \(a\in\cA\)
  \State \(U_{\mathrm{new}}\gets\) numerical approximation to the optimal value of the surrogate MDP with rewards \(\tilde r^a[V,V]\), transitions \(\PKernelhat^a\), and discount \(\gamma_h\), using the solver and stopping rule specified for the study \Comment{surrogate-only computation, uncharged}
  \If{\(U_{\mathrm{new}}\) is nonfinite or \(\norm{U_{\mathrm{new}}}_\infty\) exceeds the divergence envelope}
    \State \(h\gets\max(h_{\min},\beta h)\), \(c\gets 0\) \Comment{reject; no true-model query}
    \If{\(h\le h_{\min}\)}
      \State \Return \(V\) with guard-failure status
    \EndIf
    \State \textbf{continue} \Comment{\(V\) unchanged}
  \EndIf
  \State Compute \(U^a_{\mathrm{new}}\gets \PKernel^aU_{\mathrm{new}}\) for all \(a\in\cA\); set \(\eta\gets\norm{\Tstar U_{\mathrm{new}}-U_{\mathrm{new}}}_\infty\) \Comment{one charged query}
  \State \(V\gets U_{\mathrm{new}}\), \(U^a\gets U^a_{\mathrm{new}}\), \(q\gets q+1\)
  \If{\(\eta<B^\star\)}
    \State \(B^\star\gets\eta\), \(c\gets 0\)
  \Else
    \State \(c\gets c+1\)
    \If{\(c\ge S\)}
      \State \(h\gets\max(h_{\min},\beta h)\), \(c\gets 0\)
    \EndIf
  \EndIf
\EndWhile
\State \Return \(V\)
\end{algorithmic}
\end{algorithm}

\Cref{alg:adaptive-heuristic-control} shares the residual-feedback principle of \AIEVI{}: progress is judged against the best-so-far Bellman residual, and the step size \(h\) is contracted when the residual stalls. Where \cref{alg:a-ievi-control} maintains an explicit hypothesis \(\Lambda_i\) for \(\REbar\) and tests it through the residual certificate of \cref{lem:optimality-residual-error}, \cref{alg:adaptive-heuristic-control} replaces the explicit hypothesis with the empirical signal of stalled residuals and contracts \(h\) by a fixed factor \(\beta\) along the trajectory rather than restarting at a doubled hypothesis. No analogue of \cref{thm:adaptive-control}'s complexity bound is proved for this practical schedule. The planning panel in \cref{fig:main-results}\,(a), the Control sensitivity studies, and the common-solver study use this schedule.

The counter in \cref{alg:adaptive-heuristic-control} uses the common-solver study's convention of actual true-model applications, including initialization; a rejected surrogate candidate does not increase it. The floor guard returns the current value estimate when the rejection update leaves the step size at its minimum. Neither a budget exit nor a guard-failure exit certifies convergence. The original practical plots instead retain their outer-attempt indices, as detailed in \cref{app:exp-planning-implementations}. Numerical iteration caps and additional stopping tests are specified by each study.

A variant that restores the smallest-residual estimate at step-size reductions is specified and evaluated in \cref{app:incumbent-restoration-experiment}.


\section{\IEDyna{} sampling model and algorithm}
\label[appsec]{app:ie-dyna}
\label[appsec]{app:stochastic}

\IEDyna{} is the RL analogue of the Control construction in \cref{eq:control-defect-shifted,eq:control-surrogate-solve}. The deterministic inner loop evaluates a full action-wise defect term before each surrogate-planning round. \IEDyna{} keeps the same surrogate-planning structure, but replaces each full defect sweep by coordinate-wise sampled updates.

\subsection{Sampling model and surrogate update}

We assume a finite discounted MDP and a generative sampling mechanism. When queried at \((x,a)\), the environment returns a random reward \(\mathsf{R}(x,a)\sim\RKernel(\cdot\mid x,a)\) and successor \(\mathsf{X}^+(x,a)\), with
\[
\begin{alignedat}{2}
\EE{\mathsf{R}(x,a)}=R(x,a),
\qquad&
\Prob{\mathsf{X}^+(x,a)=y}=\PKernel(y\mid x,a).
\end{alignedat}
\]
The algorithm samples state-action coordinates uniformly,
\[
(X_t,A_t)\sim\operatorname{Unif}(\cX\times\cA),
\]
so each inner stochastic update uses one physical transition sample.

The local visit count indexes the stochastic-approximation learning rates. After
\(t\) samples, define
\[
N_t(x,a,y):=\sum_{\ell=0}^{t-1}\mathbf{1}\{(X_\ell,A_\ell,X_\ell^+)=(x,a,y)\},
\qquad
N_t(x,a):=\sum_{y\in\cX}N_t(x,a,y).
\]
The \IEDyna{} update does not prescribe how the surrogate is estimated. It
takes as input any update rule that maps the sample history to a row-stochastic
kernel \(\PKernelhat_t\). Maximum-likelihood tabular rows, parametric model
updates, and experiment-specific perturbations all fit this requirement. At an
unvisited pair, \(N_t(x,a)=0\) and every probability row maximizes the
likelihood; the implementation keeps the row of the initial surrogate
\(\PKernelhat_0\) there. The
model-error parameter \(\lambda\) used in the plots belongs to the surrogate
families in \cref{app:exp-details}; it is not an input of the \IEDyna{}
algorithm.

\subsection{Stochastic defect tracker}

Fix an outer step \(k\), step size \(h_k\), and inner sample budget \(J\). During outer step \(k\), \(V_k\) remains fixed. The algorithm initializes
\[
U_{k,0}:=V_k,
\qquad
D_{k,0}:=D_k,
\]
where \(D_{k,0}\in\RR^{|\cX|\times|\cA|}\) is a stochastic defect tracker. Define the effective discount
\[
\gamma_{h_k}:=\frac{h_k\gamma}{1+h_k}.
\]
The limiting convention \(h_k=\infty\) is interpreted as \((1+h_k)^{-1}=0\), \(h_k/(1+h_k)=1\), and \(\gamma_{h_k}=\gamma\).

At inner stage \(j\in\{1,\ldots,J\}\), let \(t=kJ+j-1\). The algorithm draws a sample, updates the transition counts to \(N_{t+1}\), and applies the surrogate update rule to form \(\PKernelbar_{k,j}:=\PKernelhat_{t+1}\). The defect-corrected reward that deterministic \IEVI{} would evaluate at the current inner value and this surrogate is
\[
\Delta_{k,j}(x,a)
:=
R(x,a)
+
\gamma\sum_{y\in\cX}
\bigl(\PKernel(y\mid x,a)-\PKernelbar_{k,j}(y\mid x,a)\bigr)
U_{k,j-1}(y).
\]
After drawing \((X_t,A_t)\), let \(R_t\) and \(X_t^+\) denote the observed reward and successor. \IEDyna{} forms the single-sample defect-corrected reward target
\begin{equation}
\label{eq:ievi-dyna-sample-target}
Y_{k,j}
:=
R_t
+
\gamma U_{k,j-1}(X_t^+)
-
\gamma\sum_{y\in\cX}
\PKernelbar_{k,j}(y\mid X_t,A_t)U_{k,j-1}(y).
\end{equation}

Let \(\{\alpha_n\}_{n\ge1}\subset(0,1]\) be a learning-rate sequence indexed by local state-action visits, and set
\[
n_t:=N_{t+1}(X_t,A_t).
\]
The tracker is updated only at the sampled coordinate:
\[
D_{k,j}(x,a)
:=
\begin{cases}
(1-\alpha_{n_t})D_{k,j-1}(x,a)+\alpha_{n_t}Y_{k,j},
& (x,a)=(X_t,A_t),\\[0.8ex]
D_{k,j-1}(x,a),
& (x,a)\ne(X_t,A_t).
\end{cases}
\]
From the updated tracker, \IEDyna{} constructs the shifted reward
\[
\tilde r_{k,j}(x,a)
:=
\frac{1}{1+h_k}V_k(x)
+
\frac{h_k}{1+h_k}D_{k,j}(x,a).
\]
The next inner value \(U_{k,j}\) is the optimal value function of the surrogate MDP with transition \(\PKernelbar_{k,j}\), reward \(\tilde r_{k,j}\), and effective discount \(\gamma_{h_k}\):
\[
U_{k,j}(x)
=
\max_{a\in\cA}
\left\{
\tilde r_{k,j}(x,a)
+
\gamma_{h_k}\sum_{y\in\cX}\PKernelbar_{k,j}(y\mid x,a)U_{k,j}(y)
\right\}.
\]
The updated surrogate is retained as \(\PKernelhat_{t+1}\) for the next stochastic correction.

\subsection{\IEDyna{} algorithm}

\begin{algorithm}[!htbp]
\caption{\IEDyna{}}
\label{alg:ievi-dyna}
\begin{algorithmic}
\Require Initial value \(V_0\), step sizes \(\{h_k\}\), inner sample budget \(J\), local-count learning rates \(\{\alpha_n\}_{n\ge1}\), initial row-stochastic surrogate \(\PKernelhat_0\), and a surrogate update rule
\State Initialize transition counts and tracker to \(N_0\gets0\) and \(D_0\gets0\)
\For{\(k=0,1,2,\ldots\)}
  \State Set \(U_{k,0}\gets V_k\), \(D_{k,0}\gets D_k\), and effective discount \(\gamma_{h_k}\) as above
  \For{\(j=1,\ldots,J\)}
    \State Set \(t\gets kJ+j-1\)
    \State Sample \((X_t,A_t)\sim\operatorname{Unif}(\cX\times\cA)\) and query the environment for \(R_t,X_t^+\)
    \State Update counts, set \(n_t\gets N_{t+1}(X_t,A_t)\), and fit
    \(\PKernelbar_{k,j}\gets\PKernelhat_{t+1}\)
    \State Form the stochastic defect-corrected reward target \(Y_{k,j}\) as in \cref{eq:ievi-dyna-sample-target}
    \State Update \(D_{k,j}(X_t,A_t)\) toward \(Y_{k,j}\) using step size \(\alpha_{n_t}\)
    \State Set \(\tilde r_{k,j}(x,a)\gets \frac{1}{1+h_k}V_k(x)+\frac{h_k}{1+h_k}D_{k,j}(x,a)\)
    \State Set \(U_{k,j}\) to the optimal value of the surrogate MDP \((\tilde r_{k,j},\PKernelbar_{k,j},\gamma_{h_k})\)
  \EndFor
  \State Set \(V_{k+1}\gets U_{k,J}\) and \(D_{k+1}\gets D_{k,J}\)
\EndFor
\end{algorithmic}
\end{algorithm}

The algorithm is zero-initialized in the defect tracker: \(D_0(x,a)=0\) for all \((x,a)\). Thus unsampled state-action pairs receive no artificial reward value. Reward information enters through realized samples and then propagates through surrogate planning.

\subsection{Run variant used in the Cliffwalk RL panel}
\label[appsec]{app:ie-dyna-run-variant}

The Cliffwalk RL panel in \cref{fig:main-results}\,(b) uses the coordinate update and carried defect tracker in \cref{alg:ievi-dyna}, with a fixed step size $h=0.03$, one inner planning round ($J=1$), and a batch of $B=10$ sampled coordinate updates before that round. Its learning rate is $\alpha_n=3/(3+n)$, where $n$ is the updated state-action pair's visit count. OS-Dyna uses $B=30$ and constant learning rate $0.01$; Q-Learning uses $\alpha_n=n^{-0.8}$.

These settings were selected on ten tuning seeds by normalized policy-value $L_1$ error integrated through $40{,}000$ nominal samples. Surrogate planning uses five policy-iteration sweeps per round.


\section{Limitations and compute details}
\label[appsec]{app:disclosures}

\paragraph{Scope.}
The exact-operator \IEVI{} guarantees are stated for bounded value functions on measurable state and action spaces under the regularity assumptions in \cref{sec:setup,app:notation}. The policy-evaluation analysis is linear under a fixed policy. The Control analysis uses the Bellman optimality operator on \(\BX\), near-optimal action selectors with vanishing slack when suprema are not attained, and the action-wise model-error scalar in \cref{prop:control-error-equivalence}. The one-round perturbation analysis in \cref{app:numerical-one-round} covers bounded numerical errors in surrogate planning under a uniform contraction margin and gives a sufficient condition for residual decrease. The numerical surrogate planning computations in \cref{fig:main-results}\,(a) are documented separately in \cref{app:exp-planning-implementations}; the exact-operator adaptive complexity theorem is not a numerical-solver error guarantee. A termination bound for the practical stall schedule, function approximation, partial observability, stochastic \IEDyna{} convergence, and wall-clock runtime guarantees remain outside the analysis. Weighted-\(L^p\) approximate-DP bounds use concentrability coefficients \citep{Munos07, Munos08JMLR, ScherrerGhavamzadehGabillonetal2015}. OS-VI also provides a weighted-norm analysis using a \(\chi^2\)-type model discrepancy as a sufficient construction \citep{RakhshaWangGhavamzadehFarahmand2022}. A weighted-norm theorem for the \IEVI{} resolvent--defect decomposition is left to follow-up work.

\paragraph{Higher-order implicit schemes.}
The paper does not rule out higher-order, multistep, or Runge--Kutta discretizations for Bellman residual flows. The results here cover the backward-Euler construction because the proof uses two facts preserved by its resolvent: unconditional contraction in \(\norm{\cdot}_\infty\) and positivity after the true kernel is replaced by \(\PKernelhat\). Related contractivity results for numerical initial-value methods suggest care when combining higher order with maximum-norm nonexpansiveness \citep{Spijker1983, Kraaijevanger1991}. Schemes with signed stages, history terms, or intermediate equations that do not correspond to MDPs require a proof that the induced Bellman update still contracts in the norm used here and that its surrogate subproblems remain valid planning problems.

\paragraph{Cost model.}
The iteration-complexity bounds count access to the true model. For Policy Evaluation, one query is an application \(V\mapsto \PKernelpi V\). For Control, one query is an action-wise application \(V\mapsto\{\PKernel^aV\}_{a\in\cA}\). Surrogate-only planning, including solving the discounted surrogate MDPs inside \IEVI{}, is not charged. This convention isolates scarce true-model interaction; it is not a wall-clock runtime bound. The weighted-cost and timing experiments separately account for surrogate computation.

\paragraph{\IEDyna{} boundary.}
\Cref{app:ie-dyna} specifies \IEDyna{} as a tabular RL algorithm, including the sampling model, learned surrogate, defect tracker, shifted reward, and pseudocode. The manuscript does not include a proof that its iterates fix the true value function, nor does it state unbiasedness or convergence theorems for this algorithm.

\paragraph{Polylogarithmic-horizon regime.}
The polylogarithmic-in-\(1/(1-\gamma)\) true-model query complexity claim of \cref{thm:polylog} is established under the surrogate-accuracy condition \(\Einf\le C(1-\gamma)\log(1/(1-\gamma))\) for a constant \(C\ge0\) independent of \(\gamma\). For arbitrary Markov surrogates, the uniform finite-step schedule stays within a \(\log(1/(1-\gamma))\) factor of \VI{}'s standard true-model query bound in the worst case. This comparison is between true-model query bounds. It does not bound every practical run's query count or running time, and the finite-range horizon experiment does not establish an empirical polylogarithmic law.

\paragraph{Reproducibility scope.}
\Cref{app:exp-details} specifies the finite-MDP environments, perturbation families, metrics, and target-construction conventions used to generate \cref{fig:main-results} and the additional appendix panels. The public repository linked in \cref{app:final-compute} includes reproduction materials and a figure-provenance register. The register distinguishes the accepted fresh executions underlying the displayed results from retained historical outputs and records the extent of execution verification.

\paragraph{Related work.}
See \cref{sec:relatedwork} for the operator-splitting, \VI{}-acceleration, and model-based-RL comparisons.


\section{Extended related work}
\suppressfloats[t]
\label[appsec]{app:related-work-extended}

The appendix gives the full related-work comparison behind \cref{sec:relatedwork}: operator-splitting and model-correction planners, model-based RL with surrogate bias, value-iteration acceleration, optimization-as-ODE methods, and the numerical-analysis sources used in the exact-operator proofs. \cref{app:rate-comparison} compares contraction bounds, asymptotic rates, and query complexity for representative methods. \cref{app:rw-osvi-comparison,app:rw-mbrl,app:rw-vi-acceleration,app:rw-optimization-as-ode} extend each comparison with the technical background and the precise difference from \IEVI{}. \cref{app:rw-numerical-analysis} states the resolvent, defect-correction, and contraction ingredients used in the body construction and lists the scope boundaries.

\subsection{Convergence-rate comparison}
\label{app:rate-comparison}

\Cref{tab:related-work-rate-comparison} compares the rate statements for the methods discussed in \cref{sec:relatedwork}. A supremum-norm contraction bound and an asymptotic spectral factor are different guarantees; the table identifies which is available. Query counts omit the common \(\log(1/\eps)\) factor except in the adaptive row. The \IEVI{} entries count all true-model queries in the inner correction rounds. The OS-VI row is the exact Policy-Evaluation specialization of \citet[Thm.~1]{RakhshaWangGhavamzadehFarahmand2022}. The MoCoVI row uses the exact-query Policy-Evaluation bound in \citet[Prop.~1 and \S~4]{RakhshaKemertasGhavamzadehFarahmand2024}, retaining its KL-based error measure rather than replacing it by \(\RE\).

\begin{table}[t]
\centering
\caption{Rate bounds and asymptotic factors for representative methods. Query counts omit a common \(\log(1/\eps)\) factor except for \AIEVI{}, whose \(K_\eps\) is defined in \cref{thm:a-ievi}. Spectral factors describe asymptotic decay, not uniform one-step supremum-norm contraction or a finite-time query bound. The last column identifies possible model-substitution bias, under the conditions stated. Costs of constructing a deflation basis and MoCoVI's initial measurement queries are not included in the iteration comparison.}
\label{tab:related-work-rate-comparison}
\begingroup
\setlength{\tabcolsep}{2pt}
\begin{tabularx}{\linewidth}{@{}
  >{\hsize=.75\hsize}Y
  >{\hsize=.75\hsize}Y
  >{\hsize=1.55\hsize}Y
  >{\hsize=.95\hsize}Y
  c@{}}
\toprule
Method & Rate factor & Query count / rate scaling & Conditions & \shortstack{Biased\\ target} \\
\midrule
\VI{} & \(\gamma\) & \(O(1/\dgap)\) & exact model & no \\
VI in a fixed surrogate & \(\gamma\) & converges to surrogate value & fixed Markov surrogate & possible \\
OS-VI (PE) & \(\RE\) & \(O(1/(1-\RE))\) & \(\RE<1\) & no \\
MoCoVI (exact PE) & \(q_{\mathrm{MC}}\) & \(O(1/(1-q_{\mathrm{MC}}))\) & \(q_{\mathrm{MC}}<1\); see text & no \\
DDVI (PE) & \(\gamma|\lambda_{s+1}|\) & asymptotic spectral factor & exact rank-\(s\) deflation & no \\
Anderson VI & no general bound & empirical acceleration & mixing coefficients & no \\
PID-VI & no general bound & special-case spectral results & stable gains & no \\
A-VC / M-VC & \(1-q\); \(\frac{1-q}{1+q}\) & \(1-\Theta(\sqrt{\dgap})\) asymptotic factors & reversible PE; prescribed gains & no \\
\IEVI{} at \(m=1,\,h\to\infty\) & \(\RE\) & \(O(1/(1-\RE))\) & \(\RE<1\) & no \\
\IEVI{} unified & \(1-1/(4\REbar)\) & \(O((1+\RE)\log(1/\dgap))\) & every Markov surrogate & no \\
\IEVI{} polylog regime & \(1-1/(4\REbar)\) & \(O(\log^2(1/\dgap))\) & \(\Einf\le C\dgap\log(1/\dgap)\) & no \\
\AIEVI{} & \(1-1/(4\Lambda_{i^\star})\) & \(O((\REbar K_\eps+\log(2\REbar))\log(8/\dgap))\) & every Markov surrogate; \(\REbar\) unknown & no \\
\bottomrule
\end{tabularx}
\endgroup
\end{table}

For MoCoVI, let
\[
\eta_{\mathrm{KL}}
:=\frac{\gamma\sqrt{2}}{\dgap}
\sup_{x,a}\sqrt{D_{\mathrm{KL}}\!\left(\PKernel(\cdot\mid x,a)\,\|\,\PKernelhat(\cdot\mid x,a)\right)},
\qquad q_{\mathrm{MC}}:=\eta_{\mathrm{KL}}\alpha_d.
\]
Here \(\alpha_d\le1\) uniformly bounds the ratio of the best supremum-norm approximation error of \(V^\pi\) in the span of the current \(d\) measurement functions to \(\norm{V^\pi-V_{k-1}}_\infty\), before convergence. The ratio is at most one because the measurement set includes \(V_{k-1}\). The bound assumes exact queries and a well-defined finite-KL correction. Pinsker's inequality gives \(\RE\le\eta_{\mathrm{KL}}\); it does not give the reverse upper bound needed to substitute \(\RE\) into MoCoVI's guarantee. There is no universal constant-factor equivalence between these error measures.

\citet[Thm.~2]{RakhshaKemertasGhavamzadehFarahmand2024} additionally analyze noisy queries, obtaining the factor \(3\eta_{\mathrm{KL}}\alpha_d^{\mathrm{bd}}\) and an additive query-error term. Here \(\alpha_d^{\mathrm{bd}}\) uses approximation coefficients bounded by their prescribed \(w_{\max}\), rather than the unrestricted span above, and the target is \(V^\pi\) for Policy Evaluation or \(V^\star\) for Control. Their Control result bounds the loss of the returned policy, rather than the Policy-Evaluation value error, and its displayed denominator requires \(3\eta_{\mathrm{KL}}<1\). These distinctions prevent treating that theorem as the same \(\RE\)-based contraction statement for both tasks.

The DDVI factor uses eigenvalues ordered by magnitude and the unit relaxation setting~\citep[Theorem~3.1 and Corollary~3.2]{LeeRakhshaRyuFarahmand2025}. For A-VC / M-VC, \(q:=\sqrt{\dgap/(1+\gamma)}\); the factors are the asymptotic rates for irreducible reversible Policy Evaluation with the prescribed parameters~\citep[Theorems~5.1 and~5.5]{GoyalGrandClement2020}. They do not supply a uniform one-step maximum-norm bound. Anderson VI and general PID-VI have no such general bound in the cited papers; PID-VI does include a spectral acceleration result for its PD specialization on reversible chains. The detailed assumptions and results are discussed below. The \IEVI{} rows follow \cref{prop:osvi-limit,thm:ievi-pe,thm:polylog}; the \AIEVI{} row follows \cref{thm:a-ievi}.

\subsection{Operator splitting and model correction}
\label{app:rw-osvi-comparison}

OS-VI~\citep{RakhshaWangGhavamzadehFarahmand2022} is the closest related method to \IEVI{}. Its Policy-Evaluation update solves \(\hat L^\pi U=r^\pi+\gamma(\PKernelpi-\PKernelpihat)V_k\), giving \(\norm{V_{k+1}-V^\pi}_\infty\le\RE\norm{V_k-V^\pi}_\infty\). \Cref{prop:osvi-limit} identifies this update as one \IEVI{} correction round in the limit \(h\to\infty\). OS-VI solves a surrogate MDP with a corrected reward at each outer iteration; it is not a single explicit Bellman sweep.

MoCoVI~\citep{RakhshaKemertasGhavamzadehFarahmand2024} instead corrects the transition model by minimizing KL divergence from \(\PKernelhat\) subject to matching true-model expectations of measurement functions, then solves the corrected-model planning problem. The measurement functions are updated from past value iterates. Their span is used in the error analysis, not to restrict the representation of the computed value function. The exact-query Policy-Evaluation rate depends on \(q_{\mathrm{MC}}\), while the noisy-query and Control guarantees have the distinctions described above.

When exact moment correction is well defined and the measurement set contains the target value, that value satisfies the corrected Bellman equation. This fixed-point property does not imply convergence from arbitrary initial iterates or a finite-KL guarantee for every Markov surrogate: a surrogate that assigns zero probability to possible true transitions can have infinite KL error, and its support can prevent exact moment matching. Conversely, failure of the rate condition does not mean MoCoVI diverges. Each corrected model is still a Markov model with the original bounded rewards, so its planned values remain bounded; the original paper explicitly distinguishes this property from OS-VI's possible divergence. \IEVI{} retains the surrogate transition kernel, corrects rewards, and chooses finite \(h\) and depth \(m\) to guarantee contraction for every Markov surrogate under \cref{thm:ievi-pe}. OS-VI and MoCoVI also have RL counterparts, OS-Dyna and MoCoDyna; the corresponding \IEVI{} construction is \IEDyna{} (\cref{app:ie-dyna}).

The matrix-splitting view of \VI{} acceleration goes back further. \citet{Bertsekas1995} derives an extrapolation \(x:=F(x+\tilde\gamma d)=F(x)+\tilde\gamma Qd\) along a fixed direction \(d\) for the linear iteration \(x:=F(x)=h+Qx\), with \(\tilde\gamma\) chosen by residual minimization. When \(d\) is an eigenvector for a dominant simple eigenvalue, the remaining spectrum determines the asymptotic rate through the second-largest eigenvalue modulus. That work also gives a multidimensional invariant-subspace extension. DDVI~\citep{LeeRakhshaRyuFarahmand2025} develops rank-\(s\) deflation for Bellman iteration, including the inverse factor \((I-\alpha\gamma E_s)^{-1}\) associated with its deflation matrix \(E_s\). These methods act on the exact transition operator's spectral structure; \IEVI{} instead uses a surrogate operator to approximate an implicit step.

\subsection{Model-based RL with surrogate bias}
\label{app:rw-mbrl}

Planning with a fixed surrogate can introduce value bias, but this is only the planning component of the full Dyna architecture, which also updates values from real experience and learns its model. MBPO~\citep{JannerFuZhangLevine2019} analyzes discrepancies between true and model-based policy returns. Its \(k\)-branched construction follows a data-collecting policy \(\pi_D\) under true dynamics before branching, then a new policy \(\pi\) under learned dynamics for \(k\) steps; branch times have weights proportional to \(\gamma^t\). The quantity \(\eta^{\mathrm{branch}}[\pi]\) below is the corresponding branched return, not the return of a stationary policy run solely in the learned model.

\begin{theorem}[{\citealt{JannerFuZhangLevine2019}, Thm.~4.2, shared-reward specialization}]
\label{thm:mbpo-recall}
Let \(0<\gamma<1\), use a common initial distribution and reward function with \(|r|\le r_{\max}\), and let \(d_t^{\pi_D}\) be the true state distribution at time \(t\) under \(\pi_D\). A sufficient specialization of the original error assumptions is
\[
\sup_t\mathbb E_{x\sim d_t^{\pi_D}}\!\left[\sup_a D_{\mathrm{TV}}\!\left(\PKernel(\cdot\mid x,a),\PKernelhat(\cdot\mid x,a)\right)\right]\le\eps_m,
\qquad
\sup_x D_{\mathrm{TV}}\!\left(\pi_D(\cdot\mid x),\pi(\cdot\mid x)\right)\le\eps_\pi.
\]
The supremum over actions makes this model-error assumption sufficient for the source's expected-error condition. Then
\[
\eta[\pi]
\ge
\eta^{\mathrm{branch}}[\pi]
-2r_{\max}\Bigl[\frac{\gamma^{k+1}\eps_\pi}{\dgap^2}+\frac{\gamma^{k}+2}{\dgap}\eps_\pi+\frac{k}{\dgap}(\eps_m+2\eps_\pi)\Bigr].
\]
\end{theorem}

Despite its decreasing and increasing terms, the penalty in this bound is minimized at \(k=0\), as the authors explain immediately after their Theorem~4.2. Their Theorem~4.3 motivates useful positive rollout lengths by instead controlling model error under the updated policy's state distribution. MBPO therefore controls model-induced return discrepancy through limited model rollouts; it does not establish the fixed point of a single frozen Bellman iteration. \IEVI{}'s exact-operator analysis addresses a different quantity: contraction toward the true Bellman solution, with \(\PKernelhat\) used inside the implicit-step solver. The return-gap bound and the per-step modulus \(1-1/(4\REbar)\) measure different quantities. \Cref{app:ie-dyna} adapts the separation between the target equation and surrogate planning to RL updates, without asserting a stochastic convergence theorem.

\subsection{Value-iteration acceleration without a surrogate}
\label{app:rw-vi-acceleration}

Other methods accelerate \VI{} without using an approximate model. Anderson VI~\citep{GeistScherrer2018} computes a coefficient vector \(\alpha^{k+1}\in\RR^{m+1}\) by minimizing \(\norm{\sum_i\alpha_i(Tv_{k-m+i}-v_{k-m+i})}\) (typically in \(\ell_2\); the paper allows other norms) under \(\sum\alpha_i=1\) and forms \(v_{k+1}=\sum_i\alpha_i^{k+1}Tv_{k-m+i}\). This mixes the Bellman images of the current estimate and \(m\) preceding estimates. For affine Policy Evaluation it is also one Bellman step after affine extrapolation; that equivalence does not generally hold for the nonlinear Control operator.

DDVI~\citep{LeeRakhshaRyuFarahmand2025} constructs a rank-\(s\) deflation matrix from eigenvectors or Schur vectors of \(\PKernelpi\) and uses a matrix-splitting update. With exact deflation and relaxation parameter \(\alpha=1\), its Policy-Evaluation error is \(O((\gamma|\lambda_{s+1}|+\zeta)^k)\) for every \(\zeta>0\), with constants depending on the instance and \(\zeta\)~\citep[Corollary~3.2]{LeeRakhshaRyuFarahmand2025}; eigenvalues are ordered by decreasing modulus. This is the source's special \(\tilde O\) convention, not a one-step supremum-norm contraction. The rank-\(1\) Control extension has the analogous asymptotic factor \(\gamma|\lambda_2|\), with the same arbitrarily small slack, when the optimal policy is unique; here \(\lambda_2\) belongs to \(\PKernel^{\pi^\star}\)~\citep[Thm.~4.1]{LeeRakhshaRyuFarahmand2025}.

First-order accelerated \VI{}~\citep{GoyalGrandClement2020} uses \(v-T(v)\) in Nesterov and Polyak momentum updates. For exact-model Policy Evaluation with an irreducible reversible Markov chain and the prescribed gains, A-VC and M-VC have asymptotic spectral factors \(1-q\) and \((1-q)/(1+q)\), respectively, where \(q=\sqrt{\dgap/(1+\gamma)}\)~\citep[Theorems~5.1 and~5.5]{GoyalGrandClement2020}. These factors have inverse-square-root horizon scaling, but the stated asymptotic bounds allow arbitrarily small slack in the exponential base and instance-dependent transients. The S-AVI variant falls back to a \VI{} step when an accelerated candidate fails its residual-decay check~\citep[Algorithm~1 and Theorem~7.1]{GoyalGrandClement2020}. Its guarantee is \(O((\gamma')^k)\) for a chosen \(\gamma'\in[\gamma,1)\), retaining the \VI{} rate when \(\gamma'=\gamma\).

PID-VI~\citep{FarahmandGhavamzadeh2021} casts the VI iterate sequence as a dynamical system and adds proportional and integral feedback on the Bellman residual together with a derivative term on the iterate sequence: the PD update is \(V_{k+1}=T^\pi V_k+\kappa_d(V_k-V_{k-1})\)~\citep[Eq.~10]{FarahmandGhavamzadeh2021}, the PI update introduces an integral state \(z_{k+1}=\beta z_k+\alpha\BR(V_k)\) and feeds back \(K_I[\beta z_k+\alpha\BR(V_k)]\), and the PID update combines the two. The PD update preserves \(T^\pi\)'s fixed point directly~\citep[\S~3]{FarahmandGhavamzadeh2021}; for PI and PID the augmented \((z,V)\)-dynamics has \((0, V^\pi)\) as its fixed point, so the value component converges to \(V^\pi\) when the augmented dynamics is stable~\citep[\S~3]{FarahmandGhavamzadeh2021}. The paper gives a closed-form rate for the PD variant on reversible Markov chains~\citep[Proposition~6, Appendix~E]{FarahmandGhavamzadeh2021}, and empirical results with tuned gains on more general instances. PID feedback differs from extrapolation, spectral deflation, and Nesterov-style first-order acceleration; the PD update has the form of Polyak momentum on the value-function trajectory, an analogy that \citet{GoyalGrandClement2020} use to motivate Momentum Value Iteration and which \citet[\S~7]{FarahmandGhavamzadeh2021} note coincides with the PD update.

\citet{LeeRyu2023} introduce Anchored \VI{} (Anc-VI), \(V_{k+1}=\beta_{k+1} V_0+(1-\beta_{k+1})TV_k\) with \(\beta_j=1/\sum_{i=0}^j\gamma^{-2i}\)~\citep[\S~2]{LeeRyu2023}, which proves an \(O(1/k)\) rate on the Bellman residual \(\norm{TV_k-V_k}_\infty\) for both the consistency operator \(T^\pi\) and the optimality operator \(T^\star\)~\citep[Theorems~1 and~2]{LeeRyu2023}; the rate does not degrade as \(\gamma\to 1\). For \(\gamma<1\) bounded, the corresponding distance-to-solution rate is \(O(\gamma^k)\) with a constant strictly worse than plain \VI{}~\citep[\S~2.2]{LeeRyu2023}. The approximate-evaluation variant Apx-Anc-VI replaces \(TV_k\) by \(TV_k+\eps_k\) and bounds the Bellman residual by the noise-free \(O(1/k)\) term plus a \(\max_i\norm{\eps_i}_\infty/\dgap\) piece~\citep[Theorem~6]{LeeRyu2023}; this additive-error model also accommodates repeated use of an approximate Bellman operator by taking \(\eps_i=(\hat T-T)V_i\). The theorem bounds the effect of those errors but does not supply a surrogate-specific bias correction.

These methods modify Bellman iteration through extrapolation, deflation, Nesterov or Polyak momentum~\citep{GoyalGrandClement2020}, PID feedback~\citep{FarahmandGhavamzadeh2021}, or Halpern anchoring~\citep{LeeRyu2023}, without requiring an approximate transition model. \citet{GoyalGrandClement2020} give a lower bound for the class \(v_0=0\), \(v_{k+1}\in\operatorname{span}\{v_0,\ldots,v_k,Tv_0,\ldots,Tv_k\}\): an \(n\)-state instance has \(\norm{v_k-v^\star}_\infty\ge\gamma^k/(1+\gamma)\) for \(1\le k<n\)~\citep[Theorem~6.3]{GoyalGrandClement2020}. The hard instance has one action, so the bound also applies to general Policy Evaluation within this class; the reversible-chain acceleration results rely on additional structure. \IEVI{} uses surrogate solves and additional model information that need not satisfy the span condition. Its acceleration guarantees therefore do not contradict this bound. Combining these approaches with \IEVI{}, for example Anderson on the outer loop, is a deferred extension.

\subsection{Optimization as ODE discretization}
\label{app:rw-optimization-as-ode}

The variational view of \citet{WibisonoWilsonJordan2016}, which generalizes the ODE for Nesterov's accelerated gradient method of \citet{SuBoydCandes2016}, treats accelerated optimization methods as discretizations of the Euler--Lagrange equation of a Bregman Lagrangian functional on a convex set in \(\RR^d\): a continuous-time curve \(X_t\) whose Euler--Lagrange equation has matching convergence rate \(O(e^{-\beta_t})\) under an ideal-scaling condition. Their introduction states that \emph{naive Euler discretization} of this curve does not retain the continuous-time rate and that the auxiliary-sequence Nesterov technique is one replacement. \IEVI{} uses the corresponding construction for a different ODE: the Bellman residual flow \(\dot V=\BR(V)=T^\pi V-V\) on \(\BX\), whose explicit-Euler discretization at step \(h=1\) is \VI{}. The Bellman residual flow has an analogous stability issue: the two-state example in \cref{sec:two-state-stiffness} has stiffness ratio \((1+\gamma)/\dgap\); \IEVI{} adopts \emph{implicit} Euler instead of auxiliary-sequence Nesterov, with iterative defect correction approximating the implicit step through tractable planning in \(\PKernelhat\). \citet{WibisonoWilsonJordan2016} study convex \(f:\RR^d\to\RR\) with a single fixed point at the optimum; \IEVI{} studies the linear (or accretive nonlinear) Bellman generator on a Banach space of value functions. The integrator-design comparison transfers; the flow and its associated discrete updates do not.

\subsection{Numerical-analysis grounding}
\label{app:rw-numerical-analysis}

The implicit-Euler step \((I+hL^\pi)^{-1}\) used by \IEVI{} is the resolvent of the Bellman generator, and the iterative defect correction that approximates it through successive surrogate planning problems is the numerical-analysis technique formalized by \citet{Stetter1978}. Stetter's \emph{defect correction principle} starts from an operator equation \(Fx=y\) and an approximate inverse \(\tilde G\) of \(F\); the iteration \(x_{i+1}=x_i-\tilde G F x_i+\tilde G y\) (Stetter's version A) converges to the true solution \(x^\star\) when \(I-\tilde GF\) is a contraction. \IEVI{}'s inner loop is the Stetter-A iteration with \(F=K(h)=I+hL^\pi\), \(y=V_k+hr^\pi\) (the implicit-Euler right-hand side at outer iterate \(V_k\)), and \(\tilde G=\hat K(h)^{-1}\); the contraction operator is \(Y^\pi=-h\hat K(h)^{-1}D^\pi\) with \(D^\pi=L^\pi-\hat L^\pi=\gamma(\PKernelpihat-\PKernelpi)\) (\cref{lem:resolvent-defect}). The fixed-point identity in \cref{prop:ievi-fixed-point} is the Stetter-A fixed-point statement. The \cref{lem:ievi-contraction} resolvent--defect decomposition is the truncation analysis of the Stetter-A iteration after \(m\) inner rounds.

The implicit-step contraction in supremum norm for every \(h>0\) follows from the Markov resolvent bound in \cref{prop:resolvent-semigroup}. It is consistent with backward Euler's A-stability, but scalar A-stability and a positive-real-part spectrum alone do not establish contraction in this particular norm. The representation \(K(h)^{-1}=h^{-1}\int_0^\infty e^{-t/h}e^{-tL^\pi}\,dt\) is the Laplace-transform formula for the resolvent; \(e^{-tL^\pi}=\lim_{n\to\infty}(I+(t/n)L^\pi)^{-n}\) is the corresponding linear exponential formula. Fixed-\(h\) resolvent iteration for \(L^\pi V=r^\pi\) has the algebraic form of the proximal-point method of \citet{Rockafellar1976}. His convergence theory assumes maximal monotonicity in a Hilbert space, whereas the present guarantees follow from accretivity and resolvent contraction in the supremum-norm Banach space. For the nonlinear Control generator \(I-T^\star\), \cref{lem:optimality-accretive} supplies the relevant accretivity argument; the semigroup reference is \citet{CrandallLiggett1971}. \Cref{app:notation,app:deterministic-proofs} give the precise lemmas, and \cref{app:disclosures} discusses the higher-order scope boundary.

\subsection{Deferred extensions and scope boundaries}

The exact-operator proofs in this paper specialize to bounded value functions on a measurable state space under supremum norm. Three extensions are deferred to follow-up work, with the closest references already in \cref{sec:relatedwork} and \cref{app:disclosures}.

\paragraph{Weighted \(L^p\) extension.} Weighted-\(L^p\) error analyses in approximate dynamic programming use concentrability coefficients, as developed by \citet{Munos07} and \citet{Munos08JMLR} and extended by~\citet{ScherrerGhavamzadehGabillonetal2015}. These results motivate a weighted-norm extension of the \IEVI{} resolvent--defect analysis, which is left to follow-up work.

\paragraph{Higher-order discretizations.} The body construction uses backward Euler because the proof needs maximum-norm contraction at every \(h>0\) and positivity of the surrogate resolvent. Diagonally implicit Runge--Kutta, Rosenbrock, Padé-table, and spectral-deferred-correction schemes require separate conditions on the stage matrices and the sign structure of the resulting subproblems before one or both facts are preserved; whether they retain the interpretation in terms of surrogate-MDP planning that \IEVI{} relies on is open. \cref{app:disclosures} states this scope boundary.

\paragraph{\IEDyna{} convergence.} The \IEDyna{} algorithm (\cref{alg:ievi-dyna}) keeps \IEVI{}'s separation between the fixed-point equation and surrogate planning, but replaces the full defect by a single-sample defect-corrected reward target. An analogue of \cref{prop:ievi-fixed-point} for \IEDyna{} is left to follow-up; the empirical curves in \cref{fig:main-results}\,(b) characterize the algorithm's behavior on the displayed Cliffwalk setting.

\begingroup
\raggedbottom

\section{Experiments}
\label[appsec]{app:exp-details}

The experiments in \cref{fig:main-results} compare stable-hit ranges under surrogate error for practical one-round \AIEVI{} and OS-VI in Control, and compare \IEDyna{} with Q-Learning and OS-Dyna in RL.
\Cref{fig:main-results} tests these behaviors on \(6\times6\) stochastic Cliffwalk variants. Panel (a) plots stable-hit query indices for finite-MDP planning; panel (b) plots normalized all-state policy-value $L_1$ error under an $80$k nominal-sample replay-tape budget and $60$ held-out evaluation seeds per algorithm. These comparisons leave surrogate-only planning uncharged; the additional studies in \cref{app:final-experiments} also report surrogate work and solver time; \cref{app:disclosures} gives the cost-model details.

\Cref{fig:main-results}\,(a) reports the earliest recorded query at which the normalized value error of the output policy is below \(10^{-3}\) and remains so at every subsequent recorded output. At \(\gamma=0.99\), exact-model \VI{} reaches the threshold at \(49\) queries. OS-VI has no stable hit for \(\lambda\ge0.70\), while \(\AIEVI{}\) reaches a stable hit at every displayed \(\lambda\), using at most \(320\) recorded queries. \Cref{fig:threshold-criterion-sensitivity,fig:aievi-schedule-sensitivity} examine the practical one-round residual-stall schedule in \cref{app:adaptive-heuristic}, using \(h_{\mathrm{init}}=10^6\), \(h_{\min}=1\), and reference setting \((\beta,S)=(0.1,3)\). \Cref{fig:threshold-criterion-sensitivity} varies the threshold and hit criterion; \cref{fig:aievi-schedule-sensitivity} varies \(\beta\) and \(S\). The adaptive complexity theorems concern exact surrogate planning, and no termination bound is proved here for the practical stall schedule. \Cref{fig:main-results}\,(b) uses the fixed-step RL variant and held-out evaluation protocol specified below and in \cref{app:ie-dyna-run-variant}.

The rest of this appendix specifies the environments, perturbation families, target definitions, reporting metrics, sensitivity checks, and additional finite-MDP configurations behind these plots.

\subsection{Planning implementations}
\label{app:exp-planning-implementations}

\Cref{fig:main-results}\,(a) uses the practical one-round residual-stall schedule with \(h_{\mathrm{init}}=10^6\), \(h_{\min}=1\), \(\beta=0.1\), and \(S=3\), under a budget of \(1000\) recorded outer attempts. The appendix Policy-Evaluation comparisons use the same schedule, with budgets stated in their captions, and 64-bit floating-point direct linear algebra:
\[
\bigl((1+h)I-h\gamma\widehat P^\pi\bigr)w=\BR^\pi(V),
\qquad V_{\mathrm{new}}=V+hw.
\]
There is no iterative stopping tolerance or iteration cap for this linear system. The batched implementation uses a direct linear solver; the scalar implementation additionally falls back to least squares if the direct solver raises a linear-algebra exception. The accepted high-discount Cliffwalk Policy-Evaluation rerun uses the retained batched path.

The retained practical Control implementation used in \cref{fig:main-results}\,(a) and the sensitivity studies in \cref{fig:threshold-criterion-sensitivity,fig:aievi-schedule-sensitivity} uses warm-started surrogate value iteration in 64-bit arithmetic. With its default settings, each inner computation starts from the current outer value estimate and stops at the first iterate whose surrogate Bellman update differs by less than \(10^{-10}\) in maximum norm, or after \(5000\) sweeps. This is an absolute successive-iterate tolerance, not a prescribed value-error tolerance. The inner solver supplies a policy greedy for its shifted surrogate problem, with first-index tie breaking. The historical practical Control path can record a rejected candidate's policy while retaining the preceding value estimate. On tolerance success the routine returns the tested iterate without applying that Bellman update; at the cap it returns the last updated iterate. Earlier matched checks reproduced all \(41\) archived stable-hit counts in the high-discount Cliffwalk Policy-Evaluation comparison and all \(114\) first- and stable-hit comparisons in the Control threshold-sensitivity study.

The practical plots retain their recorded query-index convention: initialization is excluded and each active outer attempt increments the index, including a rejected candidate. In the batched implementation, the candidate true-model products are formed before the guard is checked; extra arithmetic for inactive batch members is not charged to active trajectories. The scalar path can reject before forming those products and still increments its attempt counter. Thus these indices describe the recorded algorithmic budget, not instrumented physical operator totals. The common-solver study in \cref{app:final-control} instead counts actual operator applications, including initialization.

The displayed practical panels are regenerated from the accepted reruns identified in \cref{app:final-compute}. The preceding matched-count statements describe earlier verification against the archive; the accepted reruns include the local differences reported in the Maze and threshold-sensitivity panels. These disclosures identify the retained numerical implementation and the historical matched checks; they do not establish the exact historical solver build or unavailable historical target arrays. In particular, the schedule-sensitivity configurations are reconstructed from saved figure metadata, and the stated default inner tolerance and cap do not prove historical overrides. The separately configured incumbent-restoration experiment is reported in \cref{app:incumbent-restoration-experiment}.

The retained experiment package also includes a separate Cliffwalk verification of the restarted \AIEVI{} implementation, with \(\gamma=0.99\), residual target parameter \(\epsilon=10^{-3}\), and a reported query budget of \(1000\). The configuration uses one deterministic instance with seed \(0\) and a support-uniform corruption grid with \(19\) settings.

The frozen Control implementation starts from \(V_0=0\), doubles the error hypothesis \(\Lambda_i=2^i\) after an unsuccessful epoch, and restarts each epoch from \(V_0\). It uses
\[
\begin{alignedat}{2}
h_i&=[(1-\gamma)(2\Lambda_i-1)]^{-1},
&\qquad m&=\left\lceil\log_2\frac{8}{1-\gamma}\right\rceil=10,
\end{alignedat}
\]
and at most \(\lceil4\Lambda_iK_\epsilon\rceil\) outer updates per epoch, where
\[
K_\epsilon=\max\!\left\{1,\log(1/\epsilon)+2\log\frac{1+\gamma}{1-\gamma}\right\}.
\]
It checks the true Bellman residual after each completed outer update and stops when
\[
\norm{T^\star V-V}_\infty
\le\epsilon\frac{1-\gamma}{1+\gamma}\norm{T^\star V_0-V_0}_\infty,
\]
or when no further complete update fits within the reported query budget. Thus it checks residuals more frequently than the epoch-end checks in \cref{alg:a-ievi-control}.

Each correction round solves the shifted surrogate MDP by policy iteration in the frozen implementation. Policy evaluation uses a direct linear solve of \((I-\gamma_h\widehat P^\pi)U=\tilde r^\pi\). Policy improvement uses first-index tie breaking and stops when the policy is unchanged, subject to a cap of \(200\) iterations. Policies are warm-started between correction rounds and reset at an epoch restart. The routine's nominal \(10^{-8}\) tolerance argument is unused; it does not supply a certified value-error tolerance. The archived OS-VI configuration instead specifies five surrogate policy-iteration steps per update. The frozen solver follows that fixed-step rule without an early policy-stability stop.

A frozen-source CPU, 64-bit verification reproduced all \(57\) archived stable-hit counts across the \(19\) settings and all recorded query indices of that restarted Cliffwalk comparison. All \(9840\) adaptive correction-round planning computations reached policy stability within five iterations, without hitting the cap. Their largest observed shifted-Bellman residual was \(7.28\times10^{-12}\), giving a residual-based value-error bound of at most \(3.68\times10^{-10}\). These measured bounds are diagnostics, not the solver's stopping tolerances. The verification checks the remaining query budget before computing a complete outer update, avoiding discarded candidate work beyond the budget. The artifact preserves the frozen source, diagnostics, and both sets of traces. Full policy trajectories are not identical to the archive, and the exact historical solver build remains unidentified; the reproduced result is that archived stable-hit comparison.

The primary practical Policy-Evaluation and Control curves use the carry-forward implementation: step-size reductions retain the current accepted value rather than restoring the value with the best observed residual. The Maze Control panels in \cref{fig:maze-control-support-uniform,fig:maze-control-self-loop} retain the restarted implementation.

\subsection{Finite-MDP environments}

\begin{figure}[!t]
\centering
\includegraphics[width=\linewidth]{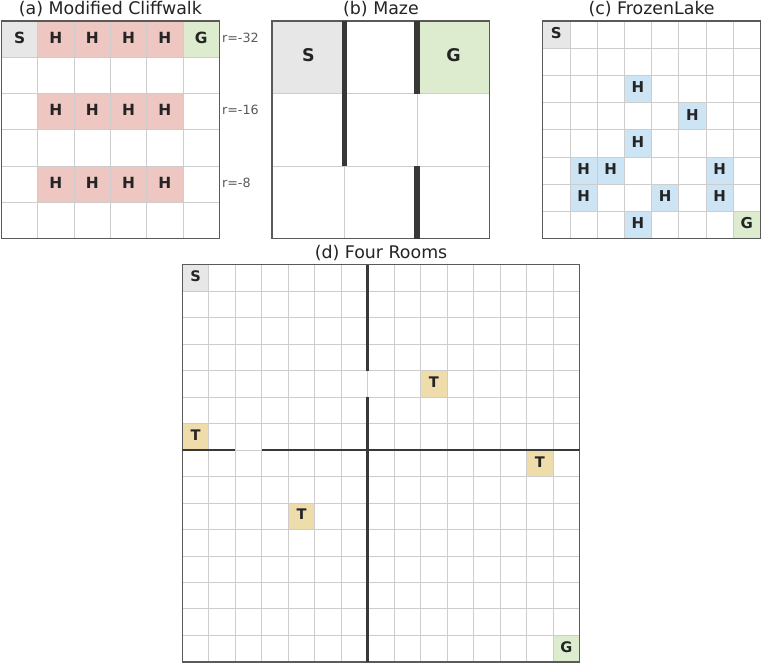}
\caption{The finite-MDP schematics identify the start, goal, absorbing hazard, hole, and trap states, and wall geometry used in the appendix experiments. Panel (a) is Modified Cliffwalk: \(S\) is the top-left start, \(G\) is the top-right goal with reward \(20\), and \(H\) cells are absorbing hazards with rewards \(-32\), \(-16\), and \(-8\) on rows \(0\), \(2\), and \(4\). Panel (b) is Maze; \(G\) marks the reward target, and black segments mark blocked adjacencies. Panel (c) is FrozenLake, with \(H\) marking absorbing holes. Panel (d) is Four Rooms; \(T\) cells are absorbing traps. Cliffwalk, Maze, and Four Rooms use intended-action probability \(0.9\) with the remaining probability split over the other cardinal actions; FrozenLake uses intended probability \(2/3\) with perpendicular slips \(1/6\) each.}
\label{fig:environment-schematics}
\end{figure}

\paragraph{Modified Cliffwalk.}
The Cliffwalk planning panels use a \(6\times6\) modified Cliffwalk MDP with four cardinal actions and intended-action probability \(0.9\). The start state is the top-left cell and the goal is the top-right cell. With probability \(0.1\), one of the other three directions is selected uniformly. Boundary collisions leave the agent in place. The goal state gives reward \(20\). The middle four cells of rows \(0\), \(2\), and \(4\) are absorbing hazard cells with rewards \(-32\), \(-16\), and \(-8\) on those rows; all remaining nonterminal states have reward \(-1\). This is the finite-MDP Cliffwalk geometry used for \cref{fig:main-results}.

\paragraph{Maze.}
Additional appendix configurations use a \(3\times3\) maze with top-left start, top-right goal, and the same four-action intended-action dynamics. Attempted moves across blocked adjacencies leave the state unchanged. The blocked adjacencies are
\[
\{\{0,1\},\{3,4\},\{1,2\},\{7,8\}\},
\]
using row-major state numbering. Reward \(1\) is assigned to actions whose intended target is the goal state. This environment is an additional finite-MDP stress test and does not define a separate theoretical setting.

\paragraph{FrozenLake.}
The appendix FrozenLake Control panel uses an \(8\times8\) grid with four cardinal actions, absorbing hole states, and an absorbing goal in the lower-right cell. The intended action has probability \(2/3\), and the two perpendicular slips have probability \(1/6\) each. Boundary collisions leave the state unchanged. The default hole cells are
\[
(2,3),(3,5),(4,3),(5,1),(5,2),(5,6),(6,1),(6,4),(6,6),(7,3),
\]
with zero-indexed row-column coordinates. The goal state gives reward \(1\) and all other states give reward \(0\).

\paragraph{Four Rooms.}
The appendix Four Rooms panels use a \(15\times15\) grid with four cardinal actions and two internal walls crossing at the grid midpoint. Each wall has one doorway. The random instance is fixed with seed \(0\), giving a vertical doorway at row \(4\), a horizontal doorway at column \(2\), and absorbing traps at \((4,9)\), \((6,0)\), \((7,13)\), and \((9,4)\), using zero-indexed row-column coordinates. The goal is the lower-right cell. The intended action succeeds with probability \(0.9\); the remaining probability is split uniformly across the other three actions. Boundary and wall collisions leave the agent in place. The goal reward is \(1\), trap reward is \(-1\), and other rewards are \(0\).

\subsection{Surrogate error families}

The main perturbation family is the support-uniform, or smoothed, surrogate:
\[
\PKernelhat(\cdot\mid x,a;\PKernel,\lambda)
=
(1-\lambda)\PKernel(\cdot\mid x,a)
+\lambda\,\cU\{y:\PKernel(y\mid x,a)>0\}.
\]
The notation \(\cU(A)\) denotes the uniform distribution over the finite set \(A\). The endpoint \(\lambda=0\) gives the true model, while \(\lambda=1\) replaces each transition row by the uniform distribution over its true support. The scalar \(\lambda\) is an experiment parameter for setting the surrogate error; it is not an input of the \IEDyna{} update in \cref{alg:ievi-dyna}.

The self-loop surrogate used in the appendix comparisons is:
\[
\PKernelhat(\cdot\mid x,a;\PKernel,\lambda)
=
(1-\lambda)\PKernel(\cdot\mid x,a)
+\lambda\,\mathbf{1}\{\cdot=x\}.
\]
For table-style finite-MDP summaries, the coarse perturbation grids are
\[
\begin{alignedat}{2}
\lambda&\in\{0,0.1,0.5,0.8,1\}
&\qquad&\text{for Cliffwalk},\\
\lambda&\in\{0,0.1,0.5,0.7,1\}
&&\text{for Maze}.
\end{alignedat}
\]
Curve figures use the denser \(\lambda\)-grids stated in their captions. \Cref{fig:main-results} displays stable-hit curves over the planning \(\lambda\)-grid and RL curves at support-uniform corruption $\lambda=0.8$. The body RL panel compares Q-Learning, OS-Dyna, and \(\IEDyna{}\).

\subsection{Targets and metrics}
The following definitions apply to \cref{fig:main-results} and the associated
sensitivity and environment comparisons. The additional studies use the
separate definitions in \cref{app:final-experiments}.

For Policy Evaluation, the target is \(V^{\pi^\star}\), where \(\pi^\star\) is the optimal policy of the true MDP and then held fixed for evaluation. The reported error is the normalized value error
\[
e_q^{\mathrm{PE}}
:=
\frac{\norm{V_q-V^{\pi^\star}}_1}{\norm{V^{\pi^\star}}_1}.
\]
For Control, the reported error is the normalized value error of the recorded output policy \(\pi_q\):
\[
e_q^{\mathrm{ctrl}}
:=
\frac{\norm{V^{\pi_q}-V^\star}_1}{\norm{V^\star}_1}.
\]
In \cref{fig:main-results}\,(a), VI records its true-model greedy policy, while OS-VI and \AIEVI{} record the policy returned by their surrogate-planning update, including a rejected candidate in the practical adaptive path. These policies are evaluated on the true MDP offline; that evaluation is excluded from the planning-query axis. A policy returned by surrogate planning need not be greedy for the true MDP at the recorded value iterate. The other studies retain the policy construction specified by their own protocols.
For the RL panel, $\pi_t$ is the recorded policy at nominal sample budget $t$, evaluated on the true MDP. The plotted error is
\[
e_t^{\mathrm{RL}}:=100\,
\frac{\norm{V^{\pi_t}-V^\star}_1}{\norm{V^\star}_1}.
\]
State-action pairs are sampled uniformly from the generative replay tape. At $\lambda=0.8$, each visited empirical transition row is mixed with the uniform distribution over its observed successor support, with weights $0.2$ and $0.8$, respectively; unvisited rows start uniformly over all states.

Each method is tuned separately on seeds $20$--$29$ by mean integrated error through $40000$ nominal samples, then evaluated on seeds $250$--$309$. The fixed grid contains $36$ constant, per-visit and global-index learning-rate schedules; OS-Dyna batches are $10,30,100$, while \IEDyna{} uses batches $10,30$, $J\in\{1,3\}$ and
\[
h\in\{0.001,0.003,0.01,0.03,0.1,0.3,1,3,10,30\}.
\]

Curves retain every evaluation at $2000$-sample intervals through $80000$ nominal samples, using the last completed update within each budget. Bands are $95\%$ pointwise percentile intervals from $20000$ resamples of the $60$ whole seed trajectories, using the same resampled seed indices for every method. Statistics are computed before the logarithmic display transform.

The reference optimal value and each recorded policy value are computed by tabular policy iteration and linear-system evaluation.

For the planning and sensitivity comparisons, targets are computed by solving the true tabular MDP to residual tolerance \(10^{-10}\), with value-error budget \(10^{-8}\), tight enough that target error is negligible relative to the plotting threshold. These tolerances concern reference-target construction, not the inner surrogate solves.

\subsection{Query axes and hit times}

The planning comparisons report query indices for work against the true model, with study-specific counting conventions given in \cref{app:exp-planning-implementations,app:final-control}. A true-model application means \(V\mapsto \PKernelpi V\) for Policy Evaluation and \(V\mapsto\{\PKernel^aV\}_{a\in\cA}\) for Control. The practical plots record outer attempts under the convention above; these indices need not equal physical application counts. Surrogate-only planning is not charged, as discussed in \cref{app:disclosures}. RL plots use environment samples.

Finite-MDP planning panels report two convergence summaries from the same trajectory. For a displayed error trajectory \(e_q\), either \(e_q^{\mathrm{PE}}\) or \(e_q^{\mathrm{ctrl}}\), the first-hit time
\[
q_{\mathrm{FH}}(\tau) := \min\{q\ge 1: e_q < \tau\}
\]
is the earliest query at which the iterate falls below the threshold \(\tau\). The stable-hit (or last-passage) time
\[
q_{\mathrm{SH}}(\tau) := \min\{q \ge 1 : e_{q'} < \tau \text{ for all } q' \ge q\}
\]
is the earliest query after which the error stays below \(\tau\) for the rest of the run. Both are read directly from the trajectory; no smoothing is applied. The two coincide when the error is non-increasing after the first crossing.

In these definitions, \(q\) and \(q'\) range over the recorded output indices of the trajectory. For the practical schedule in \cref{fig:main-results}\,(a), these are outer-attempt indices \(1,2,3,\ldots\), excluding initialization, as described in \cref{app:exp-planning-implementations}. The stable-hit condition is retrospective over recorded outputs until the run terminates; it is distinct from the online Bellman-residual stopping test.

Panel (a) of \cref{fig:main-results} reports \(q_{\mathrm{SH}}\) at \(\tau = 10^{-3}\); the stable-hit form is used because OS-VI's iterates oscillate in the high-\(\lambda\) regime, where \(q_{\mathrm{FH}}\) registers transient dips that the iterates leave on the next query. The threshold is normalized. For the Control instance in \cref{fig:main-results}\,(a), \(\norm{V^\star}_1\approx5.49\times10^4\), so \(\tau=10^{-3}\) corresponds to absolute L1 policy-value error of approximately \(55\), or \(1.5\) per state.

\subsection{FrozenLake control gamma comparison}
\label{app:exp-frozen-lake-control-gamma}

\par\noindent\begin{minipage}{\linewidth}
\centering
\includegraphics[width=.96\linewidth]{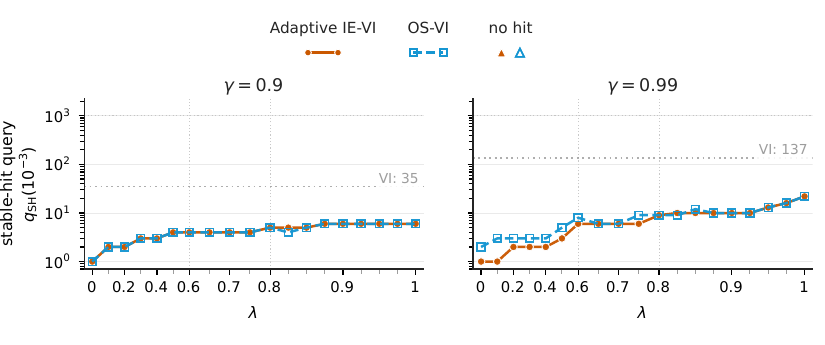}
\captionsetup{type=figure,hypcap=false}
\caption{FrozenLake control under the support-uniform model-error family. Panels report \(q_{\mathrm{SH}}(10^{-3})\) for \(\gamma=0.9\) and \(\gamma=0.99\) using the marker convention of \cref{fig:main-results}. Both \(\AIEVI{}\) and OS-VI reach the threshold for every displayed \(\lambda\); the exact-model \(\VI{}\) baselines are \(35\) and \(137\) queries.}
\label{fig:frozen-lake-control-gamma-comparison}
\end{minipage}\par

\Cref{fig:frozen-lake-control-gamma-comparison} reports a finite-MDP case where the high-\(\lambda\) OS-VI failure seen on Cliffwalk does not appear. Under support-uniform perturbations, FrozenLake does not generate the high-\(\lambda\) OS-VI loss of stable threshold crossing seen in the Cliffwalk Control panel: OS-VI and \(\AIEVI{}\) have finite stable-hit times for every displayed \(\lambda\), and their curves nearly overlap. The figure is kept in the appendix because it documents environment dependence without supporting the separation in \cref{fig:main-results}.

\subsection{Four Rooms control gamma comparison}
\label{app:exp-four-rooms-control-gamma}

\par\noindent\begin{minipage}{\linewidth}
\centering
\includegraphics[width=.96\linewidth]{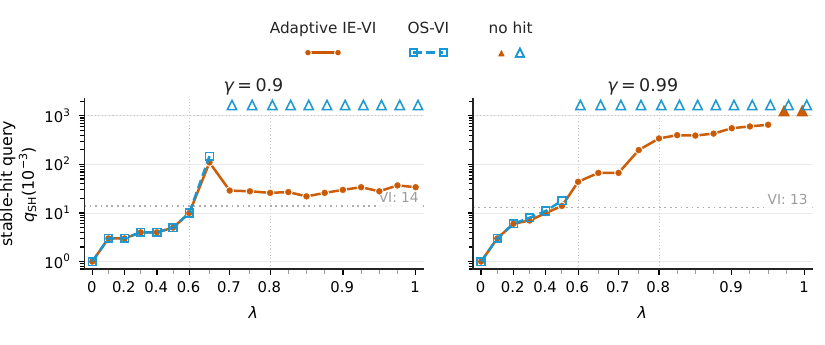}
\captionsetup{type=figure,hypcap=false}
\caption{Four Rooms control under the support-uniform model-error family. Panels report \(q_{\mathrm{SH}}(10^{-3})\) for \(\gamma=0.9\) and \(\gamma=0.99\). \(\AIEVI{}\) stays finite farther into the high-\(\lambda\) region than OS-VI: OS-VI fails from \(\lambda=0.7\) and \(\lambda=0.6\), while \(\AIEVI{}\) stays finite through all displayed \(\lambda\) at \(\gamma=0.9\) and through \(\lambda=0.95\) at \(\gamma=0.99\).}
\label{fig:four-rooms-control-gamma-comparison}
\end{minipage}\par

\Cref{fig:four-rooms-control-gamma-comparison} reports a Control setting other than Cliffwalk in which the high-\(\lambda\) OS-VI failure appears. At \(\gamma=0.9\), \(\AIEVI{}\) stays finite across the full displayed axis even though OS-VI loses stable threshold crossing from \(\lambda=0.7\) onward. At \(\gamma=0.99\), the separation starts earlier for OS-VI, while \(\AIEVI{}\) stays finite through \(\lambda=0.95\). The last two \(\lambda\) values in the \(\gamma=0.99\) panel also indicate that Four Rooms is a harder Control instance for \AIEVI{} than FrozenLake.

\subsection{Maze policy-evaluation gamma comparison}
\label{app:exp-maze-pe-gamma}

\par\noindent\begin{minipage}{\linewidth}
\centering
\includegraphics[width=.96\linewidth]{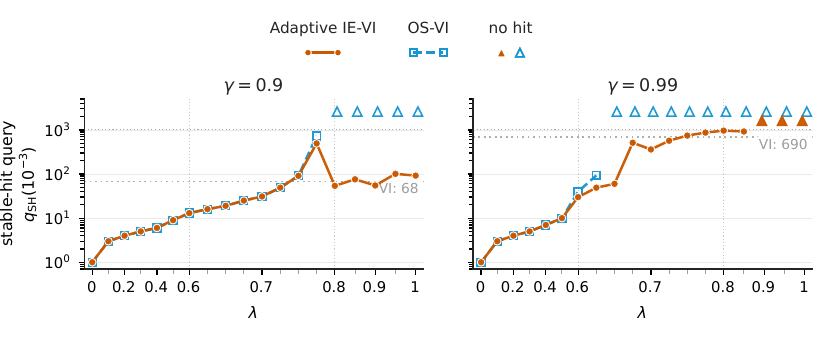}
\captionsetup{type=figure,hypcap=false}
\caption{Maze policy evaluation under support-uniform model error. Panels report \(q_{\mathrm{SH}}(10^{-3})\) on a shared \(\lambda\)-grid for \(\gamma=0.9\) and \(\gamma=0.99\). Raising the discount shifts the no-hit region left: OS-VI fails from \(\lambda=0.8\) at \(\gamma=0.9\) and from \(\lambda=0.65\) at \(\gamma=0.99\), while \(\AIEVI{}\) stays finite through all displayed \(\lambda\) at \(\gamma=0.9\) and through \(\lambda=0.85\) at \(\gamma=0.99\).}
\label{fig:maze-pe-gamma-comparison}
\end{minipage}\par

\Cref{fig:maze-pe-gamma-comparison} applies the stable-hit format to fixed-policy evaluation on Maze. The target policy is the true-MDP optimal policy \(\pi^\star\), held fixed after the true target \(V^{\pi^\star}\) is computed. The recorded query index follows the practical accounting convention in \cref{app:exp-planning-implementations}; planning computations using only the surrogate are uncharged under the same convention as the Control panels. The discount change has two visible effects: the exact-model \(\VI{}\) baseline increases from \(68\) to \(690\) queries, and the OS-VI no-hit region moves from the high-\(\lambda\) tail to the middle of the displayed axis. \(\AIEVI{}\) remains finite across the full axis at \(\gamma=0.9\) and remains finite through \(\lambda=0.85\) at \(\gamma=0.99\).

\subsection{Four Rooms policy-evaluation gamma comparison}
\label{app:exp-four-rooms-pe-gamma}

\par\noindent\begin{minipage}{\linewidth}
\centering
\includegraphics[width=.96\linewidth]{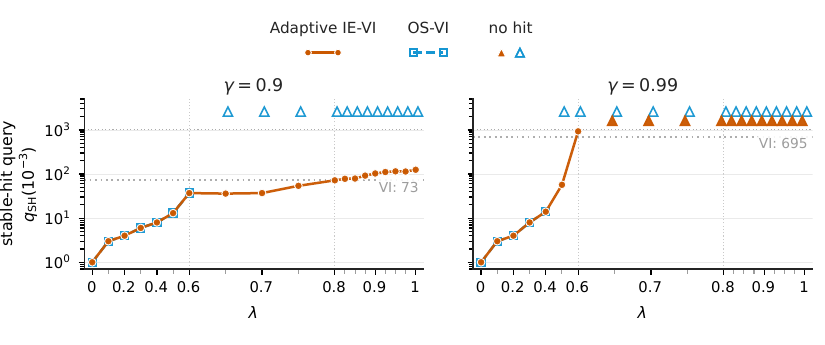}
\captionsetup{type=figure,hypcap=false}
\caption{Four Rooms policy evaluation under support-uniform model error. Panels report \(q_{\mathrm{SH}}(10^{-3})\) for the same environment as \cref{fig:four-rooms-control-gamma-comparison}. At \(\gamma=0.9\), \(\AIEVI{}\) reaches the threshold across the displayed axis while OS-VI fails from \(\lambda=0.65\). At \(\gamma=0.99\), \(\AIEVI{}\) stays finite through \(\lambda=0.6\), while OS-VI fails from \(\lambda=0.5\).}
\label{fig:four-rooms-pe-gamma-comparison}
\end{minipage}\par

\Cref{fig:four-rooms-pe-gamma-comparison} repeats the fixed-policy evaluation protocol of \cref{fig:maze-pe-gamma-comparison} on the Four Rooms instance used in \cref{fig:four-rooms-control-gamma-comparison}. The target policy is computed once from the true MDP and then held fixed. At \(\gamma=0.9\), \(\AIEVI{}\) reaches the threshold across the displayed axis even when OS-VI diverges in the high-\(\lambda\) tail. Raising the discount to \(\gamma=0.99\) shifts the no-hit region left: \(\AIEVI{}\) remains finite only through \(\lambda=0.6\), while OS-VI loses stable threshold crossing from \(\lambda=0.5\). The \(\VI{}\) baseline grows from \(73\) to \(695\) queries under the same threshold.

\subsection{Threshold and criterion sensitivity}
\label{app:exp-threshold-sensitivity}

\par\noindent\begin{minipage}{\linewidth}
\centering
\includegraphics[width=.95\linewidth]{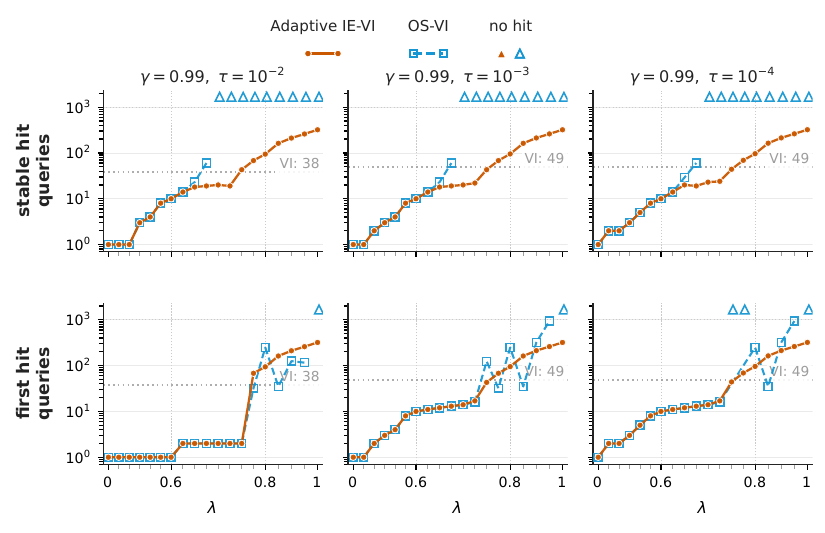}
\captionsetup{type=figure,hypcap=false}
\caption{Threshold and criterion sensitivity for the practical one-round control schedule on Cliffwalk at \(\gamma=0.99\). Columns sweep \(\tau \in \{10^{-2},10^{-3},10^{-4}\}\); rows report \(q_{\mathrm{SH}}(\tau)\) and \(q_{\mathrm{FH}}(\tau)\). The stable-hit panel at \(\tau=10^{-3}\) uses the same configuration as \cref{fig:main-results}\,(a). The first-hit row includes transient OS-VI threshold touches in the high-\(\lambda\) regime.}
\label{fig:threshold-criterion-sensitivity}
\end{minipage}\par

\Cref{fig:threshold-criterion-sensitivity} evaluates the practical one-round Control schedule at \(\tau \in \{10^{-2},10^{-3},10^{-4}\}\) under both convergence criteria. The practical adaptive method has a stable hit at every displayed \(\lambda\) for all three thresholds, while OS-VI has no stable hit for \(\lambda\ge0.7\). The OS-VI failure is a property of the iterates, not of the criterion: under \(q_{\mathrm{FH}}\), OS-VI's reported query at \(\lambda = 0.8\) jumps to \(248\) and at \(\lambda = 0.85\) drops to \(35\) in every first-hit panel, but the underlying trajectory leaves the threshold band on the next query and continues to oscillate for the rest of the \(1000\)-query budget. The stable-hit form discards both the spike and the trough.

\subsection{Practical adaptive schedule sensitivity}
\label{app:exp-aievi-schedule-sensitivity}

\par\noindent\begin{minipage}{\linewidth}
\centering
\includegraphics[width=\linewidth]{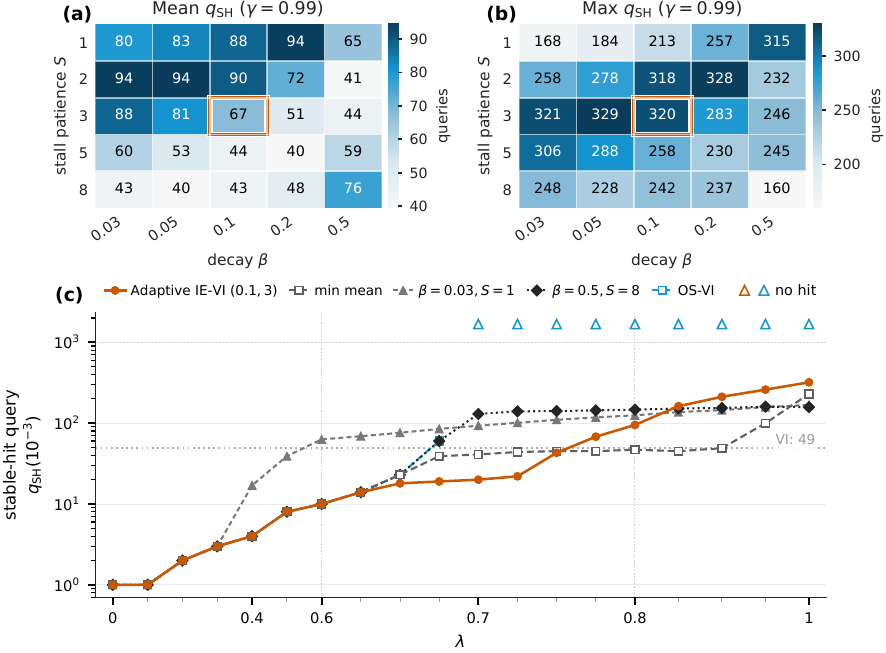}
\captionsetup{type=figure,hypcap=false}
\caption{Sensitivity of the practical one-round control schedule to \(h\)-decay factor \(\beta\) and stall patience \(S\) at \(\tau=10^{-3}\). Heat maps show the parameter grid, with the reference setting \((0.1,3)\) outlined. Panel (c) compares representative practical schedules with OS-VI on the same stable-hit scale; triangles mark OS-VI settings with no stable hit within budget. The reference schedule is the one used in \cref{fig:main-results}\,(a).}
\label{fig:aievi-schedule-sensitivity}
\end{minipage}\par

\Cref{fig:aievi-schedule-sensitivity} fixes the criterion at \(q_{\mathrm{SH}}(10^{-3})\) for Cliffwalk Control at \(\gamma=0.99\) and varies \(\beta\) and \(S\) in the practical one-round schedule. The outlined \((0.1,3)\) setting is the practical schedule used in \cref{fig:main-results}\,(a). The sweep shows how these parameters affect the practical schedule's stable-hit query counts. The endpoint choices \(h_{\mathrm{init}}\) and \(h_{\min}\) are not swept here; \cref{app:adaptive-heuristic} gives their interpretation: \(h_{\min}=1\) is the unit Bellman-residual-flow time scale, and \(h_{\mathrm{init}}=10^6\) is a large-\(h\) proxy for the OS-VI limit.

\subsection{Additional stable-hit panels}
\label{app:exp-additional-stable-hit}

\par\noindent\begin{minipage}{\linewidth}
\centering
\includegraphics[width=.96\linewidth]{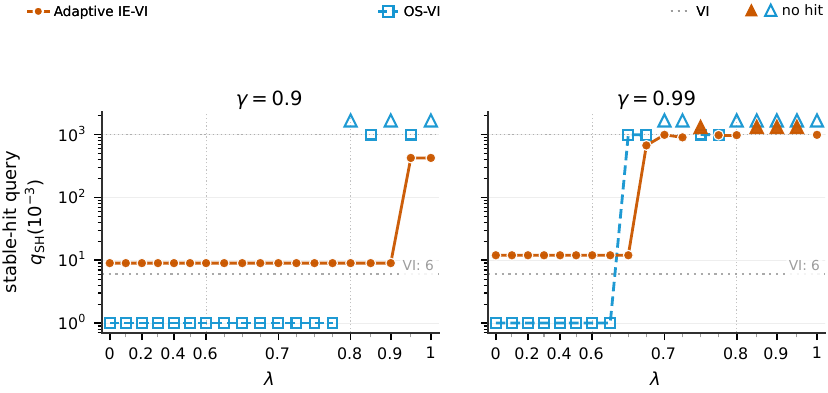}
\captionsetup{type=figure,hypcap=false}
\caption{Maze control under support-uniform model error. Panels report \(q_{\mathrm{SH}}(10^{-3})\) for \(\gamma=0.9\) and \(\gamma=0.99\). At \(\gamma=0.9\), \(\AIEVI{}\) reaches the threshold at all displayed \(\lambda\) values, while OS-VI has three no-hit points, at \(\lambda=0.8,0.9,1\), and otherwise runs close to the query budget in the high-\(\lambda\) tail. At \(\gamma=0.99\), both corrected methods have no-hit regions in the high-\(\lambda\) range, with first no-hit points at \(\lambda=0.7\) for OS-VI and \(\lambda=0.75\) for \(\AIEVI{}\).}
\label{fig:maze-control-support-uniform}
\end{minipage}\par

\Cref{fig:maze-control-support-uniform} adds the Maze Control companion to the Maze Policy Evaluation panel in \cref{fig:maze-pe-gamma-comparison}. The exact-model \(\VI{}\) baseline is \(q_{\mathrm{SH}}=6\) for both discounts because the greedy policy reaches the normalized policy-value threshold quickly on this small MDP. The support-uniform perturbation separates the corrected methods only in the high-\(\lambda\) range; the \(\gamma=0.99\) panel has the larger sensitivity to the surrogate as the horizon grows. These first no-hit points describe the displayed grid; the hit sets need not be monotone in \(\lambda\) or nested across methods.

\par\noindent\begin{minipage}{\linewidth}
\centering
\includegraphics[width=.78\linewidth]{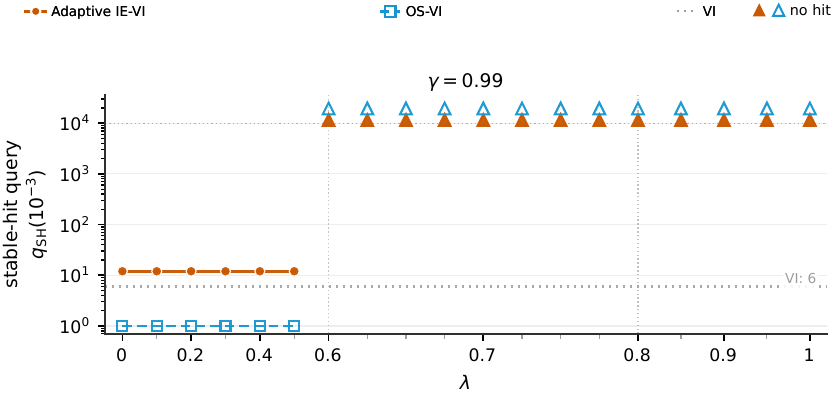}
\captionsetup{type=figure,hypcap=false}
\caption{Maze control under self-loop model error at \(\gamma=0.99\). The panel reports \(q_{\mathrm{SH}}(10^{-3})\) over the same piecewise \(\lambda\)-grid as the support-uniform panels. Both OS-VI and \(\AIEVI{}\) lose stable threshold crossing from \(\lambda=0.6\), while the exact-model \(\VI{}\) baseline remains \(q_{\mathrm{SH}}=6\).}
\label{fig:maze-control-self-loop}
\end{minipage}\par

\Cref{fig:maze-control-self-loop} indicates that the self-loop perturbation is harder for the Maze Control instance than support-uniform perturbations at the same discount. Once \(\lambda\ge0.6\), neither corrected method has a stable hit within the \(10000\)-query budget.

\par\noindent\begin{minipage}{\linewidth}
\centering
\includegraphics[width=.96\linewidth]{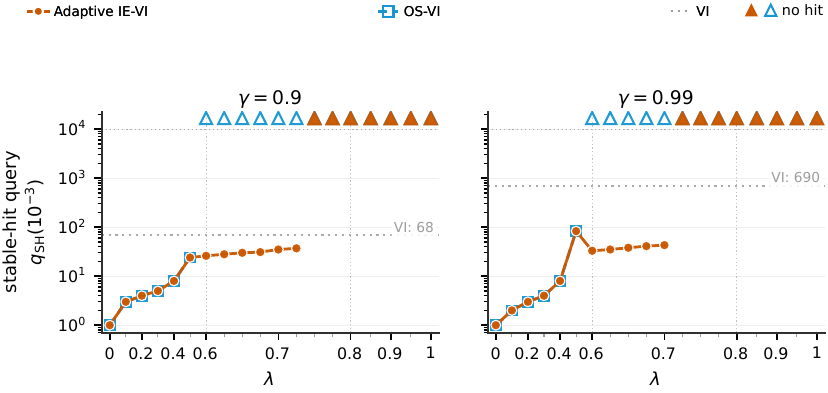}
\captionsetup{type=figure,hypcap=false}
\caption{Maze policy evaluation under self-loop model error. Panels report \(q_{\mathrm{SH}}(10^{-3})\) for \(\gamma=0.9\) and \(\gamma=0.99\). OS-VI loses stable hits from \(\lambda=0.6\) in both panels; \(\AIEVI{}\) reaches farther, with first no-hit points at \(\lambda=0.75\) for \(\gamma=0.9\) and \(\lambda=0.725\) for \(\gamma=0.99\).}
\label{fig:maze-pe-self-loop}
\end{minipage}\par

\Cref{fig:maze-pe-self-loop} complements the support-uniform Maze Policy Evaluation panel in \cref{fig:maze-pe-gamma-comparison}. The self-loop surrogate shifts the no-hit region left for both corrected methods, while exact-model \(\VI{}\) remains finite through the full displayed axis.

\par\noindent\begin{minipage}{\linewidth}
\centering
\includegraphics[width=.96\linewidth]{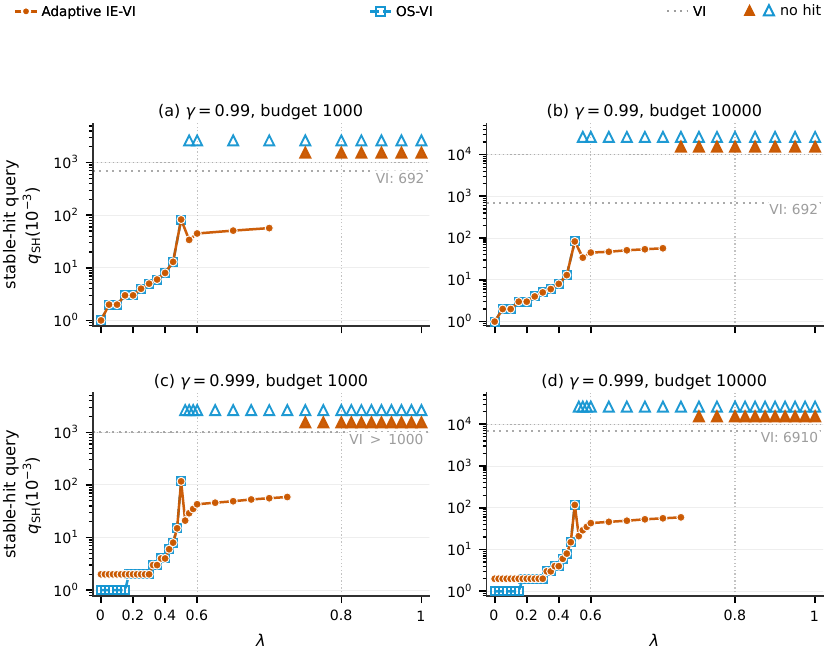}
\captionsetup{type=figure,hypcap=false}
\caption{Cliffwalk policy evaluation under self-loop model error. Columns compare \(1000\)- and \(10000\)-query budgets; rows correspond to \(\gamma=0.99\) and \(\gamma=0.999\). Triangles mark method-grid points with no stable hit within the displayed budget. At \(\gamma=0.99\), increasing the budget does not change the corrected-method no-hit boundary: OS-VI fails from \(\lambda=0.55\), while \(\AIEVI{}\) fails from \(\lambda=0.725\). At \(\gamma=0.999\), exact-model \(\VI{}\) needs \(6910\) queries, so the \(1000\)-query panel has no \(\VI{}\) stable hit.}
\label{fig:cliffwalk-pe-self-loop}
\end{minipage}\par

\Cref{fig:cliffwalk-pe-self-loop} reports fixed-policy Cliffwalk comparisons under self-loop model error. The higher discount increases the \(\VI{}\) query scale but leaves the corrected-method no-hit transition near the same \(\lambda\) values: OS-VI loses stable hits from \(\lambda=0.525\), while \(\AIEVI{}\) stays finite through \(\lambda=0.725\) at the displayed grid.

\par\noindent\begin{minipage}{\linewidth}
\centering
\includegraphics[width=.96\linewidth]{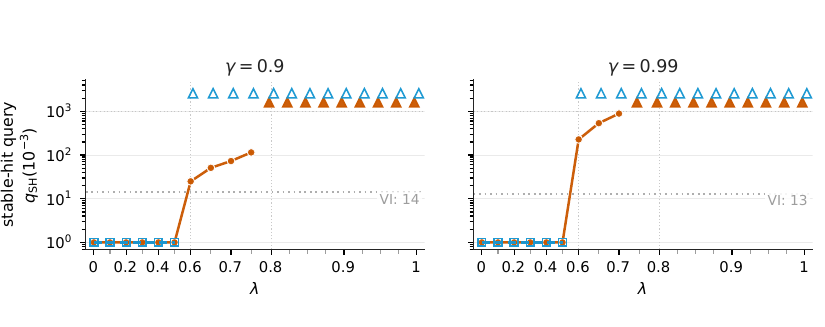}
\captionsetup{type=figure,hypcap=false}
\caption{Four Rooms control under self-loop model error separates \(\AIEVI{}\) from OS-VI before the high-\(\lambda\) tail. Panels report \(q_{\mathrm{SH}}(10^{-3})\) for \(\gamma=0.9\) and \(\gamma=0.99\) on the same grid as \cref{fig:four-rooms-control-gamma-comparison}. OS-VI loses stable hits from \(\lambda=0.6\) in both panels; \(\AIEVI{}\) stays finite through \(\lambda=0.75\) at \(\gamma=0.9\) and through \(\lambda=0.7\) at \(\gamma=0.99\).}
\label{fig:four-rooms-control-self-loop}
\end{minipage}\par

\Cref{fig:four-rooms-control-self-loop} gives the self-loop counterpart to the support-uniform Four Rooms Control panel. The exact-model \(\VI{}\) baseline is \(q_{\mathrm{SH}}=14\) at \(\gamma=0.9\) and \(13\) at \(\gamma=0.99\). The self-loop surrogate moves the OS-VI no-hit boundary to \(\lambda=0.6\), while \(\AIEVI{}\) remains finite through \(\lambda=0.75\) at \(\gamma=0.9\) and through \(\lambda=0.7\) at \(\gamma=0.99\).

\par\noindent\begin{minipage}{\linewidth}
\centering
\includegraphics[width=.96\linewidth]{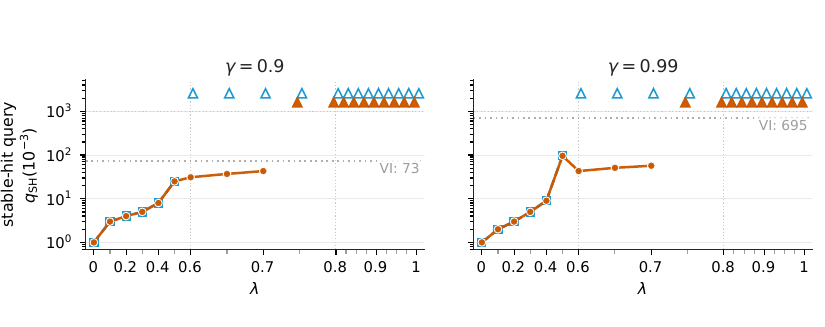}
\captionsetup{type=figure,hypcap=false}
\caption{Four Rooms policy evaluation under self-loop model error has the same no-hit boundary for \(\AIEVI{}\) at both displayed discounts. Panels report \(q_{\mathrm{SH}}(10^{-3})\) for \(\gamma=0.9\) and \(\gamma=0.99\). OS-VI loses stable hits from \(\lambda=0.6\), while \(\AIEVI{}\) stays finite through \(\lambda=0.7\) in both panels.}
\label{fig:four-rooms-pe-self-loop}
\end{minipage}\par

\Cref{fig:four-rooms-pe-self-loop} adds the self-loop counterpart to the Four Rooms Policy Evaluation panel in \cref{fig:four-rooms-pe-gamma-comparison}. The exact-model \(\VI{}\) baseline grows from \(73\) to \(695\) queries when \(\gamma\) changes from \(0.9\) to \(0.99\), but the corrected-method no-hit boundaries remain unchanged on this grid.


\subsection{Additional cost and horizon studies}
\label{app:final-experiments}

The following studies measure surrogate computation, horizon dependence, and solver time in addition to true-model queries. Their protocols are specified separately from the main comparison because they use different inner solvers and evaluation criteria.

\subsubsection{Common-solver corruption and accuracy study}
\label{app:final-control}

The additional control sweep uses the 36-state, four-action Modified Cliffwalk instance with \(\gamma=0.99\) and support-preserving corruption
\[
\widehat P=(1-\lambda)P+\lambda U_{\operatorname{support}(P)}.
\]
The uniform distribution is taken separately on each transition row's support. Intended actions have probability \(0.9\); the remaining probability is shared by the other actions. State rewards are \(-1\) on ordinary states, \(+20\) at the absorbing goal, and \(-32\), \(-16\), and \(-8\) at the absorbing hazard states in the three hazard rows. The full 19-setting grid appears in \cref{tab:final-control-counts,tab:final-control-costs}.

OS-VI and \AIEVI{} use the same warm-started surrogate VI solver, first-index tie breaking, and a 5,000-sweep cap. The solver stops when
\[
\norm{\widehat T U-U}_\infty\le(1-\beta)\delta_{\mathrm{solve}},
\]
where \(\beta\) is the inner discount: \(\gamma\) for OS-VI and \(\gamma_h\) for \AIEVI{}. This certifies value error at most \(\delta_{\mathrm{solve}}\). We compare \(\delta_{\mathrm{solve}}=10^{-8}\) and \(10^{-2}\). Each run uses the full budget of 1,000 true applications. Its stable hit is the first output whose offline-evaluated policy error
\[
\frac{\norm{V^\pi-V^\star}_1}{\norm{V^\star}_1+10^{-12}}
\]
is strictly below \(10^{-3}\) and remains so for the rest of that run. Offline policy evaluation is excluded from the algorithmic counts. All 19 \AIEVI{} settings have a stable hit; OS-VI has ten hits and nine no-hits at each tolerance. A no-hit denotes failure to meet this criterion within the budget, not a numerical-divergence termination.

Actual true and surrogate applications are counted, including initialization and checks, with cached work counted only once. The \AIEVI{} implementation charges its initial application to the zero value vector. It starts at \(h=10^6\) and divides \(h\) by ten, down to a floor of one, after three non-improving residuals. A divergence-guard rejection triggers the same reduction immediately and terminates with a failure status if the reduced step reaches the floor. Each run also has a cap of 5,000 attempted outer updates. It carries accepted iterates forward without restoring the value that attained the best residual. All arithmetic uses 64-bit floating point. This study uses one correction round and the common surrogate value-iteration solver specified above. \Cref{fig:main-results}\,(a) uses the same practical schedule with the retained numerical solver and outer-attempt counting convention described in \cref{app:exp-planning-implementations}; the present study uses a common inner solver and counts actual operator applications.

We report weighted cost \(C_\kappa=N_P+\kappa N_{\widehat P}\), where \(\kappa\) is the cost of a surrogate application relative to a true application. VI uses 49 true calls and no surrogate calls throughout this sweep. When \(N_P<49\), the break-even value is
\[
\kappa^\star=\frac{49-N_P}{N_{\widehat P}};
\qquad C_\kappa<49\ \text{for}\ 0\le\kappa<\kappa^\star.
\]
Equality gives a tie. For example, at \(\lambda=0.7\) and inner accuracy \(10^{-2}\), \AIEVI{} uses \(N_P=21\) and \(N_{\widehat P}=2{,}925\), so \(\kappa^\star=28/2925\approx0.00957\) (\cref{tab:final-control-counts,tab:final-control-costs}). \Cref{tab:final-tolerance-ievi,tab:final-tolerance-osvi} give the full accuracy comparison. The median, across the 19 settings, of the tight/practical surrogate-work ratio for \AIEVI{} is \(2.613275\). This is a deterministic study of one instance, so no across-seed uncertainty applies.

\begin{figure}[tbp]
\centering
\includegraphics[width=\linewidth]{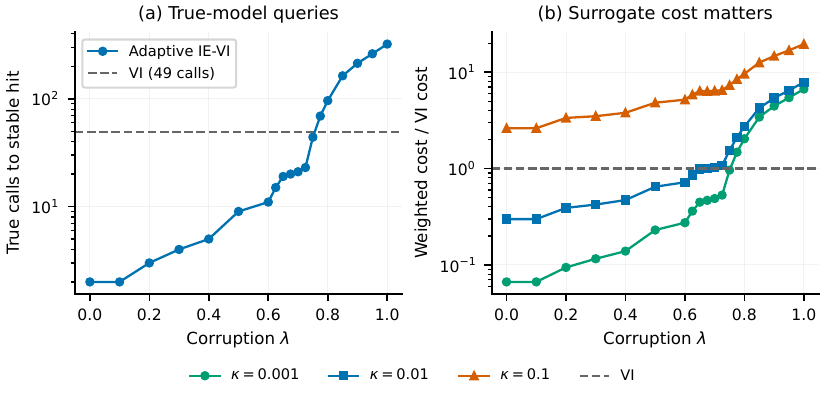}
\caption{True-query and weighted cost of \AIEVI{} on the deterministic Cliffwalk control sweep, with inner value-function accuracy \(10^{-2}\). \(C_\kappa=N_P+\kappa N_{\widehat P}\) is normalized by VI's 49 true calls. Counts are taken at the retrospective stable policy-error hit defined in \cref{app:final-control}; the full table includes OS-VI.}
\label{fig:final-weighted-cost}
\end{figure}

\begin{figure}[tbp]
\centering
\includegraphics[width=\linewidth]{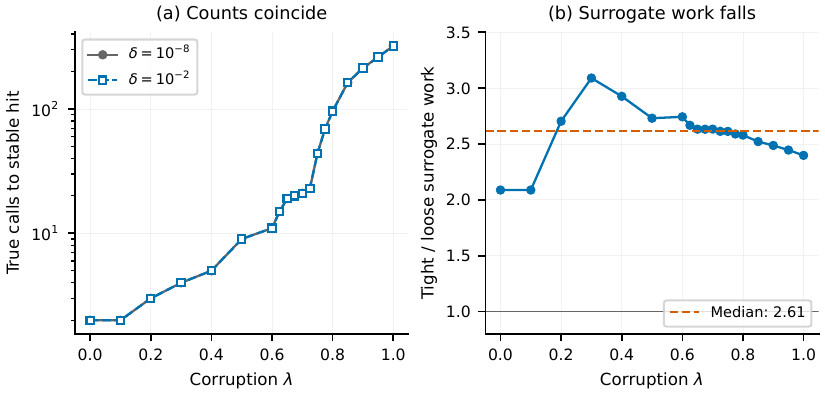}
\caption{Inner value-function accuracy on the same control sweep. \AIEVI{} true-call counts coincide at \(10^{-8}\) and \(10^{-2}\), while the median pointwise reduction in surrogate applications is \(2.61\times\). The sweep is deterministic.}
\label{fig:final-solve-accuracy}
\end{figure}

\begin{table}[tbp]
\centering
\caption{Full deterministic corruption sweep at inner value-function accuracy \(10^{-2}\). Counts are full operator applications at the retrospective stable hit. A dash means no stable hit within the complete 1,000-true-call budget; it never means zero work. VI uses \(N_P=49\) and \(N_{\widehat P}=0\) throughout. The common-solver and initialization conventions are specified in \cref{app:final-control}.}
\label{tab:final-control-counts}
\begin{tabular}{@{}lrrrr@{}}
\toprule
\(\lambda\) & OS-VI \(N_P\) & OS-VI \(N_{\widehat P}\) & \AIEVI{} \(N_P\) & \AIEVI{} \(N_{\widehat P}\) \\
\midrule
\(0\) & \(1\) & \(1{,}263\) & \(2\) & \(1{,}263\) \\
\(0.1\) & \(1\) & \(1{,}263\) & \(2\) & \(1{,}263\) \\
\(0.2\) & \(2\) & \(1{,}311\) & \(3\) & \(1{,}612\) \\
\(0.3\) & \(3\) & \(1{,}422\) & \(4\) & \(1{,}671\) \\
\(0.4\) & \(4\) & \(1{,}551\) & \(5\) & \(1{,}807\) \\
\(0.5\) & \(8\) & \(1{,}996\) & \(9\) & \(2{,}271\) \\
\(0.6\) & \(10\) & \(2{,}159\) & \(11\) & \(2{,}430\) \\
\(0.625\) & \(14\) & \(2{,}459\) & \(15\) & \(2{,}711\) \\
\(0.65\) & \(23\) & \(3{,}095\) & \(19\) & \(2{,}931\) \\
\(0.675\) & \(60\) & \(5{,}203\) & \(20\) & \(2{,}904\) \\
\(0.7\) & --- & --- & \(21\) & \(2{,}925\) \\
\(0.725\) & --- & --- & \(23\) & \(2{,}953\) \\
\(0.75\) & --- & --- & \(44\) & \(3{,}147\) \\
\(0.775\) & --- & --- & \(69\) & \(3{,}449\) \\
\(0.8\) & --- & --- & \(96\) & \(3{,}745\) \\
\(0.85\) & --- & --- & \(163\) & \(4{,}527\) \\
\(0.9\) & --- & --- & \(213\) & \(5{,}076\) \\
\(0.95\) & --- & --- & \(261\) & \(5{,}641\) \\
\(1\) & --- & --- & \(321\) & \(6{,}374\) \\

\bottomrule
\end{tabular}
\end{table}
\begin{table}[tbp]
\centering
\caption{Weighted costs for the same full sweep at inner value-function accuracy \(10^{-2}\). The two rightmost columns are \(C_\kappa/49\) for \AIEVI{}. Strict improvement over VI requires \(0\le\kappa<\kappa^\star\); equality gives a tie. ``None'' means that the true-call count already exceeds VI's count.}
\label{tab:final-control-costs}
\begin{tabular}{@{}lrrr@{}}
\toprule
\(\lambda\) & \(\kappa^\star\) & Cost ratio, \(\kappa=.001\) & Cost ratio, \(\kappa=.01\) \\
\midrule
\(0\) & \(0.037213\) & \(0.0666\) & \(0.2986\) \\
\(0.1\) & \(0.037213\) & \(0.0666\) & \(0.2986\) \\
\(0.2\) & \(0.028536\) & \(0.0941\) & \(0.3902\) \\
\(0.3\) & \(0.026930\) & \(0.1157\) & \(0.4227\) \\
\(0.4\) & \(0.024350\) & \(0.1389\) & \(0.4708\) \\
\(0.5\) & \(0.017613\) & \(0.2300\) & \(0.6471\) \\
\(0.6\) & \(0.015638\) & \(0.2741\) & \(0.7204\) \\
\(0.625\) & \(0.012541\) & \(0.3614\) & \(0.8594\) \\
\(0.65\) & \(0.010235\) & \(0.4476\) & \(0.9859\) \\
\(0.675\) & \(0.009986\) & \(0.4674\) & \(1.0008\) \\
\(0.7\) & \(0.009573\) & \(0.4883\) & \(1.0255\) \\
\(0.725\) & \(0.008805\) & \(0.5297\) & \(1.0720\) \\
\(0.75\) & \(0.001589\) & \(0.9622\) & \(1.5402\) \\
\(0.775\) & None & \(1.4786\) & \(2.1120\) \\
\(0.8\) & None & \(2.0356\) & \(2.7235\) \\
\(0.85\) & None & \(3.4189\) & \(4.2504\) \\
\(0.9\) & None & \(4.4505\) & \(5.3829\) \\
\(0.95\) & None & \(5.4417\) & \(6.4778\) \\
\(1\) & None & \(6.6811\) & \(7.8518\) \\

\bottomrule
\end{tabular}
\end{table}
\begin{table}[tbp]
\centering
\caption{Full inner-accuracy comparison for \AIEVI{}. The true-call count agrees at both certified value-function accuracies. The last column is the ratio of surrogate applications at \(10^{-8}\) to those at \(10^{-2}\); its median over all 19 settings is \(2.613275\).}
\label{tab:final-tolerance-ievi}
\begin{tabular}{@{}lrrrr@{}}
\toprule
\(\lambda\) & \shortstack{\(N_P\)\\both accuracies} & \shortstack{\(N_{\widehat P}\)\\\(10^{-8}\)} & \shortstack{\(N_{\widehat P}\)\\\(10^{-2}\)} & Ratio \\
\midrule
\(0\) & \(2\) & \(2{,}637\) & \(1{,}263\) & \(2.088\) \\
\(0.1\) & \(2\) & \(2{,}637\) & \(1{,}263\) & \(2.088\) \\
\(0.2\) & \(3\) & \(4{,}358\) & \(1{,}612\) & \(2.703\) \\
\(0.3\) & \(4\) & \(5{,}163\) & \(1{,}671\) & \(3.090\) \\
\(0.4\) & \(5\) & \(5{,}288\) & \(1{,}807\) & \(2.926\) \\
\(0.5\) & \(9\) & \(6{,}201\) & \(2{,}271\) & \(2.731\) \\
\(0.6\) & \(11\) & \(6{,}665\) & \(2{,}430\) & \(2.743\) \\
\(0.625\) & \(15\) & \(7{,}230\) & \(2{,}711\) & \(2.667\) \\
\(0.65\) & \(19\) & \(7{,}716\) & \(2{,}931\) & \(2.633\) \\
\(0.675\) & \(20\) & \(7{,}643\) & \(2{,}904\) & \(2.632\) \\
\(0.7\) & \(21\) & \(7{,}701\) & \(2{,}925\) & \(2.633\) \\
\(0.725\) & \(23\) & \(7{,}717\) & \(2{,}953\) & \(2.613\) \\
\(0.75\) & \(44\) & \(8{,}221\) & \(3{,}147\) & \(2.612\) \\
\(0.775\) & \(69\) & \(8{,}931\) & \(3{,}449\) & \(2.589\) \\
\(0.8\) & \(96\) & \(9{,}659\) & \(3{,}745\) & \(2.579\) \\
\(0.85\) & \(163\) & \(11{,}414\) & \(4{,}527\) & \(2.521\) \\
\(0.9\) & \(213\) & \(12{,}623\) & \(5{,}076\) & \(2.487\) \\
\(0.95\) & \(261\) & \(13{,}794\) & \(5{,}641\) & \(2.445\) \\
\(1\) & \(321\) & \(15{,}285\) & \(6{,}374\) & \(2.398\) \\

\bottomrule
\end{tabular}
\end{table}
\begin{table}[tbp]
\centering
\caption{Full inner-accuracy comparison for OS-VI, paired with \cref{tab:final-tolerance-ievi}. True-call counts agree at both accuracies wherever a stable hit exists. The same nine settings have no stable hit at either accuracy.}
\label{tab:final-tolerance-osvi}
\begin{tabular}{@{}lrrr@{}}
\toprule
\(\lambda\) & \shortstack{\(N_P\)\\both accuracies} & \shortstack{\(N_{\widehat P}\)\\\(10^{-8}\)} & \shortstack{\(N_{\widehat P}\)\\\(10^{-2}\)} \\
\midrule
\(0\) & \(1\) & \(2{,}638\) & \(1{,}263\) \\
\(0.1\) & \(1\) & \(2{,}638\) & \(1{,}263\) \\
\(0.2\) & \(2\) & \(2{,}715\) & \(1{,}311\) \\
\(0.3\) & \(3\) & \(2{,}945\) & \(1{,}422\) \\
\(0.4\) & \(4\) & \(3{,}182\) & \(1{,}551\) \\
\(0.5\) & \(8\) & \(4{,}088\) & \(1{,}996\) \\
\(0.6\) & \(10\) & \(4{,}462\) & \(2{,}159\) \\
\(0.625\) & \(14\) & \(5{,}049\) & \(2{,}459\) \\
\(0.65\) & \(23\) & \(6{,}384\) & \(3{,}095\) \\
\(0.675\) & \(60\) & \(10{,}981\) & \(5{,}203\) \\
\(0.7\) & --- & --- & --- \\
\(0.725\) & --- & --- & --- \\
\(0.75\) & --- & --- & --- \\
\(0.775\) & --- & --- & --- \\
\(0.8\) & --- & --- & --- \\
\(0.85\) & --- & --- & --- \\
\(0.9\) & --- & --- & --- \\
\(0.95\) & --- & --- & --- \\
\(1\) & --- & --- & --- \\

\bottomrule
\end{tabular}
\end{table}

\subsubsection{Horizon protocol and sampling interpretation}
\label{app:final-horizon}

We optimize a policy at \(H=640\) and hold the policy, transition kernel, rewards, and initialization fixed across
\[
H\in\{10,20,40,80,160,320,640\}.
\]
Thirty seeds, 202609170000--202609170029, generate nested empirical transition samples, paired across methods and horizons. The two budgets are 80 and \(16H\) samples per policy row, totaling 36 times those amounts. These offline samples are excluded from planning counts.

Both \IEVI{} schedules use the measured error
\[
E_\infty=\gamma\max_x\sum_{x'}\lvert P(x,x')-\widehat P(x,x')\rvert.
\]
The conservative schedule is the main text's sufficient choice, archived as ``Eq16.'' The refined schedule chooses \(h\) and \(m\) together from the theoretical bound: it sets \(\Lambda=\max\{1,R_E\}\) and, for positive model error, selects the smallest positive integer \(m\) satisfying
\[
\left(\frac{4\Lambda}{R_E}\right)^m
\ge 8e(m+1)\min\{H,\Lambda\}.
\]
It then uses
\[
u=\frac{m+1}{4\Lambda m},
\qquad
h=\frac{u}{(1-\gamma)(1-u)}.
\]
At zero model error, the implementation uses the conservative schedule. This integer search implements the constructive condition in \cref{thm:simultaneous-envelope-tuning}, rather than its explicit sufficient ceiling formula. OS-VI and both \IEVI{} schedules factor their shifted surrogate matrix once and reuse the LU factors; for each counted true call, the implementation applies the surrogate once and solves one linear system using those factors.

Let \(V^\pi\) denote the fixed policy's value at the current discount. The target is
\[
\frac{\norm{V-V^\pi}_\infty}{\norm{V^\pi}_\infty}\le10^{-3}
\]
for 50 consecutive outer updates. All 1,680 runs attain it. Reported counts are taken at the first update of that qualifying streak; the subsequent 49 updates are a verification tail, adding \(49m\) true calls for \IEVI{}, and are excluded. \Cref{tab:final-horizon-fixed,tab:final-horizon-growing} give medians and quartiles for all horizons and methods. The displayed figure bands are interquartile ranges. Log--log slopes fit the seven median points; their 95\% intervals use 4,000 bootstrap resamples of entire paired seed trajectories (\cref{tab:final-horizon-slopes}). Under the fixed budget, the same sample prefix is used at every horizon, so model error changes with \(H\) only through \(\gamma\).

The archived diagnostic timings replay the predetermined hit counts, including factorization but excluding reference-error checks, the verification tail, and surrogate sampling. They are separate from the stopping-inclusive timing study in \cref{app:final-timing}. Their five repetitions per seed are nested timing measurements, not additional independent surrogate seeds.

The growing budget is motivated by finite-tabular concentration: for fixed state/action dimensions and confidence, empirical transition error is \(O(n^{-1/2})\) \citep{WeissmanOrdentlichSeroussiVerduWeinberger2003}. Thus \(n\) proportional to \(H\) gives \(E_\infty=O(H^{-1/2})\) and a sublinear query bound up to logarithmic factors. The stronger polylogarithmic regime follows under this argument from a sufficient per-row budget of order \(H^2/(\log H)^2\). This calculation concerns surrogate accuracy; it does not include model-construction samples in the planning bound.

\begin{figure}[tbp]
\centering
\includegraphics[width=\linewidth]{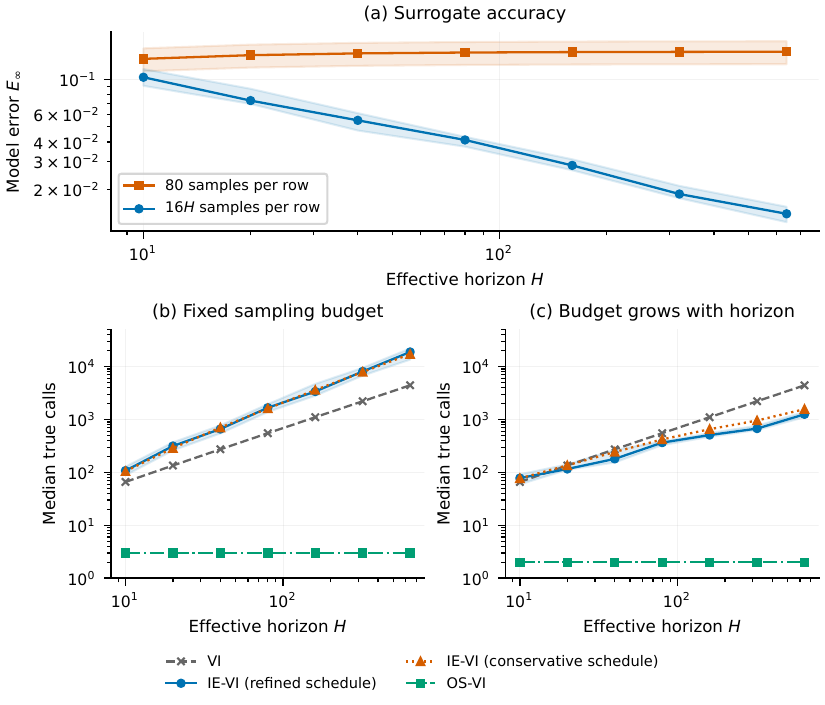}
\caption{Policy evaluation with 80 or \(16H\) surrogate samples per row. Curves are medians over 30 paired surrogate seeds; the shaded bands are interquartile ranges for model error and \IEVI{} counts under the refined schedule. Counts exclude offline sampling and the verification tail. The conservative and refined schedules are the two theory-derived choices of \(h\) and \(m\) specified in \cref{app:final-horizon}.}
\label{fig:final-horizon-scaling}
\end{figure}

\begin{table}[tbp]
\centering
\caption{All seven horizons with a fixed budget of 80 samples per row. Query entries are median \(N_P\) [25th, 75th percentile] over 30 paired surrogate seeds. Counts start at the first of 50 qualifying outer updates and exclude the remaining verification tail and offline samples. The target and both \IEVI{} parameter schedules are specified in \cref{app:final-horizon}.}
\label{tab:final-horizon-fixed}
\begin{tabular}{@{}lrrr@{}}
\toprule
\(H\) & VI & OS-VI & Median \(E_\infty\) \\
\midrule
\(10\) & \(66 [66,\,66]\) & \(3 [3,\,3]\) & \(0.135000\) \\
\(20\) & \(135 [135,\,135]\) & \(3 [3,\,3]\) & \(0.142500\) \\
\(40\) & \(273 [273,\,273]\) & \(3 [3,\,3]\) & \(0.146250\) \\
\(80\) & \(550 [550,\,550]\) & \(3 [3,\,3]\) & \(0.148125\) \\
\(160\) & \(1{,}102 [1{,}102,\,1{,}102]\) & \(3 [3,\,3]\) & \(0.149062\) \\
\(320\) & \(2{,}208 [2{,}208,\,2{,}208]\) & \(3 [3,\,3]\) & \(0.149531\) \\
\(640\) & \(4{,}418 [4{,}418,\,4{,}418]\) & \(3 [3,\,3]\) & \(0.149766\) \\

\bottomrule
\end{tabular}
\par
\begin{tabular}{@{}lrr@{}}
\toprule
\(H\) & IE-VI (conservative schedule) & IE-VI (refined schedule) \\
\midrule
\(10\) & \(105 [84,\,133]\) & \(108 [88,\,128]\) \\
\(20\) & \(288 [240,\,344]\) & \(315 [260,\,370]\) \\
\(40\) & \(702 [576,\,819]\) & \(660 [545,\,770]\) \\
\(80\) & \(1{,}610 [1{,}330,\,1{,}880]\) & \(1{,}668 [1{,}386,\,1{,}944]\) \\
\(160\) & \(3{,}597 [2{,}992,\,4{,}191]\) & \(3{,}372 [2{,}808,\,4{,}690]\) \\
\(320\) & \(7{,}896 [6{,}576,\,9{,}216]\) & \(8{,}078 [6{,}727,\,9{,}429]\) \\
\(640\) & \(17{,}173 [14{,}313,\,20{,}046]\) & \(18{,}808 [13{,}496,\,21{,}952]\) \\

\bottomrule
\end{tabular}
\end{table}
\begin{table}[tbp]
\centering
\caption{All seven horizons with a growing budget of \(16H\) samples per row. Query entries are median \(N_P\) [25th, 75th percentile] over 30 paired surrogate seeds. Counts start at the first of 50 qualifying outer updates and exclude the remaining verification tail and offline samples. The target and both \IEVI{} parameter schedules are specified in \cref{app:final-horizon}.}
\label{tab:final-horizon-growing}
\begin{tabular}{@{}lrrr@{}}
\toprule
\(H\) & VI & OS-VI & Median \(E_\infty\) \\
\midrule
\(10\) & \(66 [66,\,66]\) & \(2 [2,\,3]\) & \(0.103125\) \\
\(20\) & \(135 [135,\,135]\) & \(2 [2,\,2.75]\) & \(0.073229\) \\
\(40\) & \(273 [273,\,273]\) & \(2 [2,\,2]\) & \(0.054844\) \\
\(80\) & \(550 [550,\,550]\) & \(2 [2,\,2]\) & \(0.041146\) \\
\(160\) & \(1{,}102 [1{,}102,\,1{,}102]\) & \(2 [2,\,2]\) & \(0.028337\) \\
\(320\) & \(2{,}208 [2{,}208,\,2{,}208]\) & \(2 [2,\,2]\) & \(0.018627\) \\
\(640\) & \(4{,}418 [4{,}418,\,4{,}418]\) & \(2 [2,\,2]\) & \(0.013943\) \\

\bottomrule
\end{tabular}
\par
\begin{tabular}{@{}lrr@{}}
\toprule
\(H\) & IE-VI (conservative schedule) & IE-VI (refined schedule) \\
\midrule
\(10\) & \(77 [70,\,91]\) & \(78 [59.5,\,92]\) \\
\(20\) & \(136 [128,\,164]\) & \(116 [112,\,141]\) \\
\(40\) & \(243 [209.25,\,279]\) & \(180 [154,\,265]\) \\
\(80\) & \(420 [382.5,\,447.5]\) & \(365 [327.5,\,383.75]\) \\
\(160\) & \(654.5 [605,\,723.25]\) & \(507.5 [470,\,553.75]\) \\
\(320\) & \(954 [888,\,1{,}077]\) & \(672.5 [630,\,758.75]\) \\
\(640\) & \(1566.5 [1381.25,\,1738.75]\) & \(1{,}251 [1102.5,\,1390.5]\) \\

\bottomrule
\end{tabular}
\end{table}
\begin{table}[tbp]
\centering
\caption{Full-range slopes from ordinary least-squares fits of log median versus log \(H\), over \(H=10\)--640. Brackets are paired-seed bootstrap 95\% intervals from 4,000 resamples. Degenerate intervals for VI and fixed-budget model-error slopes follow the design; they do not imply independent environment replications. These intervals differ from the interquartile bands in the horizon figure.}
\label{tab:final-horizon-slopes}
\begin{tabular}{@{}llrr@{}}
\toprule
Budget & Quantity & Slope & 95\% interval \\
\midrule
\(80\) per row & \(E_\infty\) & \(0.022\) & \([0.022,\,0.022]\) \\
\(80\) per row & VI & \(1.0097\) & \([1.0097,\,1.0097]\) \\
\(80\) per row & OS-VI & \(0\) & \([0,\,0]\) \\
\(80\) per row & IE-VI {(}conservative {schedule}{)} & \(1.2133\) & \([1.1985,\,1.2164]\) \\
\(80\) per row & IE-VI {(}{refined schedule}{)} & \(1.216\) & \([1.1992,\,1.2192]\) \\
\(16H\) per row & \(E_\infty\) & \(-0.4844\) & \([-0.5089,\,-0.4575]\) \\
\(16H\) per row & VI & \(1.0097\) & \([1.0097,\,1.0097]\) \\
\(16H\) per row & OS-VI & \(0\) & \([-0.0627,\,0]\) \\
\(16H\) per row & IE-VI {(}conservative {schedule}{)} & \(0.7175\) & \([0.6906,\,0.7474]\) \\
\(16H\) per row & IE-VI {(}{refined schedule}{)} & \(0.6635\) & \([0.6326,\,0.6866]\) \\

\bottomrule
\end{tabular}
\end{table}

\subsubsection{Timing protocol}
\label{app:final-timing}

For this policy-evaluation benchmark, we constructed an advection--diffusion Markov reward process on a \(100\times100\) grid with discount \(\gamma=0.995\) (\cref{fig:timing-environment}).
One transition spans one unit of simulated time. The true model takes \(K=128\) Euler microsteps and the surrogate takes \(K\in\{4,8,16,32\}\), both using the same sinusoidal drift field (phase seed 20260729).
At each microstep, the probability of a proposed move in each of the four grid directions \(d\) is \((0.12+\max\{u_d,0\})/K\), where \(u_d\) is the signed drift component in direction \(d\) at the current cell and the midpoint of the microstep.
The remaining probability mass stays in the current cell. An attempted move beyond the boundary also leaves the state unchanged. For a derivation of the nearest-neighbor transition rule for diffusions with diagonal covariance, see \citet{PhelanEslami2022}.
To form the common state reward, we sum a positive Gaussian bump, a negative Gaussian bump, and a sinusoidal term, then center the sum over the grid and scale it to unit supremum norm.
The \href{https://github.com/adaptive-agents-lab/ievi/blob/273784de2ce0277f05c6a21f594b27542f95df7f/methods/planning/benchmarks/src/ievi_experiments/wallclock_10k/code/micro_simulator.py}{benchmark implementation} gives the exact drift and reward functions.

All planning computations use ordinary VI. One-round \IEVI{} uses \(h=1024\), the smallest candidate in \(\{128,256,512,1024,2048,4096\}\) meeting the target within six outer rounds at every fidelity on a separate \(24\times24\) pilot. This pilot is excluded from timing.

For each inner planning problem, VI stops when the shifted-Bellman residual is at most \(10^{-6}\norm{b}_\infty\), with \(b\) the shifted reward. Both methods stop at true residual
\[
\frac{\norm{r+\gamma PV-V}_\infty}{\norm{r}_\infty}\le10^{-5}.
\]
VI's 1,868 true calls comprise 1,867 updates and the final check. \IEVI{} uses \(P0=0\) without a call and charges one true call after each of its six updates, reusing it in the next correction. Its surrogate totals---7,182, 7,149, 7,155, and 7,156, in increasing order of surrogate microsteps---include defect construction and all inner checks (\cref{tab:final-runtime-counts}).

Ten randomized-order repetitions use order seeds 21260729--21260738. No outliers are removed. These are repetitions of one fixed problem. Times are summarized by mean and standard error; speedups are means of paired per-repetition ratios, with Student-\(t\) 95\% intervals (\cref{tab:final-runtime}). These intervals use an independence approximation despite possible correlated desktop noise. All 50 runs reach the stopping target.

The primary comparison measures solver time, including iterations and convergence checks. It excludes operator construction, warm-up/JIT, initial vector and threshold preparation, reward and reference construction, pilot calibration, imports, startup, and file I/O. A separate comparison adds the recorded preparation time of the true operator and, for \IEVI{}, its selected surrogate operator (\cref{tab:final-runtime-with-setup}). These preparation measurements include coefficient construction, kernel warm-up, and any JIT compilation or cache loading encountered. Operators were prepared before randomized solver execution. This sum still excludes the other preparation costs listed above and is not end-to-end experiment-generation time. Reference errors are assessed afterward. No OS-VI timing baseline is included.

\begin{figure}[tbp]
\centering
\includegraphics[width=\linewidth]{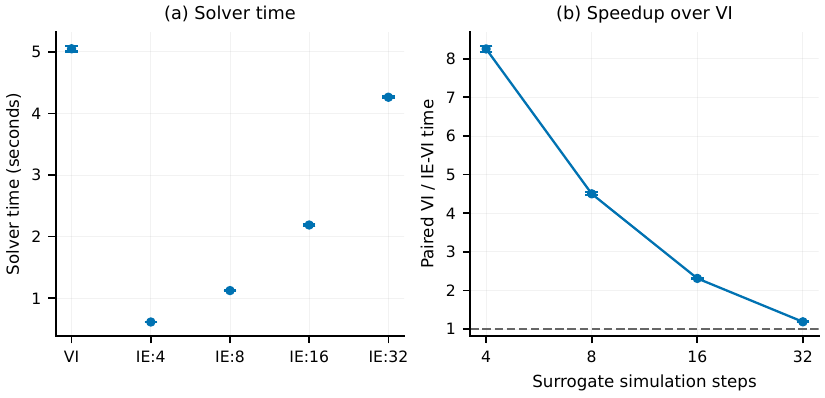}
\caption{Time and paired speedup relative to VI on one 10,000-state simulator. Points show means and error bars one standard error over ten randomized-order repetitions. Timings include convergence checks and exclude setup, warm-up, reference construction, and pilot calibration. \Cref{tab:final-runtime,tab:final-runtime-counts} gives operator counts and paired \(95\%\) intervals.}
\label{fig:final-solver-time}
\end{figure}

\begin{figure}[tbp]
\centering
\includegraphics[width=\linewidth]{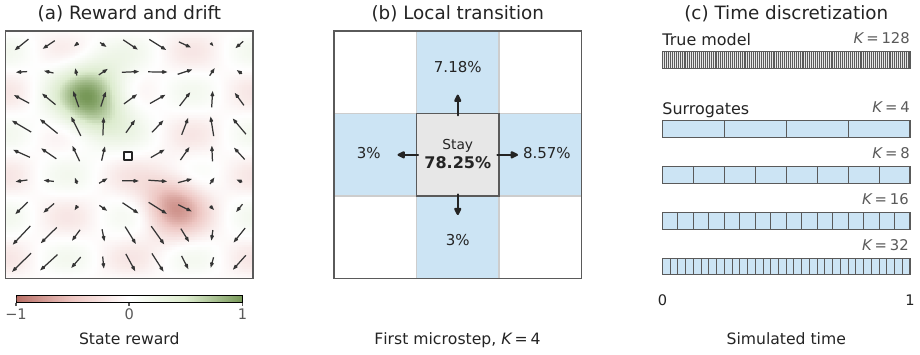}
\caption{Advection--diffusion timing benchmark. (a) Color gives the reward at each of the \(100\times100\) cells. Arrows show the local drift at time \(t=1/8\). (b) From the marked cell, the first microstep of the four-step surrogate has the five outcomes shown. (c) Each row advances one unit of time. Divisions mark the \(K\) Euler microsteps.}
\label{fig:timing-environment}
\end{figure}

\begin{table}[tbp]
\centering
\caption{Solver-only time and paired speedup over ten randomized-order repetitions of one fixed 10,000-state simulator. Time is mean \(\pm\) standard error in seconds. Speedup is the mean of per-repetition VI/IE-VI ratios with a Student-\(t\) 95\% interval. Setup, warm-up, reference construction, pilot selection, and other preparation are excluded. No OS-VI timing baseline was run.}
\label{tab:final-runtime}
\begin{tabular}{@{}lrr@{}}
\toprule
Method & Solver seconds & Paired speedup [95\% interval] \\
\midrule
VI & \(5.05024 \pm 0.04468\) & --- \\
IE-VI, 4 steps & \(0.61198 \pm 0.00380\) & \(8.2538 [8.0848,\,8.4229]\) \\
IE-VI, 8 steps & \(1.12240 \pm 0.00451\) & \(4.4998 [4.4124,\,4.5871]\) \\
IE-VI, 16 steps & \(2.18741 \pm 0.01749\) & \(2.3093 [2.2655,\,2.3532]\) \\
IE-VI, 32 steps & \(4.26290 \pm 0.01151\) & \(1.1847 [1.1613,\,1.2082]\) \\

\bottomrule
\end{tabular}
\end{table}
\begin{table}[tbp]
\centering
\caption{Recorded operator-preparation plus solver time for the same ten repetitions as \cref{tab:final-runtime}. Each method is charged its measured true-operator preparation; \IEVI{} is also charged preparation of its selected surrogate. Preparation includes coefficient construction and kernel warm-up/JIT encountered in the recorded execution order. Other preparation and experiment-generation costs are excluded. Time is mean \(\pm\) standard error in seconds; speedup is the mean of paired VI/IE-VI ratios with a Student-\(t\) 95\% interval.}
\label{tab:final-runtime-with-setup}
\begin{tabular}{@{}lrr@{}}
\toprule
Method & Preparation + solver seconds & Paired speedup [95\% interval] \\
\midrule
{VI} & \(5.31649 \pm 0.04731\) & {---} \\
{IE}{-}{VI}{, 4 steps} & \(0.88008 \pm 0.00593\) & \(6.0412 [5.9497,\,6.1328]\) \\
{IE}{-}{VI}{, 8 steps} & \(1.39112 \pm 0.00837\) & \(3.8220 [3.7547,\,3.8894]\) \\
{IE}{-}{VI}{, 16 steps} & \(2.45936 \pm 0.02140\) & \(2.1623 [2.1232,\,2.2015]\) \\
{IE}{-}{VI}{, 32 steps} & \(4.54040 \pm 0.01473\) & \(1.1709 [1.1491,\,1.1928]\) \\

\bottomrule
\end{tabular}
\end{table}

\begin{table}[tbp]
\centering
\caption{Charged operator counts and maximum final relative true residual for the timing study in \cref{tab:final-runtime}. Counts include convergence checks and are identical across the ten repetitions of each method. All 50 runs meet the online relative true-residual target \(10^{-5}\). These repetitions measure timing variability on one fixed problem, not variation across environments.}
\label{tab:final-runtime-counts}
\begin{tabular}{@{}lrrr@{}}
\toprule
Method & \(N_P\) & \(N_{\widehat P}\) & Maximum relative residual \\
\midrule
VI & \(1{,}868\) & \(0\) & \(9.98242\times10^{-6}\) \\
IE-VI, 4 steps & \(6\) & \(7{,}182\) & \(4.50529\times10^{-6}\) \\
IE-VI, 8 steps & \(6\) & \(7{,}149\) & \(4.35107\times10^{-6}\) \\
IE-VI, 16 steps & \(6\) & \(7{,}155\) & \(4.44089\times10^{-6}\) \\
IE-VI, 32 steps & \(6\) & \(7{,}156\) & \(4.50428\times10^{-6}\) \\

\bottomrule
\end{tabular}
\end{table}

\subsubsection{Compute and artifact}
\label{app:final-compute}

The new studies ran on an AMD Ryzen AI Max+ 395 with 16 physical cores, 32 logical processors, 128 GiB RAM, and Windows 11 Pro 10.0.26200. Each process used one numerical-library thread and CPU execution. The accepted deterministic sweep used one worker; horizon and timing studies ran sequentially. No exclusive CPU affinity was imposed, and ordinary background activity remained. Software versions were Python 3.13.15, NumPy 2.5.3, SciPy 1.18.1, pandas 3.0.5, Numba 0.67.0, and Matplotlib 3.11.2.

The code and data are at \url{https://github.com/adaptive-agents-lab/ievi}. See \path{REPRODUCE.md} for instructions.

Paths are relative to the repository root. Planning records and outputs are in \path{datasets/reference/planning/archives/}; the RL data for \cref{fig:main-results}(b) are in \path{studies/cliffwalk/}. Verified extraction materializes the records into a local cache without changing the archives. From the repository root, \texttt{python reproduce.py verify-dataset} verifies the planning archives, and \texttt{python reproduce.py render-paper --output-root artifacts/paper} generates the figure and table exports in a new output directory. The commands \texttt{python reproduce.py run all} and \texttt{python reproduce.py compare all} run the planning experiments and compare their outputs with the reference data.

For the residual-incumbent experiment in \cref{app:incumbent-restoration-experiment}, the package includes the 38 common-solver restoration trajectories used in \cref{tab:incumbent-restoration-comparison}. Its implementation is under \path{methods/incumbent-restoration/}. Source identities, independently certified reference targets, effective settings, diagnostics, and comparison reports accompany the traces. Historical-build, reconstructed-configuration, and unavailable historical target-array qualifications still apply: fresh execution does not establish identity with every historical trace. Keep accepted archives and retained historical data intact when reproducing the results. Displayed table values are rounded; the numerical exports retain full precision.

\clearpage
\subsubsection{Residual-incumbent restoration}
\label{app:incumbent-restoration-experiment}

We also evaluate a residual-incumbent variant of the practical one-round schedule in \cref{app:adaptive-heuristic}. It retains the accepted value estimate with the smallest observed true Bellman residual, starting from \(V_0\), and restores that estimate whenever the step size decreases. For Control, it saves the value together with its cached true-model products and associated output policy; the initial policy is greedy with respect to \(V_0\). A strict residual improvement replaces the saved tuple. A reduction after either a stall or a guard rejection restores it before the next surrogate computation. An unchanged step-size floor does not trigger restoration. Cached restoration requires no additional true-model application. The Policy-Evaluation implementation saves the value and its Bellman-residual vector.

This variant uses the practical one-round stall rule; the incumbent construction in \cref{cor:adaptive-incumbent} concerns the separate prescribed multi-round epochs. For the experiment here, we use the same deterministic Cliffwalk instance, \(19\)-setting corruption grid, zero initialization, certified surrogate VI solver, and \(1000\)-true-application budget as \cref{app:final-control}. The settings are \(h_{\mathrm{init}}=10^6\), \(h_{\min}=1\), \(\beta=0.1\), and \(S=3\), with inner value-error targets \(10^{-8}\) and \(10^{-2}\). Counts in \cref{tab:incumbent-restoration-comparison} use the same retrospective stable policy-error criterion. Each recorded output consists of the value and policy carried after any restoration; the attempted candidate's surrogate work remains charged.

\begin{table}[!htbp]
\centering
\caption{Stable policy-error hit costs for the carry-forward and residual-incumbent variants on the complete common-solver corruption grid. For each variant, \(N_P\) coincides at the two inner value-error targets; the two \(N_{\widehat P}\) columns report surrogate applications at the indicated target \(\delta_{\mathrm{solve}}\). Counts include initialization and checks, as specified in \cref{app:final-control}. These deterministic runs use one instance.}
\label{tab:incumbent-restoration-comparison}
\begin{tabular}{@{}lrrrrrr@{}}
\toprule
& \multicolumn{3}{c}{Carry-forward} & \multicolumn{3}{c}{Residual incumbent} \\
\cmidrule(lr){2-4}\cmidrule(l){5-7}
\(\lambda\) & \(N_P\) & \multicolumn{2}{c}{\(N_{\widehat P}\)} & \(N_P\) & \multicolumn{2}{c}{\(N_{\widehat P}\)} \\
& & \(10^{-8}\) & \(10^{-2}\) & & \(10^{-8}\) & \(10^{-2}\) \\
\midrule
0 & 2 & 2637 & 1263 & 2 & 2637 & 1263 \\
0.1 & 2 & 2637 & 1263 & 2 & 2637 & 1263 \\
0.2 & 3 & 4358 & 1612 & 3 & 4358 & 1612 \\
0.3 & 4 & 5163 & 1671 & 67 & 29994 & 11323 \\
0.4 & 5 & 5288 & 1807 & 66 & 29962 & 11423 \\
0.5 & 9 & 6201 & 2271 & 66 & 29962 & 11459 \\
0.6 & 11 & 6665 & 2430 & 65 & 29930 & 11367 \\
0.625 & 15 & 7230 & 2711 & 65 & 29930 & 11361 \\
0.65 & 19 & 7716 & 2931 & 65 & 29930 & 11372 \\
0.675 & 20 & 7643 & 2904 & 65 & 29930 & 11373 \\
0.7 & 21 & 7701 & 2925 & 65 & 29930 & 11367 \\
0.725 & 23 & 7717 & 2953 & 65 & 29930 & 11361 \\
0.75 & 44 & 8221 & 3147 & 65 & 29930 & 11355 \\
0.775 & 69 & 8931 & 3449 & 64 & 29898 & 11339 \\
0.8 & 96 & 9659 & 3745 & 64 & 29898 & 11333 \\
0.85 & 163 & 11414 & 4527 & 64 & 29898 & 11331 \\
0.9 & 213 & 12623 & 5076 & 64 & 29898 & 11323 \\
0.95 & 261 & 13794 & 5641 & 64 & 29898 & 11317 \\
1 & 321 & 15285 & 6374 & 63 & 29866 & 11297 \\

\bottomrule
\end{tabular}
\end{table}

Restoration raises \(N_P\) from \(4\)--\(44\) to \(65\)--\(67\) for \(\lambda\) from \(0.3\) to \(0.75\), above VI's \(49\), and lowers it from \(69\)--\(321\) to \(63\)--\(64\) for \(\lambda\ge0.775\), while using more surrogate applications at every \(\lambda\ge0.3\). We therefore keep carry-forward in the primary studies.

\endgroup
\flushbottom

\clearpage
\section*{NeurIPS Paper Checklist}

\begin{enumerate}

\item {\bf Claims}
    \item[] Question: Do the main claims made in the abstract and introduction accurately reflect the paper's contributions and scope?
    \item[] Answer: \answerYes{}
    \item[] Justification: The abstract and \cref{sec:introduction} state the scope as discounted MDP planning with an RL algorithmic variant. The theorem-level claims are for exact model-query operators and are stated in \cref{sec:analysis-pe}, with supporting proofs in \cref{app:deterministic-proofs}. \IEDyna{} is specified and evaluated empirically, but this draft does not claim a stochastic convergence theorem for it.
    \item[] Guidelines:
    \begin{itemize}
        \item The answer \answerNA{} means that the abstract and introduction do not include the claims made in the paper.
        \item The abstract and/or introduction should clearly state the claims made, including the contributions made in the paper and important assumptions and limitations. A \answerNo{} or \answerNA{} answer to this question will not be perceived well by the reviewers. 
        \item The claims made should match theoretical and experimental results, and reflect how much the results can be expected to generalize to other settings. 
        \item It is fine to include aspirational goals as motivation as long as it is clear that these goals are not attained by the paper. 
    \end{itemize}

\item {\bf Limitations}
    \item[] Question: Does the paper discuss the limitations of the work performed by the authors?
    \item[] Answer: \answerYes{}
    \item[] Justification: \cref{app:disclosures} states the exact-operator theoretical scope, the algorithmic-only status of \IEDyna{}, the true-query (rather than wall-clock) cost model, and the reproducibility scope of the experiments.
    \item[] Guidelines:
    \begin{itemize}
        \item The answer \answerNA{} means that the paper has no limitation while the answer \answerNo{} means that the paper has limitations, but those are not discussed in the paper. 
        \item The authors are encouraged to create a separate ``Limitations'' section in their paper.
        \item The paper should point out any strong assumptions and how robust the results are to violations of these assumptions (e.g., independence assumptions, noiseless settings, model well-specification, asymptotic approximations only holding locally). The authors should reflect on how these assumptions might be violated in practice and what the implications would be.
        \item The authors should reflect on the scope of the claims made, e.g., if the approach was only tested on a few datasets or with a few runs. In general, empirical results often depend on implicit assumptions, which should be articulated.
        \item The authors should reflect on the factors that influence the performance of the approach. For example, a facial recognition algorithm may perform poorly when image resolution is low or images are taken in low lighting. Or a speech-to-text system might not be used reliably to provide closed captions for online lectures because it fails to handle technical jargon.
        \item The authors should discuss the computational efficiency of the proposed algorithms and how they scale with dataset size.
        \item If applicable, the authors should discuss possible limitations of their approach to address problems of privacy and fairness.
        \item While the authors might fear that complete honesty about limitations might be used by reviewers as grounds for rejection, a worse outcome might be that reviewers discover limitations that aren't acknowledged in the paper. The authors should use their best judgment and recognize that individual actions in favor of transparency play an important role in developing norms that preserve the integrity of the community. Reviewers will be specifically instructed to not penalize honesty concerning limitations.
    \end{itemize}

\item {\bf Theory assumptions and proofs}
    \item[] Question: For each theoretical result, does the paper provide the full set of assumptions and a complete (and correct) proof?
    \item[] Answer: \answerYes{}
    \item[] Justification: The measurable-space setup and residual bounds are stated in \cref{sec:setup,app:notation}; the exact-operator \IEVI{} proofs are in \cref{app:deterministic-proofs}; adaptive details are in \cref{app:adaptive}. Mathematical dependencies internal to the paper are cross-referenced.
    \item[] Guidelines:
    \begin{itemize}
        \item The answer \answerNA{} means that the paper does not include theoretical results. 
        \item All the theorems, formulas, and proofs in the paper should be numbered and cross-referenced.
        \item All assumptions should be clearly stated or referenced in the statement of any theorems.
        \item The proofs can either appear in the main paper or the supplemental material, but if they appear in the supplemental material, the authors are encouraged to provide a short proof sketch to provide intuition. 
        \item Inversely, any informal proof provided in the core of the paper should be complemented by formal proofs provided in appendix or supplemental material.
        \item Theorems and Lemmas that the proof relies upon should be properly referenced. 
    \end{itemize}

    \item {\bf Experimental result reproducibility}
    \item[] Question: Does the paper fully disclose all the information needed to reproduce the main experimental results of the paper to the extent that it affects the main claims and/or conclusions of the paper (regardless of whether the code and data are provided or not)?
    \item[] Answer: \answerYes{}
    \item[] Justification: \cref{app:exp-details,app:final-experiments} describe the environments, algorithm variants, stopping rules, metrics, and cost conventions. The artifact in \cref{app:final-compute} retains configurations, numerical outputs, and rendering instructions; its provenance register specifies which execution paths have been verified. The accepted reruns reproduce every plotted stable-hit count in the main Control panel; the artifact distinguishes this agreement from bitwise reproduction of the historical traces and records local differences in additional panels.
    \item[] Guidelines:
    \begin{itemize}
        \item The answer \answerNA{} means that the paper does not include experiments.
        \item If the paper includes experiments, a \answerNo{} answer to this question will not be perceived well by the reviewers: Making the paper reproducible is important, regardless of whether the code and data are provided or not.
        \item If the contribution is a dataset and\slash or model, the authors should describe the steps taken to make their results reproducible or verifiable. 
        \item Depending on the contribution, reproducibility can be accomplished in various ways. For example, if the contribution is a novel architecture, describing the architecture fully might suffice, or if the contribution is a specific model and empirical evaluation, it may be necessary to either make it possible for others to replicate the model with the same dataset, or provide access to the model. In general. releasing code and data is often one good way to accomplish this, but reproducibility can also be provided via detailed instructions for how to replicate the results, access to a hosted model (e.g., in the case of a large language model), releasing of a model checkpoint, or other means that are appropriate to the research performed.
        \item While NeurIPS does not require releasing code, the conference does require all submissions to provide some reasonable avenue for reproducibility, which may depend on the nature of the contribution. For example
        \begin{enumerate}
            \item If the contribution is primarily a new algorithm, the paper should make it clear how to reproduce that algorithm.
            \item If the contribution is primarily a new model architecture, the paper should describe the architecture clearly and fully.
            \item If the contribution is a new model (e.g., a large language model), then there should either be a way to access this model for reproducing the results or a way to reproduce the model (e.g., with an open-source dataset or instructions for how to construct the dataset).
            \item We recognize that reproducibility may be tricky in some cases, in which case authors are welcome to describe the particular way they provide for reproducibility. In the case of closed-source models, it may be that access to the model is limited in some way (e.g., to registered users), but it should be possible for other researchers to have some path to reproducing or verifying the results.
        \end{enumerate}
    \end{itemize}

\item {\bf Open access to data and code}
    \item[] Question: Does the paper provide open access to the data and code, with sufficient instructions to faithfully reproduce the main experimental results, as described in supplemental material?
    \item[] Answer: \answerYes{}
    \item[] Justification: The public repository linked in \cref{app:final-compute} provides the code, data, configurations, and instructions for reproducing the main experimental results.
    \item[] Guidelines:
    \begin{itemize}
        \item The answer \answerNA{} means that paper does not include experiments requiring code.
        \item Please see the NeurIPS code and data submission guidelines (\url{https://neurips.cc/public/guides/CodeSubmissionPolicy}) for more details.
        \item While we encourage the release of code and data, we understand that this might not be possible, so \answerNo{} is an acceptable answer. Papers cannot be rejected simply for not including code, unless this is central to the contribution (e.g., for a new open-source benchmark).
        \item The instructions should contain the exact command and environment needed to run to reproduce the results. See the NeurIPS code and data submission guidelines (\url{https://neurips.cc/public/guides/CodeSubmissionPolicy}) for more details.
        \item The authors should provide instructions on data access and preparation, including how to access the raw data, preprocessed data, intermediate data, and generated data, etc.
        \item The authors should provide scripts to reproduce all experimental results for the new proposed method and baselines. If only a subset of experiments are reproducible, they should state which ones are omitted from the script and why.
        \item At submission time, to preserve anonymity, the authors should release anonymized versions (if applicable).
        \item Providing as much information as possible in supplemental material (appended to the paper) is recommended, but including URLs to data and code is permitted.
    \end{itemize}

\item {\bf Experimental setting/details}
    \item[] Question: Does the paper specify all the training and test details (e.g., data splits, hyperparameters, how they were chosen, type of optimizer) necessary to understand the results?
    \item[] Answer: \answerYes{}
    \item[] Justification: \cref{app:exp-planning-implementations,app:exp-details,app:final-experiments} specify the displayed planning variants, numerical stopping rules, environment settings, sampling budgets, and timing protocol. The artifact records exact configurations and source provenance; some historical execution details are reconstructed rather than captured in the original run record.
    \item[] Guidelines:
    \begin{itemize}
        \item The answer \answerNA{} means that the paper does not include experiments.
        \item The experimental setting should be presented in the core of the paper to a level of detail that is necessary to appreciate the results and make sense of them.
        \item The full details can be provided either with the code, in appendix, or as supplemental material.
    \end{itemize}

\item {\bf Experiment statistical significance}
    \item[] Question: Does the paper report error bars suitably and correctly defined or other appropriate information about the statistical significance of the experiments?
    \item[] Answer: \answerYes{}
    \item[] Justification: The RL panel of \cref{fig:main-results} reports mean plus or minus one standard error over ten replay seeds. \Cref{app:final-experiments} reports horizon variability over thirty sampled surrogates and paired timing intervals over ten randomized-order repetitions of one fixed instance, with their respective uncertainty conventions and limitations. The deterministic corruption sweeps concern fixed instances.
    \item[] Guidelines:
    \begin{itemize}
        \item The answer \answerNA{} means that the paper does not include experiments.
        \item The authors should answer \answerYes{} if the results are accompanied by error bars, confidence intervals, or statistical significance tests, at least for the experiments that support the main claims of the paper.
        \item The factors of variability that the error bars are capturing should be clearly stated (for example, train/test split, initialization, random drawing of some parameter, or overall run with given experimental conditions).
        \item The method for calculating the error bars should be explained (closed form formula, call to a library function, bootstrap, etc.)
        \item The assumptions made should be given (e.g., Normally distributed errors).
        \item It should be clear whether the error bar is the standard deviation or the standard error of the mean.
        \item It is OK to report 1-sigma error bars, but one should state it. The authors should preferably report a 2-sigma error bar than state that they have a 96\% CI, if the hypothesis of Normality of errors is not verified.
        \item For asymmetric distributions, the authors should be careful not to show in tables or figures symmetric error bars that would yield results that are out of range (e.g., negative error rates).
        \item If error bars are reported in tables or plots, the authors should explain in the text how they were calculated and reference the corresponding figures or tables in the text.
    \end{itemize}

\item {\bf Experiments compute resources}
    \item[] Question: For each experiment, does the paper provide sufficient information on the computer resources (type of compute workers, memory, time of execution) needed to reproduce the experiments?
    \item[] Answer: \answerNo{}
    \item[] Justification: \Cref{app:final-compute,app:final-timing} reports hardware, software, parallelism, and solver timing for the additional studies. The historical experiments do not have a complete compute inventory.
    \item[] Guidelines:
    \begin{itemize}
        \item The answer \answerNA{} means that the paper does not include experiments.
        \item The paper should indicate the type of compute workers CPU or GPU, internal cluster, or cloud provider, including relevant memory and storage.
        \item The paper should provide the amount of compute required for each of the individual experimental runs as well as estimate the total compute. 
        \item The paper should disclose whether the full research project required more compute than the experiments reported in the paper (e.g., preliminary or failed experiments that didn't make it into the paper). 
    \end{itemize}
    
\item {\bf Code of ethics}
    \item[] Question: Does the research conducted in the paper conform, in every respect, with the NeurIPS Code of Ethics \url{https://neurips.cc/public/EthicsGuidelines}?
    \item[] Answer: \answerYes{}
    \item[] Justification: The work is methodological research on dynamic-programming planning and reinforcement learning algorithms.
    \item[] Guidelines:
    \begin{itemize}
        \item The answer \answerNA{} means that the authors have not reviewed the NeurIPS Code of Ethics.
        \item If the authors answer \answerNo, they should explain the special circumstances that require a deviation from the Code of Ethics.
        \item The authors should make sure to preserve anonymity (e.g., if there is a special consideration due to laws or regulations in their jurisdiction).
    \end{itemize}

\item {\bf Broader impacts}
    \item[] Question: Does the paper discuss both potential positive societal impacts and negative societal impacts of the work performed?
    \item[] Answer: \answerNo{}
    \item[] Justification: \cref{app:disclosures} limits the claims to method development and states that this draft does not release a deployable model, dataset, or system. The paper does not separately analyze positive and negative societal impacts.
    \item[] Guidelines:
    \begin{itemize}
        \item The answer \answerNA{} means that there is no societal impact of the work performed.
        \item If the authors answer \answerNA{} or \answerNo, they should explain why their work has no societal impact or why the paper does not address societal impact.
        \item Examples of negative societal impacts include potential malicious or unintended uses (e.g., disinformation, generating fake profiles, surveillance), fairness considerations (e.g., deployment of technologies that could make decisions that unfairly impact specific groups), privacy considerations, and security considerations.
        \item The conference expects that many papers will be foundational research and not tied to particular applications, let alone deployments. However, if there is a direct path to any negative applications, the authors should point it out. For example, it is legitimate to point out that an improvement in the quality of generative models could be used to generate Deepfakes for disinformation. On the other hand, it is not needed to point out that a generic algorithm for optimizing neural networks could enable people to train models that generate Deepfakes faster.
        \item The authors should consider possible harms that could arise when the technology is being used as intended and functioning correctly, harms that could arise when the technology is being used as intended but gives incorrect results, and harms following from (intentional or unintentional) misuse of the technology.
        \item If there are negative societal impacts, the authors could also discuss possible mitigation strategies (e.g., gated release of models, providing defenses in addition to attacks, mechanisms for monitoring misuse, mechanisms to monitor how a system learns from feedback over time, improving the efficiency and accessibility of ML).
    \end{itemize}
    
\item {\bf Safeguards}
    \item[] Question: Does the paper describe safeguards that have been put in place for responsible release of data or models that have a high risk for misuse (e.g., pre-trained language models, image generators, or scraped datasets)?
    \item[] Answer: \answerNA{}
    \item[] Justification: The paper does not release a model, dataset, or system that would require deployment safeguards.
    \item[] Guidelines:
    \begin{itemize}
        \item The answer \answerNA{} means that the paper poses no such risks.
        \item Released models that have a high risk for misuse or dual-use should be released with necessary safeguards to allow for controlled use of the model, for example by requiring that users adhere to usage guidelines or restrictions to access the model or implementing safety filters. 
        \item Datasets that have been scraped from the Internet could pose safety risks. The authors should describe how they avoided releasing unsafe images.
        \item We recognize that providing effective safeguards is challenging, and many papers do not require this, but we encourage authors to take this into account and make a best faith effort.
    \end{itemize}

\item {\bf Licenses for existing assets}
    \item[] Question: Are the creators or original owners of assets (e.g., code, data, models), used in the paper, properly credited and are the license and terms of use explicitly mentioned and properly respected?
    \item[] Answer: \answerNA{}
    \item[] Justification: The paper does not use external datasets, pretrained models, or reused figure assets.
    \item[] Guidelines:
    \begin{itemize}
        \item The answer \answerNA{} means that the paper does not use existing assets.
        \item The authors should cite the original paper that produced the code package or dataset.
        \item The authors should state which version of the asset is used and, if possible, include a URL.
        \item The name of the license (e.g., CC-BY 4.0) should be included for each asset.
        \item For scraped data from a particular source (e.g., website), the copyright and terms of service of that source should be provided.
        \item If assets are released, the license, copyright information, and terms of use in the package should be provided. For popular datasets, \url{paperswithcode.com/datasets} has curated licenses for some datasets. Their licensing guide can help determine the license of a dataset.
        \item For existing datasets that are re-packaged, both the original license and the license of the derived asset (if it has changed) should be provided.
        \item If this information is not available online, the authors are encouraged to reach out to the asset's creators.
    \end{itemize}

\item {\bf New assets}
    \item[] Question: Are new assets introduced in the paper well documented and is the documentation provided alongside the assets?
    \item[] Answer: \answerYes{}
    \item[] Justification: The public reproduction package described in \cref{app:final-compute} includes instructions, configurations, numerical records, source provenance, and verification limits alongside the code.
    \item[] Guidelines:
    \begin{itemize}
        \item The answer \answerNA{} means that the paper does not release new assets.
        \item Researchers should communicate the details of the dataset\slash code\slash model as part of their submissions via structured templates. This includes details about training, license, limitations, etc. 
        \item The paper should discuss whether and how consent was obtained from people whose asset is used.
        \item At submission time, remember to anonymize your assets (if applicable). You can either create an anonymized URL or include an anonymized zip file.
    \end{itemize}

\item {\bf Crowdsourcing and research with human subjects}
    \item[] Question: For crowdsourcing experiments and research with human subjects, does the paper include the full text of instructions given to participants and screenshots, if applicable, as well as details about compensation (if any)? 
    \item[] Answer: \answerNA{}
    \item[] Justification: The work does not involve crowdsourcing or human subjects.
    \item[] Guidelines:
    \begin{itemize}
        \item The answer \answerNA{} means that the paper does not involve crowdsourcing nor research with human subjects.
        \item Including this information in the supplemental material is fine, but if the main contribution of the paper involves human subjects, then as much detail as possible should be included in the main paper. 
        \item According to the NeurIPS Code of Ethics, workers involved in data collection, curation, or other labor should be paid at least the minimum wage in the country of the data collector. 
    \end{itemize}

\item {\bf Institutional review board (IRB) approvals or equivalent for research with human subjects}
    \item[] Question: Does the paper describe potential risks incurred by study participants, whether such risks were disclosed to the subjects, and whether Institutional Review Board (IRB) approvals (or an equivalent approval/review based on the requirements of your country or institution) were obtained?
    \item[] Answer: \answerNA{}
    \item[] Justification: The work does not involve crowdsourcing or human subjects.
    \item[] Guidelines:
    \begin{itemize}
        \item The answer \answerNA{} means that the paper does not involve crowdsourcing nor research with human subjects.
        \item Depending on the country in which research is conducted, IRB approval (or equivalent) may be required for any human subjects research. If you obtained IRB approval, you should clearly state this in the paper. 
        \item We recognize that the procedures for this may vary significantly between institutions and locations, and we expect authors to adhere to the NeurIPS Code of Ethics and the guidelines for their institution. 
        \item For initial submissions, do not include any information that would break anonymity (if applicable), such as the institution conducting the review.
    \end{itemize}

\item {\bf Declaration of LLM usage}
    \item[] Question: Does the paper describe the usage of LLMs if it is an important, original, or non-standard component of the core methods in this research? Note that if the LLM is used only for writing, editing, or formatting purposes and does \emph{not} impact the core methodology, scientific rigor, or originality of the research, declaration is not required.
    \item[] Answer: \answerNA{}
    \item[] Justification: LLMs are not a component of the planning methods or experimental environments studied in this paper.
    \item[] Guidelines:
    \begin{itemize}
        \item The answer \answerNA{} means that the core method development in this research does not involve LLMs as any important, original, or non-standard components.
        \item Please refer to our LLM policy in the NeurIPS handbook for what should or should not be described.
    \end{itemize}

\end{enumerate}

\end{document}